\documentclass[11pt, a4paper, copyright, gdm]{google}

\usepackage[numbers, sort&compress]{natbib}
\usepackage{silence}
\usepackage{subcaption}
\usepackage{wrapfig}
\usepackage{mathtools}
\usepackage{multirow}
\usepackage{xspace}
\usepackage[capitalize]{cleveref}

\crefname{section}{Sec.}{Secs.}
\Crefname{section}{Section}{Sections}
\Crefname{table}{Table}{Tables}
\crefname{table}{Tab.}{Tabs.}

\makeatletter
\AtBeginDocument{\check@mathfonts}
\renewcommand{\monthyeardate}{\renewcommand{\today}{}}
\fancypagestyle{firststyle}{%
  \fancyhead[L]{\ifcase\value{selectedlogo}\or\includegraphics[height=18pt]{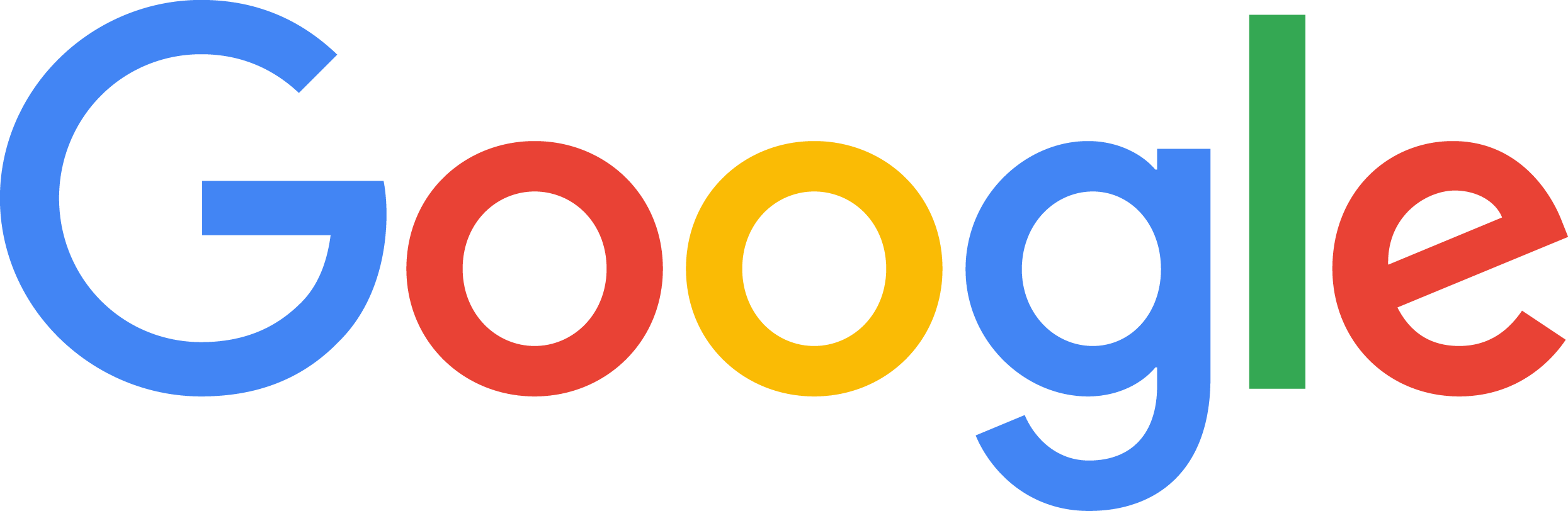}\or\includegraphics[height=18pt]{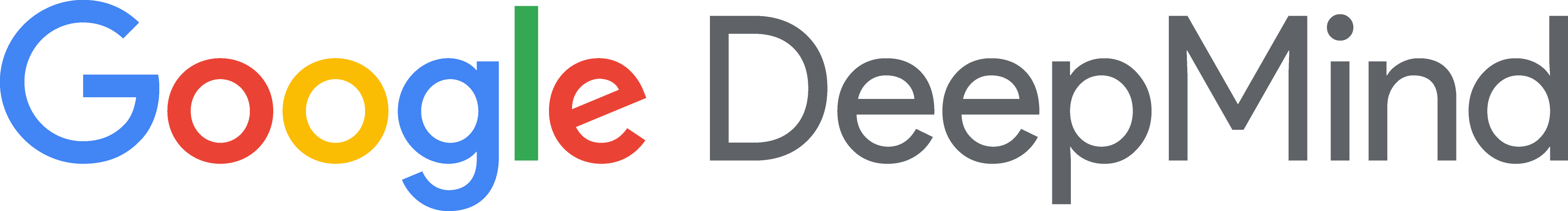}\or\includegraphics[height=18pt]{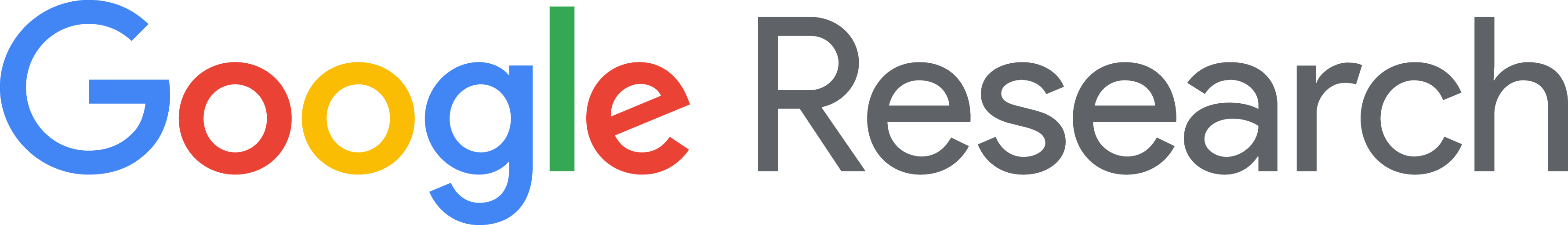}\fi}%
  \fancyhead[R]{}%
  \fancyhead[C]{}%
  \fancyfoot[L]{{\footerfont\textsuperscript{*}Corresponding authors.\\}\ifthenelse{\boolean{copyright}}{\copyrightext}{}}%
  \fancyfoot[R]{}%
  \fancyfoot[C]{}%
}
\renewcommand{\abscontent}{%
  \noindent\parbox{\dimexpr\linewidth}{\absfont \theabstract}\par
  \@ifundefined{@keywords}{}{\vskip1em \noindent \keywordsfont Keywords: \@keywords\par}%
}
\DeclareRobustCommand\onedot{\futurelet\@let@token\@onedot}
\def\@onedot{\ifx\@let@token.\else.\null\fi\xspace}
\def\eg{\emph{e.g}\onedot}

\makeatother

\renewcommand{\paragraph}[1]{\smallskip\noindent\textbf{#1}}
\newcommand{\qevidence}{\textup{\textsc{Q-Evidence}}\xspace}
\newcommand{\matryovid}{\textup{\textsc{MatryoVid}}\xspace}
\newcommand{\tokgate}{\textup{\textsc{TokGate}}\xspace}

\uselogo{}

\title{Finding the 1\% That Matters for Extreme Video-LLM Compression}

\author[1,2]{Woojung Han}
\author[1]{Junhwa Hur}
\author[1]{Taihong Xiao}
\author[1]{Yinxiao Li}
\author[1]{Yuxiao Wang}
\author[1]{Deqing Sun}
\author[2]{Seong Jae Hwang}
\author[1,*]{Ming-Hsuan Yang}
\author[1,*]{Li Zhang}

\affil[1]{\thepa{}}
\affil[2]{Yonsei University}

\teaser{%
  \centering
  \includegraphics[width=\textwidth]{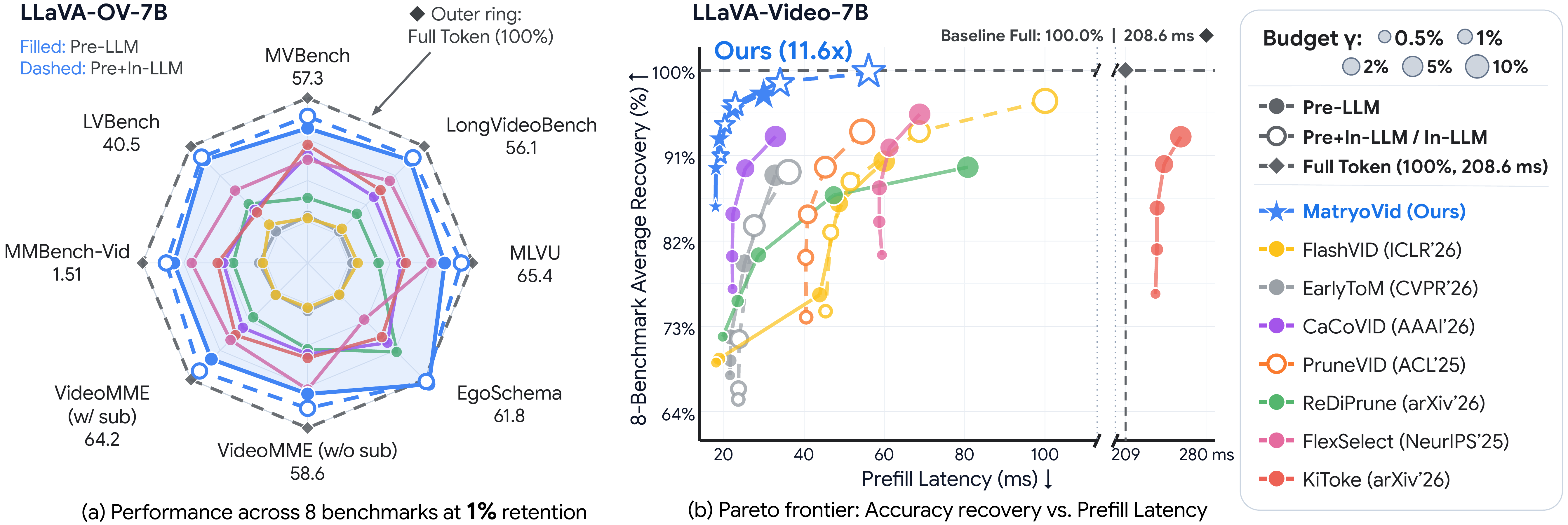}\par
  \captionsetup{hypcap=false}
  \captionof{figure}{\textbf{Overview and performance of MatryoVid.} (a) MatryoVid recovers up to 95\% of full-token performance across 8 benchmarks at an extreme 1\% token budget on LLaVA-OV-7B. (b) Accuracy Recovery--Prefill Latency Pareto frontier demonstrates our method's superior accuracy-latency trade-off on LLaVA-Video-7B.
  }
  \label{fig:teaser}
}

\begin{abstract}
\vspace{-5pt}
Video large language models (Video-LLMs) suffer from a severe prefill bottleneck as visual tokens reach tens of thousands, yet existing compression methods collapse under \emph{extreme budgets} ($\le 1\%\text{--}2\%$).
Using Q-Evidence, an offline causal mask probe on frozen Video-LLMs, we show that ${\sim}1\%$ of query-specific tokens suffice for $96.1\%$ accuracy, while surplus tokens are often unnecessary, and removing them can even correct errors.
Guided by these findings, we propose MatryoVid, which distills Q-Evidence via Matryoshka learning into \textsc{TokGate}, a Pre-LLM selector that ranks tokens across multiple budgets without retraining.
Scoring all tokens in a single parallel pass of GPU-friendly matrix multiplications and fused attention, without clustering, graph/DP merging, or LLM attention extraction, \textsc{TokGate} also pairs with a lightweight head for per-query budget adaptation.
At a $1\%$ budget, MatryoVid recovers $86\%\text{--}95\%$ average accuracy across four Video-LLMs and eight benchmarks, and accelerates prefill by up to $11.6\times$ on LLaVA-Video-7B. With dynamic per-query budgets, it even matches the full-token model ($100.6\%$ at $16.3\%$ tokens).
Code and model weights will be released.
\end{abstract}

\begin{document}

\maketitle
\suppressfloats[t]

\noindent{\fontsize{10}{12}\selectfont\textbf{Project Page:} \href{https://dnwjddl.github.io/matryovid/}{\textbf{https://dnwjddl.github.io/matryovid/}}}\par

\begin{figure*}[t]
  \centering
  \includegraphics[width=\linewidth]{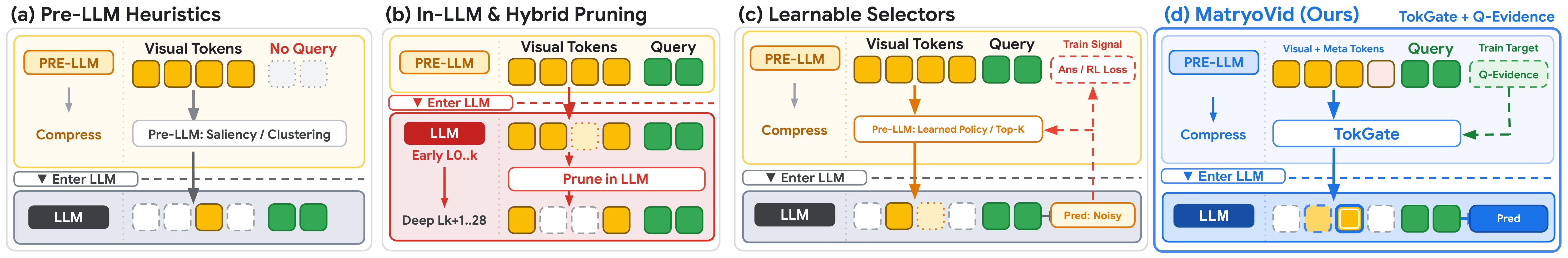}
  \caption{\textbf{Token compression paradigms for Video LLMs.} Existing approaches are (a) query-blind, (b) costly at prefill, or (c) weakly supervised and often trained at a fixed budget. (d) \matryovid learns a single query-aware gate (TokGate) from direct Q-Evidence supervision. It runs before the LLM and supports any budget with one model.}
\label{fig:TokenCompression}
\end{figure*}

\vspace{-10pt}
\section{Introduction}
\label{sec:intro}
\vspace{-5pt}

Video large language models (Video-LLMs)~\cite{bai2025qwen3,li2024llava,zhang2024llava} are widely used to answer diverse user queries, ranging from fine-grained spatiotemporal reasoning~\cite{li2024mvbench,xiao2021next} to understanding hour-long videos~\cite{fu2025video,wang2025lvbench,wu2024longvideobench,zhou2025mlvu} and egocentric recordings~\cite{mangalam2023egoschema}.
However, as video duration or frame rate increases, the number of visual tokens ($N$) easily reaches tens of thousands, causing a severe $\mathcal{O}(N^2)$ prefill bottleneck.
Although retaining ${\sim}20\%$ of tokens largely preserves accuracy~\cite{chen2024image,huang2025prunevid,shen2026fastvid,yang2025visionzip}, it still leaves thousands of tokens entering the LLM.
Cutting this down to mere dozens requires \emph{extreme token budgets} ($\le 1\%\text{--}2\%$ retention), where the accuracy of existing methods drops sharply (\cref{fig:teaser}).

Does this collapse occur because such tight budgets are inherently insufficient, or because current methods keep the wrong tokens?
As our causal analysis will show, many queries can be answered using only a tiny fraction (${\sim}1\%$) of visual tokens when query-relevant evidence is isolated.
Yet existing methods fall short: Pre-LLM heuristic (\cref{fig:TokenCompression}a) ignores the query~\cite{shen2026fastvid,yang2025visionzip,huang2026kitoke} or rely on shallow feature matching~\cite{yu2026rediprune,zhang2025flexselect}, whereas In-LLM pruning (\cref{fig:TokenCompression}b)~\cite{chen2024image,fan2026flashvid,huang2025prunevid,shao2026holitom,wang2026earlytom} prune tokens inside the LLM, still incurring high early-layer prefill cost.
Meanwhile, lightweight Pre-LLM selectors (\cref{fig:TokenCompression}c)~\cite{huang2025dynamic,ma2026contribution,takezoe2026learnpruner,ye2025atp,zhu2025visionselector} rely on indirect supervision, such as end-to-end answer losses, attention distillation, or sparse RL rewards.
Without explicit token-level targets, they struggle to identify critical cues under extreme budgets.

To directly identify the visual tokens that drive model predictions, we introduce \qevidence (\cref{fig:TokenCompression}d), query-specific evidence masks optimized offline on frozen Video-LLMs to isolate the sparse token subset needed to answer each query.
Evaluated across four Video-LLMs (detailed in \cref{subsec:qevidence_validation}), \qevidence reveals three key findings.
First, keeping only ${\sim}1\%$ of tokens identified by \qevidence achieves $96.1\%$ accuracy; conversely, removing just this $1\%$ from the full video causes a substantial accuracy drop, whereas removing $1\%$ via random or attention-based selection leaves accuracy nearly unchanged.
Moreover, wrong answer optimization fails under matched sparse budgets, suggesting that \qevidence captures visual cues rather than merely steering predictions.
Second, surplus visual tokens can act as distractors, where pruning them often flips wrong full-token predictions into correct answers.
Third, the required token budget varies widely across videos and queries, motivating a coarse-to-fine token hierarchy and adaptive budget selection.

Guided by these findings, we propose \matryovid, which distills \qevidence masks into multi-granular supervision for a fast, query-aware Pre-LLM selector, \textsc{TokGate} (\textsc{Tok}en Compression \textsc{Gate}).
Instead of computationally expensive heuristic methods, such as density clustering~\cite{shen2026fastvid} and iterative or graph/DP-based selection, or extracting LLM attention maps~\cite{chen2024image,huang2025prunevid}, \textsc{TokGate} enables fast and lightweight token selection through single parallel forward pass before the LLM.
Rather than training a separate selector for each compression ratio, \textsc{TokGate} leverages Matryoshka learning~\cite{kusupati2022matryoshka} to rank tokens from core evidence to broader context, supporting multiple token budgets without retraining.
Furthermore, to adapt to varying query complexity at inference, we pair \textsc{TokGate} with a lightweight budget head that balances evidence sufficiency against \emph{distractor} risk to select a per-query budget before running the frozen LLM.

We evaluate \matryovid across four Video-LLM backbones and eight video benchmarks against a comprehensive suite of Pre-LLM, In-LLM, and learnable baselines.
Across $0.5\%\text{--}10\%$ retention budgets, \matryovid dominates the accuracy recovery--latency Pareto frontier (\cref{fig:teaser}b) and accelerates prefill by up to $11.6\times$ (\cref{fig:teaser}b).
Notably, at an extreme $1\%$ budget, \matryovid recovers $86\%\text{--}95\%$ average accuracy across all eight benchmarks, even outperforming some of the Pre-LLM methods running at a $5\%$ budget with a fraction of their latency.
Combining MatryoVid with In-LLM pruning further improves accuracy, approaching full token performance (\cref{fig:teaser}b).
Finally, with dynamic per-query budget adaptation, \matryovid reaches $100.6\%$ of full-token accuracy on LLaVA-OV at $16.3\%$ average tokens, matching the unpruned model and surpassing every fixed-budget baseline.

\paragraph{Contributions.} Our main contributions are as follows:
\vspace{-5pt}
\begin{itemize}
    \item We propose \qevidence, an offline causal probe via mask optimization that provides explicit token-level supervision, showing that ${\sim}1\%$ of visual tokens suffice while surplus tokens can act as distractors.
    \item We introduce \matryovid, which distills calibrated \qevidence masks via Matryoshka learning into \textsc{TokGate} for fast, adaptive, and dynamic token selection.
    \item At a $1\%$ budget, \matryovid recovers ${\sim}90\%$ accuracy across four Video-LLM backbones and eight benchmarks, and accelerates prefill by up to $11.6\times$ on LLaVA-Video-7B. With dynamic per-query budgets, it even matches the full-token model.
\end{itemize}

\section{Related Work}
\label{sec:related}
\vspace{-5pt}

\paragraph{Training-Free Video Token Compression.}
Training-free Pre-LLM methods (\cref{fig:TokenCompression}a) reduce prefill cost by pruning tokens via clustering/merging~\cite{bolya2022token,yang2025visionzip,shen2026fastvid,liu2025video,sun2025llava,ju2026forestprune,huang2026kitoke} or shallow query-visual matching~\cite{yu2026rediprune}, but hand-crafted rules fail to isolate critical cues under extreme budgets.
While In-LLM and hybrid methods (\cref{fig:TokenCompression}b)~\cite{chen2024image,tao2025dycoke,fu2025framefusion,huang2025prunevid,shao2026holitom,wang2026earlytom,fan2026flashvid} use cross-modal similarity or attention across LLM layers, they incur heavy early-layer prefill cost and suffer from attention sinks~\cite{xiao2024efficient,kang2025see}.
Moreover, without learned weights, these methods run costly pairwise comparisons, iterative search, or attention extraction at test time, adding overhead.

\paragraph{Learning-Based Video Token Compression.}
Architecture-level compressors~\cite{li2024llama,shen2024longvu,ye2025voco,li2026videochat,fei2026small,kim2026liteframe} learn compact resamplers or efficient compressed vision encoders, but require costly Video-LLM retraining per backbone.
To keep Video-LLMs frozen, lightweight selectors (\cref{fig:TokenCompression}c) learn query-agnostic Pre-LLM scorers from answer loss~\cite{zhu2025visionselector,takezoe2026learnpruner}, distill intermediate LLM attention~\cite{zhang2025flexselect}, or train RL policies from answer rewards~\cite{ma2026contribution}.
Yet indirect, biased, or sparse supervision struggles under extreme budgets.

\paragraph{Elastic Token Budgeting.}
Most compressors above target a fixed retention ratio per run, limiting flexibility across queries and compute budgets.
Inspired by Matryoshka learning~\cite{kusupati2022matryoshka}, $\text{M}^3$~\cite{cai2024matryoshka} and MQT~\cite{hu2024matryoshka} support multiple budgets via multi-scale pooling or nested query tokens, but require costly VLM retraining and ignore user queries.
Other works adapt token budgets per input by routing across pooling resolutions \cite{lan2025avg} or predicting binary masks or pruning thresholds inside LLMs \cite{huang2025dynamic,ye2025atp}.
However, these methods either require VLM fine-tuning or still incur prefill overhead, whereas \matryovid supports both multi-budget ranking and distractor-aware dynamic budgeting prior to a frozen Video-LLM.

\vspace{-3pt}
\paragraph{Causal Visual Attribution and Evidence Discovery.}
Interpretability methods in language models (\eg, causal tracing~\cite{meng2022locating} and attention knockout~\cite{geva2023dissecting}) have been extended to vision-language models~\cite{basu2024understanding,neo2025towards,kaduri2025whats}.
By ablating tokens or blocking attention, these studies show that predictions rely on sparse, localized visual tokens, but they remain post-hoc analyses of frozen models rather than training signals.
Meanwhile, keyframe selection and temporal grounding methods~\cite{yu2023self,wang2025videotree,wang2025grounded} localize query-relevant frames or segments, operating at a much coarser level than token-level visual evidence.
In contrast, our \qevidence localizes a small subset of spatiotemporal tokens that drive the answer and turns causal evidence discovery into direct token-level supervision for a fast, budget-adaptive Pre-LLM compressor.

\section{Q-Evidence: Visual Token Sparsity Analysis}
\label{sec:optmask}

Before designing a fast token selector, we first ask how many visual tokens a frozen Video-LLM actually needs to answer a question.
To study this, we introduce \qevidence, an offline causal probe that finds a minimal subset of visual tokens sufficient to predict the ground-truth answer.
Using \qevidence, we examine (\cref{subsec:optmask_formulation}) how to identify the sparse tokens driving model predictions, and (\cref{subsec:qevidence_validation}) whether the selected tokens capture real visual cues for the answer.

\begin{figure*}[t]
  \centering
  \includegraphics[width=\linewidth]{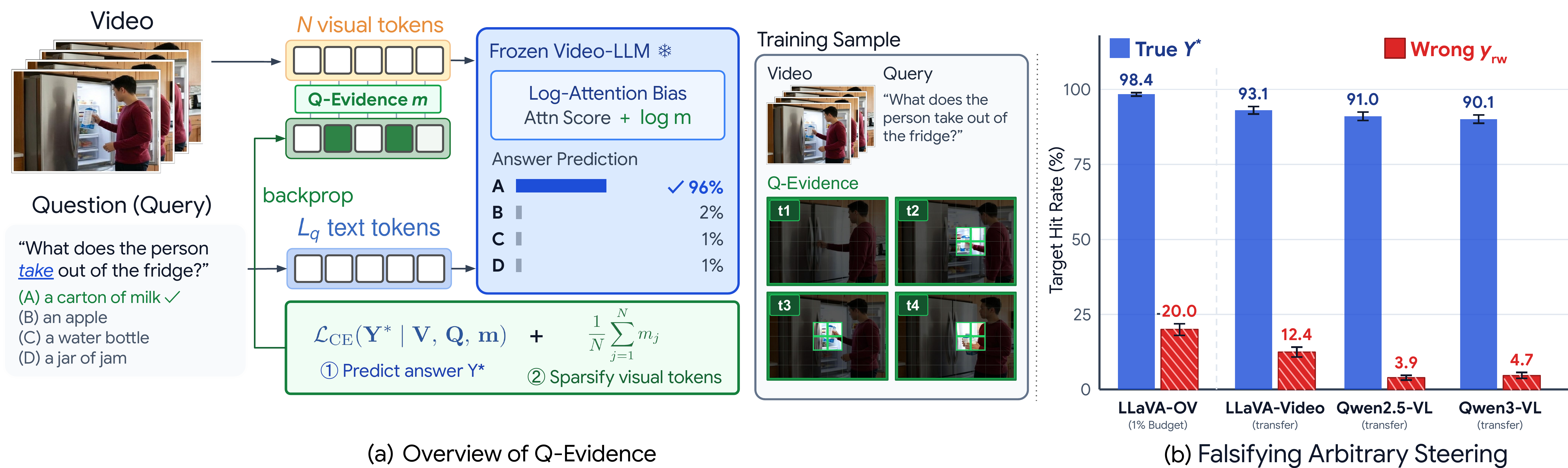}
  \caption{\textbf{(a) Overview of \qevidence causal mask optimization.} Given a frozen Video-LLM, we optimize per-token soft gate $m \in (0,1)^N$ under a ground-truth cross-entropy and $\ell_1$ sparsity objective. Adding $\log \mathbf{m}$ to attention logits across all layers zeroes masked tokens in Softmax, matching position-preserving deletion as $m_j {\to} 0$. 
  \textbf{(b) Falsifying arbitrary steering.} 
  Under a matched 1\% budget, true $Y^*$ masks reach a 98.4\% target hit rate, whereas optimizing toward a random wrong option ($y_{\text{rw}}$) reaches only 20.0\%; when transferred to other backbones, true $Y^*$ masks retain $>90\%$ accuracy while wrong-answer masks collapse ($3.9\%\text{--}12.4\%$ all backbones).}
  \label{fig:mask}
\end{figure*}

\subsection{Counterfactual Visual Evidence Discovery}
\label{subsec:optmask_formulation}
\Cref{fig:mask}a shows an overview of \qevidence.
Given a $T$-frame video with $H {\times} W$ tokens per frame, a vision encoder produces $N {=} T {\times} H {\times} W$ visual tokens $\mathbf{V} = [\mathbf{v}_1, \dots, \mathbf{v}_N]^\top \in \mathbb{R}^{N \times d}$ of dimension $d$.
For a question $\mathbf{Q}$, our goal is to find a small subset of visual tokens in $\mathbf{V}$ from which a frozen Video-LLM predicts the ground-truth answer $Y^*$.
To make this search differentiable, we assign a learnable logit $z_j$ to each token $\mathbf{v}_j$ and convert it with temperature $\tau$ into a soft gate $m_j = \sigma(z_j / \tau) \in (0, 1)$, where higher $m_j$ indicates a more critical token for predicting $Y^*$.

To let $m_j$ act as token deletion inside the Video-LLM, we add a log-gate bias $\log m_j$ to the attention logit of each visual key $\mathbf{k}_j$ in every self-attention layer:
$\mathbf{q}_i^\top \mathbf{k}_j / \sqrt{d_k} + \log m_j$, for any attention query $\mathbf{q}_i$ and head dimension $d_k$.
Because $\exp(\mathbf{q}_i^\top \mathbf{k}_j / \sqrt{d_k} + \log m_j) = m_j \exp(\mathbf{q}_i^\top \mathbf{k}_j / \sqrt{d_k})$, this scales key $\mathbf{k}_j$'s unnormalized score by $m_j$ in both the Softmax numerator and denominator.
Thus, $m_j{\to}1$ ($\log m_j{\to}0$) leaves attention unchanged, whereas $m_j{\to}0$ ($\log m_j{\to}-\infty$) zeroes out attention to visual token $j$.

Per sample, we optimize $\mathbf{z} {=} [z_1, \dots, z_N]^\top$ with $\mathbf{m} {=} [m_1, \dots, m_N]^\top$ on the frozen Video-LLM:
{\small \begin{equation}
    \min_{\mathbf{z} \in \mathbb{R}^{N}} \; \mathcal{L}_{\text{CE}}\!\left(Y^* \;\middle|\; \mathbf{V},\, \mathbf{Q},\, \mathbf{m}\right) + \frac{1}{N} \sum_{j=1}^{N} m_j.
    \label{eq:optmask_obj}
\end{equation}}
\noindent The cross-entropy loss $\mathcal{L}_{\text{CE}}$ keeps the gates open for tokens needed to predict $Y^*$, while the sparsity term pushes unneeded gates toward zero.
After optimization, binarizing $m_j$ into $\{0, 1\}$ with a hard threshold matches physical token deletion, as deleted tokens receive zero attention in every layer while kept tokens retain their native RoPE position indices.
More details are in Appendix.

\begin{table}[t]
  \centering
  \caption{\textbf{Causal intervention via $1\%$ token removal on NExT-QA Val (LLaVA-OV-7B).} Deleting the top-$1\%$ \qevidence tokens sharply drops accuracy unlike random or attention removal (\emph{Visually Dependent}: solved with full token of video).}
  \label{tab:qevidence_intervention}
  \resizebox{0.5\linewidth}{!}{%
  \begin{tabular}{@{}lcccc@{}}
    \toprule
    \multirow{2}{*}{\textbf{Removal Method ($1\%$)}} & \multicolumn{2}{c}{All Val} & \multicolumn{2}{c}{Visually Dependent} \\
    \cmidrule(lr){2-3} \cmidrule(lr){4-5}
     & Acc.\ (\%) & $\Delta$ vs.\ Full & Acc.\ (\%) & $\Delta$ vs.\ Full \\
    \midrule
    Full token Video & 80.40 & -- & 100.00 & -- \\
    Random (3-seed mean) & 80.44 & $+0.04$ & 99.39 & $-0.61$ \\
    Attention & 80.56 & $+0.16$ & 99.28 & $-0.72$ \\
    \midrule
    \rowcolor{blue!8}
    \textbf{\qevidence} & \textbf{71.26} & \textbf{$-$9.14} & \textbf{83.24} & \textbf{$-$16.76} \\
    \bottomrule
  \end{tabular}}
\end{table}

\subsection{Validating Sparse Visual Evidence}
\label{subsec:qevidence_validation}
We apply \qevidence across four Video-LLMs (LLaVA-OneVision-7B~\cite{li2024llava}, LLaVA-Video-7B~\cite{zhang2024llava}, Qwen2.5-VL-7B~\cite{bai2025qwen25}, and Qwen3-VL-8B~\cite{bai2025qwen3}) over multiple video QA datasets (NExT-QA~\cite{xiao2021next} and LLaVA-Video-178k~\cite{zhang2024llava}) to optimize the soft gate $\mathbf{m}$ for each question and answer pair via \cref{eq:optmask_obj}.
Then, we examine whether few tokens suffice to answer a question and if those tokens capture true visual cue.

\paragraph{Q1: How few tokens are enough?}
Remarkably, across all four backbones, keeping tokens with $m_j {>} 0.5$ uses only $1.18\%$ of visual tokens on average and achieves $96.1\%$ accuracy.
When the full-token model is already correct, only $0.33\%$ of tokens are needed.
Even when it fails, pruning to $7.28\%$ of tokens fixes $99.5\%$ of errors, showing that redundant tokens can act as \emph{distractors}.
This $7.28\%$ exceeds $0.33\%$ not because more evidence is needed, but because harmless background tokens' $m_j$ stay above $0.5$ once distractors are removed; like full-token correct cases, the top-$1\%$ tokens still lie within $7$--$16$ frames (see Appendix).

\paragraph{Q2: Are these tokens real visual evidence?}
Because \qevidence sees the answers $Y^*$ during optimization, one might ask if the resulting masks simply force the model to $Y^*$ without finding real visual cues.
We evaluate whether the masks reflect visual cues rather than answer steering.

(i)~\emph{Optimizing for a wrong answer:}
We first test whether mask optimization can steer the model toward an arbitrary answer unsupported by the input video.
When we optimize \cref{eq:optmask_obj} toward a random wrong option $y_{\text{rw}} {\neq} Y^*$, it requires $40.4\times$ more tokens than for the correct answer $Y^*$.
Under a matched $1\%$ token budget, the target hit rate drops to $20.0\%$, near $20\%$ random chance (\cref{fig:mask}b).
Thus, under a sparse token budget, mask optimization does not readily steer predictions toward unsupported wrong answers.

(ii)~\emph{Cross-backbone transfer}:
We next test whether the selected tokens capture general visual evidence or model-specific shortcuts from optimization.
When we transfer masks optimized on LLaVA-OneVision-7B to LLaVA-Video-7B, Qwen2.5-VL-7B, and Qwen3-VL-8B on visually dependent questions (with grid-aligned token mapping for Qwen backbones), true $Y^*$ masks retain over $90\%$ accuracy ($90.1\%$--$93.1\%$), whereas wrong-answer masks (from (i)) fail to transfer the target wrong option ($3.9\%$--$12.4\%$) as shown in \cref{fig:mask}b.
This suggests that \qevidence captures transferable visual cues rather than backbone-specific artifacts.

(iii)~\emph{Causal intervention via token removal:}
Finally, we test whether removing \qevidence tokens degrades predictions more than removing random or high query-to-visual attention tokens (\cref{tab:qevidence_intervention}).
Deleting only the top-$1\%$ visual tokens on NExT-QA Val (LLaVA-OneVision-7B) leaves accuracy virtually unchanged under random or attention removal ($80.44\%$ and $80.56\%$ vs.\ $80.40\%$ full), whereas removing \qevidence tokens drops accuracy to $71.26\%$.
On visually dependent questions (solved with all tokens), \qevidence removal drops accuracy from $100\%$ to $83.24\%$, vs.\ $99.39\%$ and $99.28\%$ for random and attention.
Thus, \qevidence identifies tokens that the model relies on much more strongly than high-attention tokens.
We include our additional validations and findings on \qevidence in the Appendix.

\section{MatryoVid}
\label{sec:ours}

\begin{figure*}[t]
  \centering
  \includegraphics[width=\linewidth]{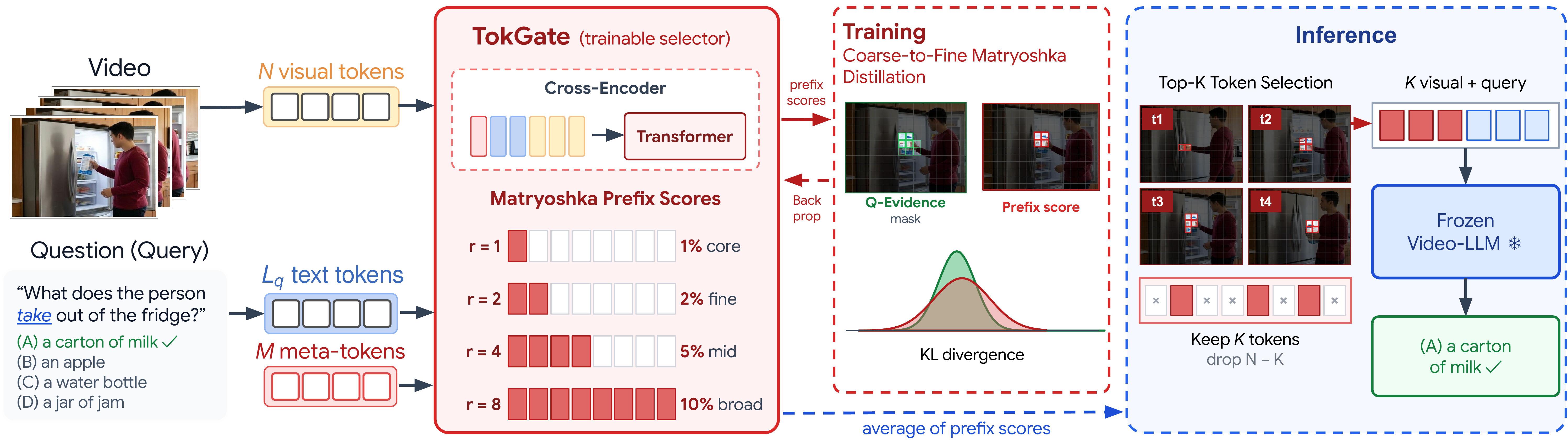}
  \caption{\textbf{Overview of the \matryovid framework.} \textbf{(Left)} \textsc{TokGate} processes $N$ visual tokens, $L_q$ query text tokens, and $M$ learnable meta-tokens via a lightweight cross-encoder to produce nested Matryoshka prefix scores ($r \in \{1, 2, 4, 8\}$, spanning $1\%$ core cues to $10\%$ broad context). \textbf{(Center)} During training, each prefix score distribution is distilled from its corresponding calibrated \qevidence target via KL divergence. \textbf{(Right)} At inference, average prefix scores select $K$ visual tokens (dropping $N - K$) prior to the frozen Video-LLM.}
  \label{fig:ours_architecture}
\end{figure*}

\qevidence shows that ${\sim}1\%$ of visual tokens often suffice, but finding them requires ground-truth answers and offline optimization.
To enable fast test-time compression, we propose \matryovid (\cref{fig:ours_architecture}), which predicts token importance from videos and questions alone.
Specifically, \matryovid calibrates raw \qevidence masks into clean token labels, trains a lightweight query-conditioned selector (\tokgate) across multiple budgets via Matryoshka learning, and drops low-ranked tokens before the LLM at inference, while supporting hybrid In-LLM pruning and dynamic per-query budgets.

\subsection{Reliable Q-Evidence Supervision}
\label{subsec:label_filtering}
We observe that raw \qevidence masks can ground visual evidences, but they are not yet clean labels for supervision. 
First, we discard unconverged runs where mask optimization fails to reach the ground-truth answer.
Next, because masks that flip an initially wrong full-token answer retain broader context, we apply a strict threshold to strip away residual background tokens.
Finally, we combine the masks of the four backbones by consensus to reduce single-model noise, rescaling surviving foreground scores into $(0, 1]$ and setting all other tokens to zero.
This gives the \emph{calibrated \qevidence mask}, which directly supervises our test-time compressor.

\subsection{TokGate Architecture}
\label{subsec:tokgate_arch}
To estimate the calibrated \qevidence mask at test time, which serves as the ranking for token selection (\cref{subsec:inference}), TokGate takes $N$ visual embeddings $\mathbf{V} \in \mathbb{R}^{N \times d}$ and $L_q$ query token embeddings $\mathbf{Q} \in \mathbb{R}^{L_q \times d}$, and predicts query-conditioned token importance scores in a lightweight pass.

\paragraph{Multimodal Projection and 3D Positional Encoding.}
We project the visual and query embeddings $\mathbf{V}$ and $\mathbf{Q}$ into a shared compact dimension $d_g$ with layer normalization, and add positional encodings (1D sequence embeddings for query tokens and factorized 3D $(t, h, w)$ embeddings for visual tokens) to obtain $\mathbf{H}_v \in \mathbb{R}^{N \times d_g}$ and $\mathbf{H}_q \in \mathbb{R}^{L_q \times d_g}$.

\paragraph{Cross-Encoding with Query Meta-Tokens.}
We introduce $M$ learnable query meta-tokens $\mathbf{H}_m \in \mathbb{R}^{M \times d_g}$~inspired by \cite{xiao2026metaembed} and pass the concatenated sequence $[\mathbf{H}_m ;\, \mathbf{H}_q ;\, \mathbf{H}_v]$ through a lightweight bidirectional Transformer encoder.
Through joint self-attention, the meta-tokens summarize the query conditioned on the video, while each visual token is contextualized by the query.
This compresses variable-length queries into a fixed number of meta-tokens: unlike pooling into a single vector, multiple meta-tokens keep distinct objects and sub-events apart, and unlike scoring with all $L_q$ query tokens, they filter out non-visual filler words and admit a fixed importance ordering.
Finally, we project and $\ell_2$-normalize the meta-token and visual outputs to compute the cosine similarity matrix $\mathbf{S} \in [-1, 1]^{M \times N}$.

\subsection{Coarse-to-Fine Matryoshka Learning}
\label{subsec:matryoshka_learning}
We aim for elastic budget compression, where a single selector trained once serves any token budget.
To this end, we group the $M$ meta-tokens into nested Matryoshka prefixes~\cite{kusupati2022matryoshka} of lengths $r \in \mathcal{R} \subseteq \{1, \dots, M\}$ and predict a token score at each scale.
From the similarity matrix $\mathbf{S}$, the importance score of visual token $j \in \{1, \dots, N\}$ at scale $r$ is the mean similarity over the first $r$ meta-tokens, $s_{r,j} = \tfrac{1}{r}\sum_{i=1}^{r} S_{i,j}$.

\paragraph{Multi-Granular Q-Evidence Targets.}
\label{subsec:progressive_targets}
To supervise these multi-scale predictions, we prepare a budget-matched target for each prefix from the calibrated \qevidence mask.
The mask assigns graded token importance scores, ranging from pinpoint evidence to supporting context, while keeping irrelevant tokens at zero; we flatten it into $\mathbf{G} \in [0, 1]^N$ over all $N$ visual tokens.
Pairing each prefix length $r$ with a token budget $k_r$, we keep only the top-$k_r$ entries via $\mathbf{Y}_r = \mathbf{G} \odot \mathbb{I}[\mathrm{rank}_{\downarrow}(\mathbf{G}) \le k_r]$, where $\mathrm{rank}_{\downarrow}(\mathbf{G})$ denotes the descending rank in $\mathbf{G}$.
Normalizing each scale into $P^*_r = \mathbf{Y}_r / \|\mathbf{Y}_r\|_1$ yields target distributions with nested support, expanding from core evidence at small $k_r$ to broader context at larger $k_r$.

\paragraph{Training Objective.}
Unlike standard Matryoshka learning~\cite{kusupati2022matryoshka}, which reuses a single static label across all prefixes, we match each prefix score vector $s_r \in \mathbb{R}^N$ to its own target $P^*_r$ via a KL divergence loss with temperature $\tau_s$:
\begin{equation}
  \mathcal{L} = \frac{1}{|\mathcal{R}|} \sum_{r \in \mathcal{R}} \operatorname{KL}\!\left(P^*_r \;\middle\|\; \operatorname{Softmax}\!\left(\frac{s_r}{\tau_s}\right)\right).
  \label{eq:matryovid_loss}
\end{equation}
Because earlier meta-tokens participate in every prefix while later ones enter only at larger scales, the meta-tokens become naturally ordered by priority, capturing decisive evidence first and peripheral context later.

\subsection{Budget-Elastic Inference}
\label{subsec:inference}

\paragraph{Token Selection.}
At test time, we standardize and average $\{s_r\}_{r \in \mathcal{R}}$ into a single score vector $\bar{s} \in \mathbb{R}^N$ and, for any retention ratio $\gamma \in (0, 1]$, retain $K = \lfloor \gamma N \rfloor$ tokens, coupled with lightweight selection refinements such as temporal coverage (details and ablations in Appendix).
Since the targets are nested, core evidence scores high under every prefix while broader context scores high only under longer ones, so $\bar{s}$ ranks tokens from core to context.
All budgets thus share one ranking, and changing the budget, as in our dynamic per-query adaptation, essentially moves the cutoff along it.
Feeding only these $K$ tokens in their original order with native 1D/3D RoPE positions into the LLM directly cuts prefill FLOPs and memory.

\paragraph{Dynamic Per-Query Budget Adaptation.}
Different videos and queries demand different visual token budgets: retaining too few tokens misses required evidence, whereas retaining too many reintroduces distractors that mislead the LLM (Sec.~\ref{subsec:qevidence_validation}).
Since TokGate ranks all tokens in a single pass, changing the budget only moves the cutoff along this ranking.
We therefore attach a lightweight budget head that locates each query's \emph{sweet-spot} budget over a ladder $\gamma_1 < \dots < \gamma_B$ (\cref{fig:dynamic_budget}, right).
Given whether the frozen LLM answers a training query correctly at each budget, a forward scan marks where sufficient evidence first enters, and a backward scan marks where surplus tokens start to distract.
Taking frozen TokGate outputs (meta-token and query embeddings with score statistics) as input, the head predicts both as per-budget probabilities trained with binary cross-entropy.
At test time, we pick the smallest budget inside this window and run the LLM once on the chosen tokens (details in Appendix).

\begin{figure*}[t]
  \centering
  \includegraphics[width=\linewidth]{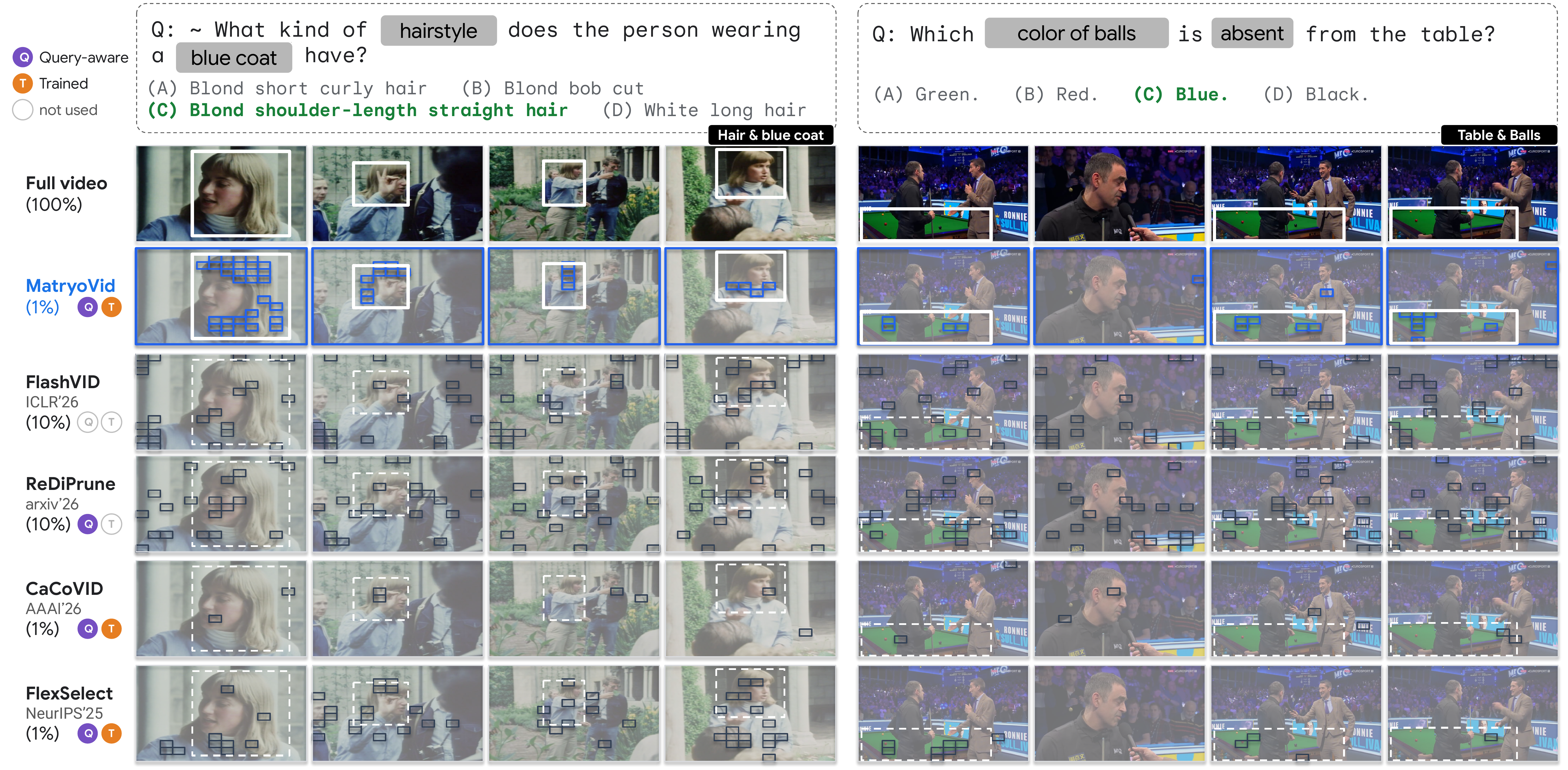}
    \caption{\textbf{Qualitative comparison of selected visual tokens across methods and budgets.} Even with $10\%$ budget, prior baselines mostly attend to generic foreground subjects or background. In contrast, \matryovid (\textsc{TokGate}) at only $1\%$ successfully pinpoints query-relevant spatiotemporal regions, including small peripheral objects (right). White boxes highlight where the VLM should focus, for visualization only.}
  \label{fig:Qualitative}
\end{figure*}

\begin{table}[t]
\centering
\caption{\textbf{8-Benchmark average accuracy (\%) across token budgets on four VLM backbones} (MVBench, LongVideoBench, MLVU, EgoSchema, Video-MME w/o \& w/ sub, MMBench-Video OE (0--3 score judged by Qwen3.5-27B, rescaled by $\times100/3$), and LVBench).
Full and Blind use all and no visual tokens, respectively.
Best overall per backbone is in \textbf{bold}; best Pre-LLM is \underline{underlined}.
CaCoVID and FlexSelect are omitted for Qwen3-VL-8B, as no official weights compatible with its 4096-d LLM are released.}
\label{tab:main}
\setlength{\tabcolsep}{2.3pt}
\setlength{\aboverulesep}{0.24ex}
\setlength{\belowrulesep}{0.33ex}
\renewcommand{\arraystretch}{0.915}
\resizebox{0.88\linewidth}{!}{%
\begin{tabular}{@{}cllcc|ccccc|c}
\toprule
VLM & Stage & Method & Q-Aw. & Train & $0.5\%$ & $1\%$ & $2\%$ & $5\%$ & $10\%$ & Avg $\uparrow$ \\
\midrule
 \multirow{11}{*}[-2pt]{\rotatebox[origin=c]{90}{\begin{tabular}{@{}c@{}}\textbf{LLaVA-OV-7B}\\[-1.5pt]{\scriptsize(Full: $56.77$ / Blind: $39.29$)}\end{tabular}}} & \multirow{7}{*}{\scriptsize Pre-LLM} & HoliTom~\cite{shao2026holitom}~{\scriptsize\textcolor{black!55}{[NeurIPS'25]}} & $\times$ & $\times$ & 42.56 & 44.94 & 47.80 & 52.18 & 54.81 & 48.46 \\
  &  & FlashVID~\cite{fan2026flashvid}~{\scriptsize\textcolor{black!55}{[ICLR'26]}} & $\times$ & $\times$ & 42.23 & 41.92 & 47.03 & 52.07 & 54.60 & 47.57 \\
  &  & KiToke~\cite{huang2026kitoke}~{\scriptsize\textcolor{black!55}{[arXiv'26]}} & $\times$ & $\times$ & 45.36 & 48.41 & 50.83 & 53.09 & 54.39 & 50.42 \\
  &  & ReDiPrune~\cite{yu2026rediprune}~{\scriptsize\textcolor{black!55}{[arXiv'26]}} & $\checkmark$ & $\times$ & 43.97 & 46.43 & 48.91 & 52.50 & 53.87 & 49.14 \\
  &  & CaCoVID~\cite{ma2026contribution}~{\scriptsize\textcolor{black!55}{[AAAI'26]}} & $\checkmark$ & $\checkmark$ & 45.58 & 47.93 & 50.56 & 52.78 & 54.59 & 50.29 \\
  &  & FlexSelect~\cite{zhang2025flexselect}~{\scriptsize\textcolor{black!55}{[NeurIPS'25]}} & $\checkmark$ & $\checkmark$ & 47.74 & 49.78 & 51.87 & 53.75 & 55.39 & 51.71 \\
  &  & \cellcolor{blue!8}\textsc{MatryoVid} & \cellcolor{blue!8}$\checkmark$ & \cellcolor{blue!8}$\checkmark$ & \cellcolor{blue!8}\underline{52.32} & \cellcolor{blue!8}\underline{53.90} & \cellcolor{blue!8}\underline{55.04} & \cellcolor{blue!8}\underline{56.07} & \cellcolor{blue!8}\underline{56.60} & \cellcolor{blue!8}\underline{54.79} \\
\cmidrule(l){2-11}
  & \multirow{4}{*}{\begin{tabular}{@{}l@{}}\scriptsize Pre + In\\[-1.5pt]\scriptsize LLM\end{tabular}} & HoliTom~\cite{shao2026holitom}~{\scriptsize\textcolor{black!55}{[NeurIPS'25]}} & $\checkmark$ & $\times$ & 44.93 & 47.87 & 51.29 & 54.74 & 55.98 & 50.96 \\
  &  & FlashVID~\cite{fan2026flashvid}~{\scriptsize\textcolor{black!55}{[ICLR'26]}} & $\checkmark$ & $\times$ & 45.80 & 50.21 & 53.37 & 55.75 & 56.49 & 52.32 \\
  &  & \cellcolor{blue!8}\textsc{MatryoVid} (+HoliTom) & \cellcolor{blue!8}$\checkmark$ & \cellcolor{blue!8}$\checkmark$ & \cellcolor{blue!8}53.20 & \cellcolor{blue!8}54.30 & \cellcolor{blue!8}54.98 & \cellcolor{blue!8}56.08 & \cellcolor{blue!8}\textbf{56.72} & \cellcolor{blue!8}55.06 \\
  &  & \cellcolor{blue!8}\textsc{MatryoVid} (+FlashVID) & \cellcolor{blue!8}$\checkmark$ & \cellcolor{blue!8}$\checkmark$ & \cellcolor{blue!8}\textbf{54.03} & \cellcolor{blue!8}\textbf{54.96} & \cellcolor{blue!8}\textbf{55.97} & \cellcolor{blue!8}\textbf{56.29} & \cellcolor{blue!8}56.71 & \cellcolor{blue!8}\textbf{55.59} \\
\midrule
 \multirow{11}{*}[-2pt]{\rotatebox[origin=c]{90}{\begin{tabular}{@{}c@{}}\textbf{LLaVA-Video-7B}\\[-1.5pt]{\scriptsize(Full: $58.79$ / Blind: $38.47$)}\end{tabular}}} & \multirow{7}{*}{\scriptsize Pre-LLM} & HoliTom~\cite{shao2026holitom}~{\scriptsize\textcolor{black!55}{[NeurIPS'25]}} & $\times$ & $\times$ & 41.16 & 42.99 & 45.16 & 50.12 & 53.32 & 46.55 \\
  &  & FlashVID~\cite{fan2026flashvid}~{\scriptsize\textcolor{black!55}{[ICLR'26]}} & $\times$ & $\times$ & 41.04 & 41.29 & 45.21 & 50.68 & 53.24 & 46.29 \\
  &  & KiToke~\cite{huang2026kitoke}~{\scriptsize\textcolor{black!55}{[arXiv'26]}} & $\times$ & $\times$ & 45.30 & 47.95 & 50.45 & 53.13 & 54.76 & 50.32 \\
  &  & ReDiPrune~\cite{yu2026rediprune}~{\scriptsize\textcolor{black!55}{[arXiv'26]}} & $\checkmark$ & $\times$ & 42.55 & 44.75 & 47.57 & 51.18 & 52.82 & 47.77 \\
  &  & CaCoVID~\cite{ma2026contribution}~{\scriptsize\textcolor{black!55}{[AAAI'26]}} & $\checkmark$ & $\checkmark$ & 45.42 & 47.42 & 49.94 & 52.78 & 54.69 & 50.05 \\
  &  & FlexSelect~\cite{zhang2025flexselect}~{\scriptsize\textcolor{black!55}{[NeurIPS'25]}} & $\checkmark$ & $\checkmark$ & 47.50 & 49.55 & 51.65 & 54.01 & 56.09 & 51.76 \\
  &  & \cellcolor{blue!8}\textsc{MatryoVid} & \cellcolor{blue!8}$\checkmark$ & \cellcolor{blue!8}$\checkmark$ & \cellcolor{blue!8}\underline{50.51} & \cellcolor{blue!8}\underline{52.87} & \cellcolor{blue!8}\underline{54.60} & \cellcolor{blue!8}\underline{56.41} & \cellcolor{blue!8}\underline{57.41} & \cellcolor{blue!8}\underline{54.36} \\
\cmidrule(l){2-11}
  & \multirow{4}{*}{\begin{tabular}{@{}l@{}}\scriptsize Pre + In\\[-1.5pt]\scriptsize LLM\end{tabular}} & HoliTom~\cite{shao2026holitom}~{\scriptsize\textcolor{black!55}{[NeurIPS'25]}} & $\checkmark$ & $\times$ & 42.88 & 44.90 & 48.36 & 53.20 & 55.26 & 48.92 \\
  &  & FlashVID~\cite{fan2026flashvid}~{\scriptsize\textcolor{black!55}{[ICLR'26]}} & $\checkmark$ & $\times$ & 44.17 & 48.97 & 51.99 & 55.04 & 57.00 & 51.43 \\
  &  & \cellcolor{blue!8}\textsc{MatryoVid} (+HoliTom) & \cellcolor{blue!8}$\checkmark$ & \cellcolor{blue!8}$\checkmark$ & \cellcolor{blue!8}52.50 & \cellcolor{blue!8}54.48 & \cellcolor{blue!8}55.87 & \cellcolor{blue!8}57.55 & \cellcolor{blue!8}58.36 & \cellcolor{blue!8}55.75 \\
  &  & \cellcolor{blue!8}\textsc{MatryoVid} (+FlashVID) & \cellcolor{blue!8}$\checkmark$ & \cellcolor{blue!8}$\checkmark$ & \cellcolor{blue!8}\textbf{53.65} & \cellcolor{blue!8}\textbf{55.56} & \cellcolor{blue!8}\textbf{56.75} & \cellcolor{blue!8}\textbf{58.06} & \cellcolor{blue!8}\textbf{58.60} & \cellcolor{blue!8}\textbf{56.52} \\
\midrule
 \multirow{11}{*}[-2pt]{\rotatebox[origin=c]{90}{\begin{tabular}{@{}c@{}}\textbf{Qwen2.5-VL-7B}\\[-1.5pt]{\scriptsize(Full: $59.51$ / Blind: $37.55$)}\end{tabular}}} & \multirow{7}{*}{\scriptsize Pre-LLM} & HoliTom~\cite{shao2026holitom}~{\scriptsize\textcolor{black!55}{[NeurIPS'25]}} & $\times$ & $\times$ & 44.07 & 46.78 & 49.28 & 52.77 & 55.26 & 49.63 \\
  &  & FlashVID~\cite{fan2026flashvid}~{\scriptsize\textcolor{black!55}{[ICLR'26]}} & $\times$ & $\times$ & 45.75 & 48.01 & 49.92 & 52.26 & 54.61 & 50.11 \\
  &  & KiToke~\cite{huang2026kitoke}~{\scriptsize\textcolor{black!55}{[arXiv'26]}} & $\times$ & $\times$ & 45.98 & 47.95 & 49.58 & 51.59 & 52.95 & 49.61 \\
  &  & ReDiPrune~\cite{yu2026rediprune}~{\scriptsize\textcolor{black!55}{[arXiv'26]}} & $\checkmark$ & $\times$ & 42.44 & 45.88 & 48.95 & 52.27 & 54.43 & 48.79 \\
  &  & CaCoVID~\cite{ma2026contribution}~{\scriptsize\textcolor{black!55}{[AAAI'26]}} & $\checkmark$ & $\checkmark$ & 44.77 & 47.22 & 49.60 & 52.62 & 54.65 & 49.77 \\
  &  & FlexSelect~\cite{zhang2025flexselect}~{\scriptsize\textcolor{black!55}{[NeurIPS'25]}} & $\checkmark$ & $\checkmark$ & 48.29 & 50.44 & 52.15 & 54.82 & 56.43 & 52.43 \\
  &  & \cellcolor{blue!8}\textsc{MatryoVid} & \cellcolor{blue!8}$\checkmark$ & \cellcolor{blue!8}$\checkmark$ & \cellcolor{blue!8}\underline{49.76} & \cellcolor{blue!8}\underline{51.65} & \cellcolor{blue!8}\underline{53.21} & \cellcolor{blue!8}\underline{55.69} & \cellcolor{blue!8}\underline{56.86} & \cellcolor{blue!8}\underline{53.43} \\
\cmidrule(l){2-11}
  & \multirow{4}{*}{\begin{tabular}{@{}l@{}}\scriptsize Pre + In\\[-1.5pt]\scriptsize LLM\end{tabular}} & HoliTom~\cite{shao2026holitom}~{\scriptsize\textcolor{black!55}{[NeurIPS'25]}} & $\checkmark$ & $\times$ & 46.67 & 49.09 & 51.86 & 55.26 & 57.25 & 52.03 \\
  &  & FlashVID~\cite{fan2026flashvid}~{\scriptsize\textcolor{black!55}{[ICLR'26]}} & $\checkmark$ & $\times$ & 49.38 & 51.32 & 53.29 & 55.56 & 57.25 & 53.36 \\
  &  & \cellcolor{blue!8}\textsc{MatryoVid} (+HoliTom) & \cellcolor{blue!8}$\checkmark$ & \cellcolor{blue!8}$\checkmark$ & \cellcolor{blue!8}51.10 & \cellcolor{blue!8}52.91 & \cellcolor{blue!8}55.06 & \cellcolor{blue!8}56.93 & \cellcolor{blue!8}58.25 & \cellcolor{blue!8}54.85 \\
  &  & \cellcolor{blue!8}\textsc{MatryoVid} (+FlashVID) & \cellcolor{blue!8}$\checkmark$ & \cellcolor{blue!8}$\checkmark$ & \cellcolor{blue!8}\textbf{52.62} & \cellcolor{blue!8}\textbf{54.46} & \cellcolor{blue!8}\textbf{56.07} & \cellcolor{blue!8}\textbf{57.75} & \cellcolor{blue!8}\textbf{58.71} & \cellcolor{blue!8}\textbf{55.92} \\
\midrule
 \multirow{9}{*}[-2pt]{\rotatebox[origin=c]{90}{\begin{tabular}{@{}c@{}}\textbf{Qwen3-VL-8B}\\[-1.5pt]{\scriptsize(Full: $62.52$ / Blind: $39.28$)}\end{tabular}}} & \multirow{5}{*}{\scriptsize Pre-LLM} & HoliTom~\cite{shao2026holitom}~{\scriptsize\textcolor{black!55}{[NeurIPS'25]}} & $\times$ & $\times$ & 42.22 & 44.42 & 47.74 & 53.38 & 57.39 & 49.03 \\
  &  & FlashVID~\cite{fan2026flashvid}~{\scriptsize\textcolor{black!55}{[ICLR'26]}} & $\times$ & $\times$ & 44.49 & 47.33 & 50.69 & 54.64 & 57.14 & 50.86 \\
  &  & KiToke~\cite{huang2026kitoke}~{\scriptsize\textcolor{black!55}{[arXiv'26]}} & $\times$ & $\times$ & 46.54 & 48.90 & 51.19 & 54.96 & 57.37 & 51.79 \\
  &  & ReDiPrune~\cite{yu2026rediprune}~{\scriptsize\textcolor{black!55}{[arXiv'26]}} & $\checkmark$ & $\times$ & 43.46 & 47.50 & 50.65 & 54.52 & 57.28 & 50.68 \\
  &  & \cellcolor{blue!8}\textsc{MatryoVid} & \cellcolor{blue!8}$\checkmark$ & \cellcolor{blue!8}$\checkmark$ & \cellcolor{blue!8}\underline{50.88} & \cellcolor{blue!8}\underline{53.72} & \cellcolor{blue!8}\underline{55.57} & \cellcolor{blue!8}\underline{58.24} & \cellcolor{blue!8}\underline{59.98} & \cellcolor{blue!8}\underline{55.68} \\
\cmidrule(l){2-11}
  & \multirow{4}{*}{\begin{tabular}{@{}l@{}}\scriptsize Pre + In\\[-1.5pt]\scriptsize LLM\end{tabular}} & HoliTom~\cite{shao2026holitom}~{\scriptsize\textcolor{black!55}{[NeurIPS'25]}} & $\checkmark$ & $\times$ & 44.07 & 47.22 & 51.46 & 57.08 & 59.80 & 51.93 \\
  &  & FlashVID~\cite{fan2026flashvid}~{\scriptsize\textcolor{black!55}{[ICLR'26]}} & $\checkmark$ & $\times$ & 49.44 & 52.34 & 55.22 & 58.33 & 60.46 & 55.16 \\
  &  & \cellcolor{blue!8}\textsc{MatryoVid} (+HoliTom) & \cellcolor{blue!8}$\checkmark$ & \cellcolor{blue!8}$\checkmark$ & \cellcolor{blue!8}52.97 & \cellcolor{blue!8}54.90 & \cellcolor{blue!8}57.16 & \cellcolor{blue!8}59.54 & \cellcolor{blue!8}61.10 & \cellcolor{blue!8}57.13 \\
  &  & \cellcolor{blue!8}\textsc{MatryoVid} (+FlashVID) & \cellcolor{blue!8}$\checkmark$ & \cellcolor{blue!8}$\checkmark$ & \cellcolor{blue!8}\textbf{54.13} & \cellcolor{blue!8}\textbf{56.57} & \cellcolor{blue!8}\textbf{58.52} & \cellcolor{blue!8}\textbf{60.59} & \cellcolor{blue!8}\textbf{61.48} & \cellcolor{blue!8}\textbf{58.26} \\
\bottomrule
\end{tabular}%
}
\vspace{-10pt}
\end{table}

\section{Experiments}
\label{sec:experiment}
\label{subsec:exp_setup}

\paragraph{Backbones and Evaluation Benchmarks.}
We evaluate four Video-LLMs, LLaVA-OneVision-7B~\cite{li2024llava}, LLaVA-Video-7B~\cite{zhang2024llava}, Qwen2.5-VL-7B~\cite{bai2025qwen25}, and Qwen3-VL-8B~\cite{bai2025qwen3}, with 32 input frames ($6{,}272$ tokens); \matryovid remains the best or on-par Pre-LLM method at 64 and 128 frames (Appendix).
All models are evaluated on 8 standard Video-QA benchmarks ($7{,}978$ videos, $16{,}959$ questions) ranging from short clips to hour-long videos across 30+ domains: MVBench~\cite{li2024mvbench}, LongVideoBench~\cite{wu2024longvideobench}, MLVU~\cite{zhou2025mlvu}, EgoSchema~\cite{mangalam2023egoschema}, MMBench-Video~\cite{fang2024mmbench} (open-ended), LVBench~\cite{wang2025lvbench}, and Video-MME (w/o \& w/ sub.)~\cite{fu2025video}.

\paragraph{Training Data and Implementation Details.}
For training, we construct Q-Evidence supervision from NExT-QA (train)~\cite{xiao2021next}, and LLaVA-Video-178K~\cite{zhang2024llava}, using $42{,}551$ visually grounded QA pairs ($9{,}763$ videos), strictly disjoint from all evaluation benchmarks.
TokGate ($L=4, M=8$) and the budget head are trained for 10 epochs using AdamW ($\text{lr}=2\times 10^{-4}$, batch size $64$) while keeping all Video-LLM parameters frozen.
A single TokGate checkpoint is trained once and used for all four backbones without per-backbone retraining, by mapping its $32{\times}14{\times}14$ score map to each backbone's native token grid.
All experiments are conducted on NVIDIA A100 and H100 GPUs, with latency and FLOPs profiling standardized on a single H100 GPU while training \textsc{TokGate} takes ${\sim}3$ hours on a single H100 GPU for $10$ epochs (see Appendix for the training data scaling ablations, and detailed benchmark breakdowns).

\paragraph{Retention Budgets.}
We evaluate all methods across five token retention budgets $\gamma \in \{10\%,\allowbreak 5\%,\allowbreak 2\%,\allowbreak 1\%,\allowbreak 0.5\%\}$ under two comparison settings (see Appendix for additional budgets):
(1) \emph{Pre-LLM Compression}, which compresses visual tokens directly to $\gamma$ prior to the LLM, compared against training-free~\cite{shen2026fastvid, yu2026rediprune, yang2025visionzip} and learned~\cite{ma2026contribution, zhang2025flexselect} selectors, as well as HoliTom~\cite{shao2026holitom} and FlashVID~\cite{fan2026flashvid} using only their token reduction stage applied before the LLM; and
(2) \emph{Two-Stage Pre + In-LLM Compression}, where recent methods~\cite{chen2024image, huang2025prunevid, wang2026earlytom, shao2026holitom, fan2026flashvid} retain a larger intermediate pool before the LLM and prune again at a deep LLM layer so the final post-pruning token count matches $\gamma$. Since TokGate operates prior to the LLM and is orthogonal to inner-LLM pruning, we also pair MatryoVid with the exact two-stage schedules of HoliTom ($2.0\times\gamma$ pre-LLM, halved at $L=18$ to $\gamma$) and FlashVID ($3.33\times\gamma$ pre-LLM, pruned by $70\%$ at $L=20$ to $\gamma$) for a fair comparison.

\subsection{Main Results}
\label{subsec:main_results}
\begin{wrapfigure}{R}{0.52\textwidth}
  \centering
  \includegraphics[width=\linewidth]{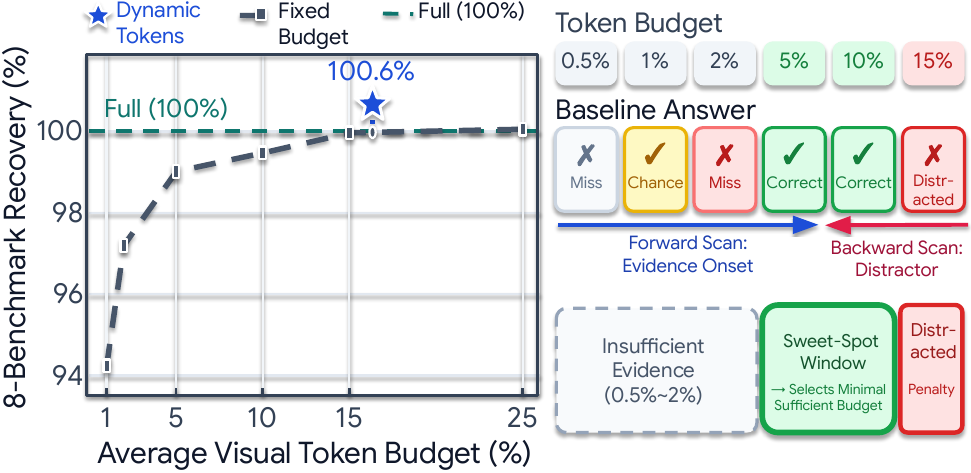}
  \caption{\textbf{Dynamic per-query token budgeting.}
  \textbf{Left:} Across 8 video QA benchmarks, dynamic token selection achieves \textbf{100.6\%} recovery at \textbf{16.3\%} average visual tokens on LLaVA-OV.
  \textbf{Right:} Example of scanning forward for evidence onset and backward for distractor hazard isolates each query's \emph{sweet-spot} window while filtering out early chance hits and late distractors.}
  \label{fig:dynamic_budget}
\end{wrapfigure}

\paragraph{Performance Under Extreme Token Budgets.}
Table~\ref{tab:main} reports the 8-benchmark average accuracy across four Video-LLM backbones and five token budgets; we define recovery (Fig.~\ref{fig:teaser}, Fig.~\ref{fig:dynamic_budget}) as the ratio of this 8-benchmark average to the full-token model's average.
Existing Pre-LLM methods degrade sharply at $0.5\%$--$2\%$ retention, whereas single-stage \matryovid improves the 5-budget mean over the strongest Pre-LLM baseline by $+3.08\%\text{p}$ (percentage points), recovering up to $95\%$ per benchmark at $1\%$ on LLaVA-OV-7B (Fig.~\ref{fig:teaser}a).
Notably, single-stage \matryovid alone surpasses two-stage HoliTom and FlashVID on average across all four backbones.
When paired with In-LLM pruning, \matryovid (+FlashVID) further boosts the 5-budget mean over FlashVID by $+3.51\%\text{p}$ on average across the four backbones (up to $+9.48\%\text{p}$ at $0.5\%$), recovering $99.9\%$ of Full accuracy at $10\%$ on LLaVA-OV-7B.

\paragraph{Prefill Speedup and Pareto Efficiency.}
We report prefill latency, measured on a single H100 from the visual tokens to the first output token, including token selection/compression (\eg, ${\sim}5$\,ms for \textsc{TokGate}) and LLM prefill; visual encoding (${\sim}0.5$\,s per 32-frame video) is identical across all methods and thus excluded. (End-to-end latency improves by $1.3\times$. See Appendix).
Fig.~\ref{fig:ttft-accuracy} compares the prefill speedup over the unpruned Full model ($191.1\text{ ms}$) across all five budgets on LLaVA-OV-7B.
Single-stage \matryovid accelerates prefill by $6.4\times$--$10.7\times$ while achieving $52.3\%$--$56.6\%$ accuracy, whereas selector overhead limits most prior Pre-LLM methods.
Even in the two-stage regime, \matryovid (+In-LLM) achieves nearly $2\times$ faster than FlashVID at higher accuracy across every budget.
Likewise, on LLaVA-Video-7B (Fig.~\ref{fig:teaser}b; $208.6\text{ ms}$ Full prefill latency), both single-stage and two-stage \matryovid form an upper-left Pareto frontier over the prior methods, achieving up to $99.7\%$ Full-token recovery.
Stage-wise breakdowns, end-to-end latency, and complete hardware comparisons are provided in Appendix.

\paragraph{Dynamic Per-Query Budgeting.}
Motivated by our \qevidence finding that optimal retention varies sharply across queries and that excess tokens can act as distractors, we also evaluate dynamic per-query budget allocation on LLaVA-OneVision-7B.
Across the full eight-benchmark suite (Full $56.77\%$), dynamic budgeting likewise reaches $57.11\%$ ($100.6\%$) at $16.3\%$ average tokens, surpassing the highest fixed-budget accuracy ($56.80\%$ at $25\%$) and matched fixed budgets.
These results suggest that allocating more tokens only to complex queries and pruning aggressively on simpler ones improves both efficiency and accuracy beyond any static ratio. More details in Appendix.

\begin{figure*}[t]
  \centering
  \includegraphics[width=\linewidth]{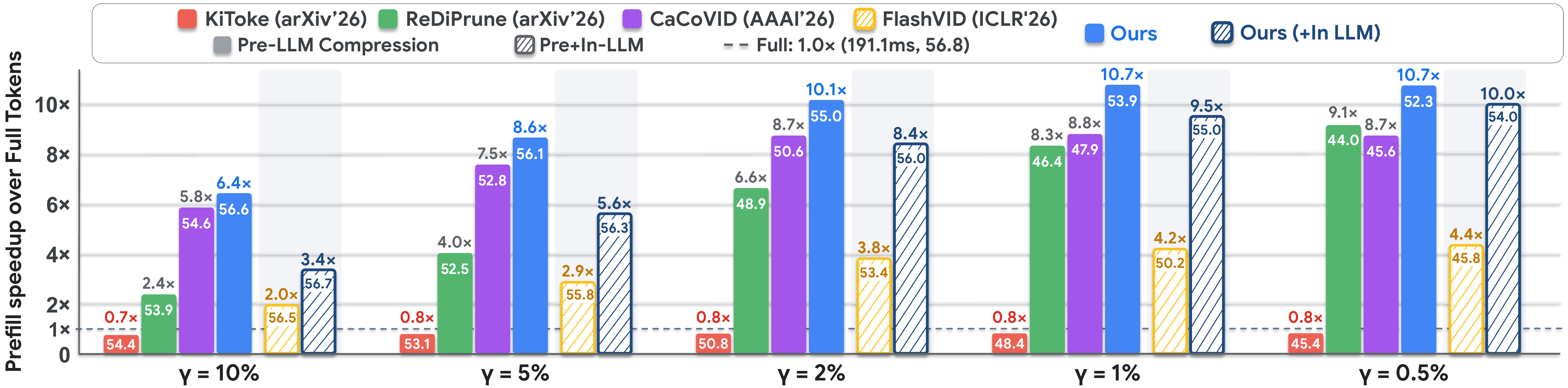}
  \caption{\textbf{ Prefill speedup and accuracy across token retention budgets ($\gamma \in \{10\%,\allowbreak 5\%,\allowbreak 2\%,\allowbreak 1\%,\allowbreak 0.5\%\}$) on LLaVA-OneVision-7B across eight benchmarks.} Bars denote prefill speedup (annotated on top) over the unpruned Full model ($191.1\text{ ms}$, $56.8\%$), with 8-benchmark average accuracy (\%). \matryovid (\textit{Pre-LLM}) achieves $6.4\times\text{--}10.7\times$ speedup while outperforming all plotted Pre-LLM baselines (\eg, KiToke, CaCoVID, ReDiPrune) across every budget. Combined with In-LLM pruning, \matryovid (\textit{Pre+In-LLM}) delivers $3.4\times\text{--}10.0\times$ speedup, nearly $2\times$ faster than FlashVID ($2.0\times\text{--}4.4\times$), with the highest accuracy across all budgets.}
  \label{fig:ttft-accuracy}
\end{figure*}

\paragraph{Qualitative Comparison of Selected Tokens.}
Figure~\ref{fig:Qualitative} compares the tokens selected prior to the LLM.
\matryovid answers both questions correctly by pinpointing the queried visual evidence with only a $1\%$ budget.
All baselines, however, fail on both questions by drifting to irrelevant objects (left) or missing small objects (right).
Even with a $10\%$ budget, FlashVID~\cite{fan2026flashvid} and ReDiPrune~\cite{yu2026rediprune} allocate tokens to salient subjects or background rather than the queried regions.
CaCoVID~\cite{ma2026contribution} and FlexSelect~\cite{zhang2025flexselect}, though trained and query-aware like \matryovid and given the same $1\%$ budget, mostly miss the queried regions.

\subsection{Ablation Studies}
\label{subsec:ablation}
\begin{table}[t]
\centering
\begin{minipage}[t]{0.52\textwidth}
\centering
\caption{
\textbf{Ablation on supervision signal and matryoshka architecture} (LLaVA-OV-7B, 8-benchmark average, \%).
Starting from a cross-encoder trained via LLM attention distillation~\cite{takezoe2026learnpruner,zhang2025flexselect}, we replace the supervision with \qevidence and progressively add query metatokens (\textit{Mtok.}, $M{=}8$), standard static-target \textit{Matryoshka}~\cite{kusupati2022matryoshka}, and our multi-granular (\textit{M-Gran.}) Matryoshka supervision.
}
\label{tab:ablation_arch}
\vspace{2pt}
\setlength{\tabcolsep}{2.2pt}
\renewcommand{\arraystretch}{0.95}
\resizebox{\linewidth}{!}{%
\begin{tabular}{lcccc|ccc}
\toprule
Variant & Q-Evid. & Mtok. & Matry. & M-Gran. & $0.5\%$ & $1\%$ & $2\%$ \\
\midrule
Attn.\ Distill.~\cite{takezoe2026learnpruner,zhang2025flexselect} & $\times$ & $\times$ & $\times$ & $\times$ & 48.95 & 51.26 & 53.56 \\
Q-Evidence & $\checkmark$ & $\times$ & $\times$ & $\times$ & 51.85 & 53.69 & 54.62 \\
+ Metatokens ($M{=}8$) & $\checkmark$ & $\checkmark$ & $\times$ & $\times$ & 51.92 & 53.70 & 54.94 \\
+ Matryoshka~\cite{kusupati2022matryoshka} (Static) & $\checkmark$ & $\checkmark$ & $\checkmark$ & $\times$ & 51.95 & 53.75 & 54.94 \\
\cellcolor{blue!8}\textbf{+ Multi-Gran.\ Matry.\ (Ours)} & \cellcolor{blue!8}$\checkmark$ & \cellcolor{blue!8}$\checkmark$ & \cellcolor{blue!8}$\checkmark$ & \cellcolor{blue!8}$\checkmark$ & \cellcolor{blue!8}\textbf{52.32} & \cellcolor{blue!8}\textbf{53.90} & \cellcolor{blue!8}\textbf{55.04} \\
\bottomrule
\end{tabular}%
}
\end{minipage}%
\hfill
\begin{minipage}[t]{0.45\textwidth}
\centering
\caption{\textbf{1\% token removal test} on Video-MME~\cite{fu2025video} (LLaVA-OV-7B). We physically delete only the top-$1\%$ tokens ranked by each Pre-LLM selector and feed the remaining $99\%$ into the frozen LLM. \emph{Orig.\ Flip} and \emph{Vis.\ Dep.\ Flip} denote the percentage of originally correct and visually dependent predictions that flip to wrong.}
\label{tab:removal_1pct}
\vspace{2pt}
\setlength{\tabcolsep}{5pt}
\renewcommand{\arraystretch}{0.95}
\resizebox{\linewidth}{!}{%
\begin{tabular}{lccc}
\toprule
Removed Top-$1\%$ Selector & All Acc $\downarrow$ & Orig.\ Flip $\uparrow$ & Vis.\ Dep.\ Flip $\uparrow$ \\
\midrule
Full Tokens ($0\%$ removed) & 58.56 & 0.00 & 0.00 \\
\midrule
Random & 58.53 & 0.86 & 1.09 \\
VisionZip~\cite{yang2025visionzip} & 58.70 & 0.57 & 1.00 \\
KiToke~\cite{huang2026kitoke} & 58.63 & 1.14 & 1.57 \\
ReDiPrune~\cite{yu2026rediprune} & 58.30 & 1.27 & 1.99 \\
CaCoVID~\cite{ma2026contribution} & 58.33 & 1.83 & 2.71 \\
FlexSelect~\cite{zhang2025flexselect} & 57.44 & 4.49 & 7.26 \\
\rowcolor{blue!8}
\textbf{\matryovid (Ours)} & \textbf{55.89} & \textbf{8.54} & \textbf{13.11} \\
\bottomrule
\end{tabular}%
}
\end{minipage}
\vspace{-6pt}
\end{table}

\paragraph{Supervision Signal and Matryoshka Meta-Tokens.}
\cref{tab:ablation_arch} isolates each component at extreme budgets.
To validate \qevidence as a supervision signal, we first train the same selector with LLM attention distillation, a signal commonly used in prior work~\cite{takezoe2026learnpruner,zhang2025flexselect}; \qevidence supervision outperforms it by a large margin ($48.95\% \to 51.85\%$ at $0.5\%$, $+2.90\%\text{p}$), confirming that \qevidence is a stronger training signal than attention.
Adding $M{=}8$ meta-tokens and standard static-target Matryoshka brings only marginal changes (at most $+0.32\%\text{p}$ and $+0.05\%\text{p}$), whereas our multi-granular targets improve every budget, most at the tightest one ($51.95\% \to 52.32\%$ at $0.5\%$).
Overall, the full model outperforms the attention-supervised variant by $+3.37\%\text{p}$, $+2.64\%\text{p}$, and $+1.48\%\text{p}$ at $0.5\%$, $1\%$, and $2\%$.

\paragraph{Causal Necessity of Selected Tokens.}
To verify whether \tokgate\ isolates causally decisive tokens on unseen data without answer access, we evaluate a $1\%$ removal test on Video-MME~\cite{fu2025video} ($2{,}700$ questions) with LLaVA-OV-7B, physically deleting only the top-$1\%$ tokens ranked by each Pre-LLM selector while keeping the remaining $99\%$.
As shown in \cref{tab:removal_1pct}, removing the top-$1\%$ tokens of prior Pre-LLM selectors flips only $0.57\%$--$4.49\%$ of originally correct predictions into errors.
In contrast, removing the $1\%$ tokens predicted by \tokgate\ flips $8.54\%$ of originally correct answers, nearly $2\times$ the strongest baseline and $10\times$ random removal ($0.86\%$), confirming that \tokgate\ pinpoints causal visual evidence prior to the LLM.

\section{Conclusion}
\label{sec:conclusion}

In this paper, we showed with \qevidence that ${\sim}1\%$ of visual tokens can suffice for Video-LLMs to answer a query, while surplus tokens often act as distractors.
Building on this, \matryovid distills \qevidence into \textsc{TokGate}, a Pre-LLM selector that ranks tokens from core evidence to broader context and serves any budget ($0.5\%\text{--}10\%$) with a single model, paired with a dynamic per-query budget head.
At a $1\%$ budget, it recovers $86\%\text{--}95\%$ average accuracy across four Video-LLMs and eight benchmarks and accelerates prefill by up to $11.6\times$ on LLaVA-Video-7B; with dynamic budgets, it even matches the full-token model ($100.6\%$ at $16.3\%$ tokens).
Beyond compression, our findings suggest that the key to efficient video understanding is not how many tokens a model sees, but whether it sees the right ones.

\clearpage
\newpage

\paragraph{LLM Usage Statement}
We used Gemini and Claude to find related work, translate parts of the manuscript, polish its language, organize existing code, and check consistency between the manuscript and implementation.
Qwen3.5-27B is also used as an automatic judge for open-ended answers on MMBench-Video.
The authors developed the research ideas, designed the method and experiments, made all implementation and analysis decisions, and drew the scientific conclusions.
We reviewed all AI-assisted work, including manuscript edits, and checked code organization and manuscript consistency against our implementation and experimental procedures. We take responsibility for the final content, including AI-assisted text, claims, and artifacts.

{
    \small
    \bibliography{main}
}

\clearpage
\onecolumn
\providecommand{\thetitle}{Finding the 1\% That Matters for Extreme Video-LLM Compression}
\begin{center}
    {\Large \textbf{\thetitle}\par}
    \vspace{0.5em}
    {\Large Supplementary Material\par}
    \vspace{0.8em}
\end{center}

\appendix
\crefalias{section}{appendix}
\crefalias{subsection}{appendix}
\Crefname{appendix}{Section}{Sections}
\crefname{appendix}{Sec.}{Secs.}
\setcounter{table}{0}
\renewcommand{\thetable}{S\arabic{table}}
\providecommand{\theHtable}{}\renewcommand{\theHtable}{S\arabic{table}}
\setcounter{figure}{0}
\renewcommand{\thefigure}{S\arabic{figure}}
\providecommand{\theHfigure}{}\renewcommand{\theHfigure}{S\arabic{figure}}

\noindent\textbf{Overview.} This supplementary material is organized as follows:
\begin{itemize}\setlength{\itemsep}{2pt}\setlength{\parskip}{0pt}
    \item \textbf{\Cref{sec:suppl_qevidence}:} \qevidence Setup, Sparsity Analysis, and Validations.
    \begin{itemize}\setlength{\itemsep}{1pt}\setlength{\parskip}{0pt}
        \item \textbf{\Cref{subsec:suppl_qe_setup}:} Gate optimization schedule and equivalence between log-gate bias and physical token deletion.
        \item \textbf{\Cref{subsec:suppl_qe_stats}:} Gate $m_j$ distribution, token/frame breakdown across full-token correct and full-token wrong questions, and category-level token and frame analysis (\Cref{tab:suppl_qe_stats,tab:suppl_qe_categories}, \Cref{fig:sup_qe_dist}).
        \item \textbf{\Cref{subsec:suppl_qe_validations}:} Extended validations on wrong-answer controls, cross-backbone transfer, causal removal, iterative token removal, and additional control experiments (\Cref{tab:suppl_qe_rw}--\Cref{tab:suppl_qe_knockout}, \Cref{fig:sup_a3_validations}).
    \end{itemize}
    \item \textbf{\Cref{sec:suppl_matryovid}:} \matryovid Calibration, \tokgate Architecture, and Inference Details.
    \begin{itemize}\setlength{\itemsep}{1pt}\setlength{\parskip}{0pt}
        \item \textbf{\Cref{subsec:suppl_calibration}:} Calibrating raw single-backbone \qevidence masks into four-backbone consensus supervision.
        \item \textbf{\Cref{subsec:suppl_tokgate_arch}:} \tokgate cross-encoder architecture, Matryoshka meta-tokens, and training details.
        \item \textbf{\Cref{subsec:suppl_inference}:} Budget-adaptive selection rules, zero-shot grid mapping to Qwen backbones, and the dynamic budget head.
    \end{itemize}
    \item \textbf{\Cref{sec:suppl_eval_setup}:} Evaluation Setup and Baseline Reproduction Details.
    \begin{itemize}\setlength{\itemsep}{1pt}\setlength{\parskip}{0pt}
        \item \textbf{\Cref{subsec:suppl_benchmarks}:} Summary of the eight Video-QA evaluation benchmarks, duration spectrum, skill taxonomy, and scoring protocols (\Cref{tab:suppl_benchmarks}, \Cref{fig:suppl_benchmark_overview}).
        \item \textbf{\Cref{subsec:suppl_baselines}:} Implementation and reproduction details for all training-free, learned, and two-stage baselines.
    \end{itemize}
    \item \textbf{\Cref{sec:suppl_full_results}:} Complete Quantitative Results and Generalization.
    \begin{itemize}\setlength{\itemsep}{1pt}\setlength{\parskip}{0pt}
        \item \textbf{\Cref{subsec:suppl_perbench}:} Complete per-benchmark accuracy tables across all four backbones and five budgets (\Cref{tab:appx_perbench_llava_ov_a}--\Cref{tab:appx_perbench_qwen3vl_b}).
        \item \textbf{\Cref{subsec:suppl_blind_excl}:} Vision-dependent evaluation after removing text-solvable (Blind) questions (\Cref{tab:suppl_blind_excl}).
        \item \textbf{\Cref{subsec:suppl_scaling_and_ext}:} Zero-shot scaling to $64$ and $128$ input frames, extended budget evaluations, and comparison against nine off-the-shelf multimodal retrievers (\Cref{tab:suppl_frame_scaling,tab:suppl_ret8}, \Cref{fig:sup_d3_retrievers}).
    \end{itemize}
    \item \textbf{\Cref{sec:suppl_ablations}:} Additional Ablation Studies.
    \begin{itemize}\setlength{\itemsep}{1pt}\setlength{\parskip}{0pt}
        \item \textbf{\Cref{subsec:suppl_abl_sup}:} Ablations on training supervision signals and multi-granular target construction (\Cref{tab:suppl_abl_supervision}).
        \item \textbf{\Cref{subsec:suppl_abl_sel_query}:} Ablations on query conditioning versus generic prompts and inference selection rules (\Cref{tab:suppl_abl_sel,tab:suppl_abl_qagn_ov}).
        \item \textbf{\Cref{subsec:suppl_abl_dynamic}:} Dynamic per-query budget trade-off and head design ablations (\Cref{fig:sup_e3_lambda_sweep}, \Cref{tab:suppl_abl_dyn}).
    \end{itemize}
    \item \textbf{\Cref{sec:suppl_efficiency}:} Stage-Wise Prefill Latency, End-to-End Timing, and Hardware Analysis.
    \begin{itemize}\setlength{\itemsep}{1pt}\setlength{\parskip}{0pt}
        \item \textbf{\Cref{subsec:suppl_ttft_stages}:} Stage-wise H100 latency decomposition, selector overhead, and timing stability (\Cref{tab:suppl_ttft_stages,tab:suppl_ttft_baselines}).
        \item \textbf{\Cref{subsec:suppl_e2e_flops}:} End-to-end decoding latency, activation memory, FLOPs across all four backbones, and batched prefill throughput (\Cref{tab:suppl_e2e_flops}, \Cref{fig:sup_f2_efficiency}).
    \end{itemize}
    \item \textbf{\Cref{sec:suppl_qualitative}:} Qualitative Visualizations of \qevidence Masks and \tokgate Selections (\Cref{fig:sup_fig1}--\Cref{fig:sup_fig10}).
    \item \textbf{\Cref{sec:suppl_limitations}:} Limitations, Discussions, and Future Directions.
\end{itemize}
\vspace{0.3em}
\hrule
\vspace{0.6em}

\section{\texorpdfstring{\qevidence}{Q-Evidence}: Setup, Sparsity Analysis, and Validations}
\label{sec:suppl_qevidence}

This section provides the optimization details, sparsity and gate distributions, and extended validation experiments for \qevidence (\Cref{sec:optmask}).

\subsection{Optimization Setup and Equivalence to Physical Token Deletion}
\label{subsec:suppl_qe_setup}

\paragraph{Gate Parameterization and Optimization Schedule.}
Given $T$ frames with $H \times W$ spatial tokens per frame, the vision encoder produces $N = T \times H \times W$ visual tokens $\mathbf{V} = [\mathbf{v}_1, \dots, \mathbf{v}_N]^\top \in \mathbb{R}^{N \times d}$. For a question $\mathbf{Q}$ and ground-truth answer $Y^*$, we assign a learnable scalar $z_j \in \mathbb{R}$ to each visual token $\mathbf{v}_j$ and map it to a soft gate $m_j = \sigma(z_j / \tau) \in (0, 1)$.
With all Video-LLM weights frozen, we initialize $z_j = 0$ ($m_j = 0.5$) and optimize $\mathbf{z}$ for up to $150$ steps using Adam ($\text{lr} = 0.1$) under \Cref{eq:optmask_obj}:
\begin{equation}
    \min_{\mathbf{z} \in \mathbb{R}^{N}} \; \mathcal{L}_{\text{CE}}\!\left(Y^* \;\middle|\; \mathbf{V},\, \mathbf{Q},\, \mathbf{m}\right) + \frac{1}{N} \sum_{j=1}^{N} m_j.
    \label{eq:suppl_optmask}
\end{equation}
Over the $150$-step schedule, $\tau$ is linearly annealed from $1.0$ to $0.1$ so the gates sharpen toward $\{0, 1\}$, with early stopping once both the loss and kept-token ratio stabilize.

\paragraph{Equivalence Between Log-Gate Bias and Physical Token Deletion.}
To stay compatible with FlashAttention, some learnable selectors multiply visual embeddings directly by a soft mask ($\tilde{\mathbf{v}}_j = m_j \mathbf{v}_j$)~\cite{zhu2025visionselector}. In modern Video-LLMs, however, scaling input embeddings does not remove tokens: RMSNorm rescales every token vector back to unit norm (canceling any $m_j > 0$), and even a zeroed vector ($m_j = 0$) still produces an attention logit of $0$ and contributes $\exp(0) = 1$ to the Softmax denominator in every layer. This creates a train--test mismatch once tokens are physically dropped.

Prior dynamic pruning methods avoid this issue by masking tokens inside Attention Softmax via $\exp(\text{score}) \cdot m_j$, which adds $b_j = \log m_j$ to the attention logit~\cite{rao2021dynamicvit,huang2025dynamic}. Those methods, however, train a selector or backbone end-to-end with Gumbel-Softmax, which is unstable over thousands of video tokens and relies on an explicit $L \times L$ attention mask that disables FlashAttention at video lengths ($L > 6{,}300$). We instead run continuous log-gate optimization offline per sample to extract minimal evidence masks, and distill those masks into \tokgate.

To apply the continuous log-gate bias ($b_j = \log m_j$ for visual keys and $b_j = 0$ for text tokens) inside FlashAttention / SDPA without materializing an $L \times L$ mask, we fold $b_j$ into the query--key dot product. After applying RoPE to each query $\mathbf{q}_i \in \mathbb{R}^{d_k}$ and key $\mathbf{k}_j \in \mathbb{R}^{d_k}$ (head dimension $d_k$), we append a constant entry to the query and $b_j$ to the key, zero-padding both to $d_{\text{ext}}$ (the next multiple of $8$, as required by FlashAttention kernels):
\begin{equation}
    \tilde{\mathbf{q}}_i = \Big[\, \sqrt{\tfrac{d_{\text{ext}}}{d_k}}\,\mathbf{q}_i \;\Big\|\; \mathbf{0} \;\Big\|\; \sqrt{d_{\text{ext}}} \,\Big] \in \mathbb{R}^{d_{\text{ext}}}, \qquad
    \tilde{\mathbf{k}}_j = \big[\, \mathbf{k}_j \;\big\|\; \mathbf{0} \;\big\|\; b_j \,\big] \in \mathbb{R}^{d_{\text{ext}}}.
    \label{eq:suppl_keydim}
\end{equation}
When FlashAttention divides their dot product by $\sqrt{d_{\text{ext}}}$, the rescaling factors cancel and recover the exact gated logit:
\begin{equation}
    \frac{\tilde{\mathbf{q}}_i^\top \tilde{\mathbf{k}}_j}{\sqrt{d_{\text{ext}}}} = \frac{\mathbf{q}_i^\top \mathbf{k}_j}{\sqrt{d_k}} + b_j,
\end{equation}
giving $\exp(\mathbf{q}_i^\top \mathbf{k}_j / \sqrt{d_k} + \log m_j) = m_j \exp(\mathbf{q}_i^\top \mathbf{k}_j / \sqrt{d_k})$.
After optimization, binarizing at $0.5$ ($z_j > 0$) leaves kept tokens ($m_j = 1, b_j = 0$) with their original attention weights while dropped tokens ($m_j = 0, b_j \to -\infty$) contribute zero to both the numerator and denominator of Softmax. Because kept tokens retain their original 1D or 3D RoPE position IDs, this binary limit is identical to physically deleting the dropped tokens from the input sequence. All \qevidence numbers in the main paper and supplement are measured after physically removing all tokens with $m_j \le 0.5$.

\subsection{Sparsity, Gate Distribution, and Category Breakdown}
\label{subsec:suppl_qe_stats}

We run \qevidence on four Video-LLMs, LLaVA-OneVision-7B~\cite{li2024llava}, LLaVA-Video-7B~\cite{zhang2024llava}, Qwen2.5-VL-7B~\cite{bai2025qwen25}, and Qwen3-VL-8B~\cite{bai2025qwen3}, over NExT-QA~\cite{xiao2021next} and LLaVA-Video-178K~\cite{zhang2024llava}.

\begin{figure}[!htbp]
\centering
\includegraphics[width=\textwidth]{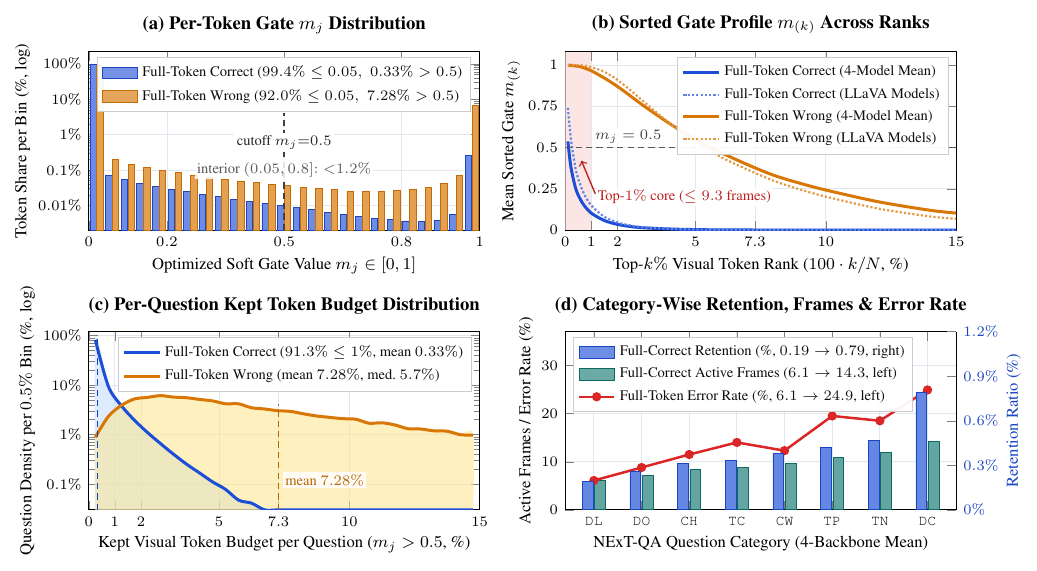}
\vspace{-4pt}
\caption{\textbf{\qevidence gate ($m_j$), token budget, and category distributions for full-token correct vs.\ full-token wrong questions} across four Video-LLMs and two datasets. \textbf{(a)} Per-token soft gate distribution $m_j \in [0, 1]$ (log scale), concentrated near $0$ and $1$ ($<1.2\%$ mass in $(0.05, 0.80]$). \textbf{(b)} Mean sorted gate profile $m_{(k)}$ over the top-$15\%$ ranks: full-token correct masks cross $0.5$ at $0.33\%$, while full-token wrong masks decay slowly out to $7.28\%$ with their top-$1\%$ core within $\le 9.3$ frames. \textbf{(c)} Per-question kept token budget density ($m_j > 0.5$). \textbf{(d)} Category-wise retention ratio (\%), active frames, and full-token error rate on NExT-QA.}
\label{fig:sup_qe_dist}
\end{figure}

\paragraph{Full-Token Correct vs.\ Full-Token Wrong Token Budgets.}
Following \Cref{subsec:qevidence_validation}, we separate questions by whether the unpruned Video-LLM (given $100\%$ of visual tokens) already answers correctly (\emph{full-token correct}) or initially fails (\emph{full-token wrong}), and inspect the kept-token budgets in \Cref{tab:suppl_qe_stats} and \Cref{fig:sup_qe_dist}c.
On full-token correct questions, thresholding at $m_j > 0.5$ retains just $0.33\%$ of visual tokens on average ($20.5$ mean / $8.6$ median tokens across models), with per-question budgets heavily concentrated below $1\%$: $81.9\%$ keep $\le 0.5\%$, $91.3\%$ keep $\le 1\%$, and $97.1\%$ keep $\le 2\%$.
On full-token wrong questions, where unpruned inference is misled by competing scenes, pruning flips the prediction to the ground-truth answer $Y^*$ on $99.5\%$ of cases ($99.1\%$--$99.9\%$ across backbones) while keeping $7.28\%$ of tokens on average ($433$ mean / $328$ median tokens; $5.7\%$ median budget in \Cref{fig:sup_qe_dist}c), with $45.3\%$ keeping $\le 5\%$ and $75.7\%$ keeping $\le 10\%$.

\paragraph{Gate Value ($m_j$) Distribution and the Longer Tail on Full-Token Wrong Questions.}
\Cref{fig:sup_qe_dist}(a,b) plots the optimized soft gates $m_j \in (0, 1)$ across values and sorted ranks.
Because $\tau$ anneals down to $0.1$, both groups converge to sharp U-shaped distributions (\Cref{fig:sup_qe_dist}a): across the four backbones, $99.4\%$ of tokens on full-token correct questions and $92.0\%$ on full-token wrong questions fall below $m_j \le 0.05$, while fewer than $0.4\%$ and $1.2\%$, respectively, lie in the middle range $(0.05, 0.80]$. Even binarizing at $m_j > 0.5$ therefore introduces almost no discretization gap when evaluating \qevidence masks.

\Cref{fig:sup_qe_dist}b shows that while full-token correct masks drop sharply after $0.33\%$, full-token wrong masks decay slowly and stay above $0.5$ out to $k \approx 7.3\%$. This broader tail comes from how optimization starts and stops, rather than from needing $22\times$ more visual evidence. Every gate starts at $z_j = 0$ ($m_j = 0.5$). When the full-token model is already correct, the cross-entropy loss is low from the first step, so the $\ell_1$ sparsity penalty pushes almost all non-essential tokens to zero, leaving only the $0.33\%$ essential tokens above $0.5$. When the full-token model initially fails, however, optimization first focuses on suppressing the specific distractor frames that cause the wrong answer. Once those distractors are removed and the prediction flips to $Y^*$, the cross-entropy loss drops near zero and early stopping ends optimization before the $\ell_1$ penalty pushes every neutral background token below $0.5$. As a result, tokens with $m_j > 0.5$ remain spread across $29.4$--$31.1$ of the $32$ frames ($30.3$ mean), whereas taking only the top-$1\%$ highest-scoring tokens collapses them into $8.2$--$11.6$ frames ($9.3$ mean), close to the $8.2$ active frames of full-token correct masks (\Cref{tab:suppl_qe_stats}, right). Because this tail consists mainly of neutral background patches, we apply a stricter foreground cutoff $\tau_{\text{fix}}$ to error-recovery masks when building training labels for \tokgate (\Cref{subsec:suppl_calibration}).

\begin{table}[!htbp]
\centering\scriptsize
\caption{\textbf{Per-backbone \qevidence token counts, budget distributions, and active frames across full-token correct and full-token wrong questions ($m_j > 0.5$).} \emph{All Questions} matches \Cref{subsec:qevidence_validation} ($96.1\%$ accuracy at $1.18\%$ mean tokens). For \emph{Full-Token Correct} (answered correctly with $100\%$ tokens), we report mean/median retention (\%), token counts, and cumulative shares requiring $\le 0.5\%$, $\le 1\%$, and $\le 2\%$ tokens. For \emph{Full-Token Wrong} (initially wrong with $100\%$ tokens), we report error-fix rate ($99.5\%$ mean), retention (\%), token counts, and shares requiring $\le 5\%$ and $\le 10\%$ tokens. Rightmost columns compare active frames (32-frame equivalent): full-token wrong masks leave background tokens above $0.5$ across $30.3$ frames, but their top-$1\%$ tokens localize to $9.3$ frames, close to full-token correct masks ($8.2$ frames).}
\label{tab:suppl_qe_stats}
\setlength{\tabcolsep}{3.0pt}
\resizebox{\textwidth}{!}{%
\begin{tabular}{@{}ll|cc|cccc|cccc|cc@{}}
\toprule
\multirow{2}{*}{Dataset} & \multirow{2}{*}{Backbone} & \multicolumn{2}{c|}{All Questions} & \multicolumn{4}{c|}{Full-Token Correct} & \multicolumn{4}{c|}{Full-Token Wrong (Error Recovery)} & \multicolumn{2}{c}{Active Frames (32f eq.)} \\
\cmidrule(lr){3-4}\cmidrule(lr){5-8}\cmidrule(lr){9-12}\cmidrule(lr){13-14}
 & & Acc (\%) & Keep (\%) & Acc (\%) & Mean/Med (\%) & Mean/Med Tok & $\le 0.5 / 1 / 2\%$ (\%) & Fix (\%) & Keep (\%) & Mean/Med Tok & $\le 5 / 10\%$ (\%) & Full-Correct & Full-Wrong ($m{>}0.5 \to \text{Top-}1\%$) \\
\midrule
\multirow{4}{*}{NExT-QA}
 & LLaVA-OV-7B    & 99.87 & 1.84 & 99.93 & 0.62 / 0.38 & 39.0 / 24 & 60.1 / 81.6 / 94.8 & 99.61 & 7.04 & 438 / 347 & 45.2 / 77.1 & 13.5 & $30.6 \to 8.5$ \\
 & LLaVA-Video-7B & 99.58 & 1.22 & 99.63 & 0.45 / 0.26 & 28.5 / 16 & 74.5 / 89.3 / 96.8 & 99.11 & 7.36 & 453 / 361 & 43.4 / 75.7 & 10.5 & $30.6 \to 8.2$ \\
 & Qwen2.5-VL-7B  & 96.71 & 0.62 & 96.51 & 0.30 / 0.10 & 15.2 / 5  & 85.6 / 93.1 / 97.4 & 99.80 & 5.78 & 280 / 208 & 56.4 / 84.1 & 10.3 & $30.5 \to 11.6$ \\
 & Qwen3-VL-8B    & 87.16 & 1.59 & 84.93 & 0.11 / 0.02 & 4.5 / 1   & 94.8 / 97.7 / 99.3 & 99.26 & 9.67 & 391 / 285 & 37.7 / 60.6 & 3.8  & $30.2 \to 10.0$ \\
\midrule
\multirow{4}{*}{LLaVA-Video-178K}
 & LLaVA-OV-7B    & 99.28 & 1.39 & 99.25 & 0.47 / 0.21 & 29.2 / 13 & 74.0 / 87.2 / 95.7 & 99.43 & 6.55 & 408 / 331 & 47.1 / 80.9 & 9.5  & $29.4 \to 8.5$ \\
 & LLaVA-Video-7B & 98.74 & 0.75 & 98.71 & 0.28 / 0.10 & 17.7 / 6  & 86.0 / 93.1 / 97.6 & 99.14 & 6.39 & 396 / 330 & 47.4 / 83.1 & 6.0  & $29.4 \to 8.3$ \\
 & Qwen2.5-VL-7B  & 97.11 & 1.10 & 96.75 & 0.35 / 0.05 & 25.0 / 4  & 83.9 / 90.3 / 95.5 & 99.88 & 7.00 & 527 / 390 & 43.6 / 77.2 & 9.4  & $31.1 \to 8.9$ \\
 & Qwen3-VL-8B    & 90.34 & 0.97 & 89.25 & 0.08 / 0.00 & 4.9 / 0   & 96.2 / 98.1 / 99.4 & 99.42 & 8.45 & 568 / 372 & 41.5 / 66.5 & 2.6  & $30.3 \to 10.5$ \\
\midrule
\rowcolor{blue!6}\multicolumn{2}{@{}l|}{\textbf{8-Cell Mean (Main Paper)}} & \textbf{96.10} & \textbf{1.18} & \textbf{95.62} & \textbf{0.33 / 0.14} & \textbf{20.5 / 8.6} & \textbf{81.9 / 91.3 / 97.1} & \textbf{99.46} & \textbf{7.28} & \textbf{433 / 328} & \textbf{45.3 / 75.7} & \textbf{8.2} & \textbf{30.3 $\to$ 9.3} \\
\bottomrule
\end{tabular}}
\end{table}

\paragraph{Category-Wise Retention Ratio and Active-Frame Requirements.}
\Cref{tab:suppl_qe_categories} and \Cref{fig:sup_qe_dist}d break down the token retention ratio (\%) and active frames each NExT-QA question type uses across the four backbones, along with the full-token error rate.
Static location and object queries (\texttt{DL}, \texttt{DO}) can usually be answered from a single clear view; on full-token correct questions, they retain only $0.19\%$ and $0.26\%$ of visual tokens across $6.1$ and $7.2$ frames on average, with the lowest full-token error rates ($6.1\%$ and $8.8\%$).
Causal and current-action queries (\texttt{CH}, \texttt{TC}, \texttt{CW}) link an action to its cause or effect across multiple moments, raising retention to $0.31\%$--$0.38\%$ across $8.4$--$9.6$ frames ($11.5\%$--$14.0\%$ error rate).
Temporal ordering queries (\texttt{TP}, \texttt{TN}) require comparing two separate action segments (\emph{before} or \emph{after} a reference event), using $0.42\%$ and $0.47\%$ of tokens across $10.9$ and $12.0$ frames; competing actions elsewhere in the clip push full-token errors up to $18.5\%$--$19.5\%$.

Counting (\texttt{DC}) is the most demanding category, requiring $4.2\times$ higher token retention ($0.79\%$) and $2.3\times$ more active frames ($14.3$) than \texttt{DL} because distinct instances or repeated actions cannot be captured in one keyframe, and showing the highest full-token error rate ($24.9\%$). Across all categories, however, the top-$1\%$ highest-scoring tokens on full-token wrong questions still stay within $7.7$--$11.2$ frames (\Cref{tab:suppl_qe_categories}, rightmost column). On LLaVA-Video-178K, the share of full-token errors recovered by pruning also rises with video length ($26.9\% \to 32.6\% \to 36.8\% \to 37.0\%$ from $0$--$30$\,s to $2$--$3$\,min on LLaVA-OV-7B). This $4\times$ variation in required token ratio and frames across query types motivates \matryovid's multi-budget Matryoshka prefixes and dynamic per-query budget head.

\begin{table}[!htbp]
\centering\scriptsize
\caption{\textbf{Category-wise token retention ratio (\%), active frames (32-frame equivalent), and full-token error rate across NExT-QA question types.} For each backbone, entries report mean retention ratio (\%) / active frames on full-token correct questions, followed in parentheses by the share of questions where unpruned full-token inference initially fails and is recovered by pruning (\emph{Err.\ \%}). Rightmost columns report the 4-backbone mean on full-token correct questions (\emph{Ret.\ \% / Frames}) and on full-token wrong questions (\emph{Ret.\ \% / Top-$1\%$ Core Frames (Err.\ \%)}). Retention ratio and active frames scale monotonically from static location (\texttt{DL}) to temporal ordering (\texttt{TP}, \texttt{TN}) and counting (\texttt{DC}).}
\label{tab:suppl_qe_categories}
\setlength{\tabcolsep}{3.2pt}
\resizebox{\textwidth}{!}{%
\begin{tabular}{@{}l|cccc|cc@{}}
\toprule
\multirow{2}{*}{Question Category} & LLaVA-OV-7B & LLaVA-Video-7B & Qwen2.5-VL-7B & Qwen3-VL-8B & \multicolumn{2}{c}{\textbf{4-Backbone Mean}} \\
\cmidrule(lr){2-5}\cmidrule(lr){6-7}
 & Full-Correct Ret.\ / Frm (Err.\ \%) & Full-Correct Ret.\ / Frm (Err.\ \%) & Full-Correct Ret.\ / Frm (Err.\ \%) & Full-Correct Ret.\ / Frm (Err.\ \%) & Full-Correct Ret.\ / Frm & Full-Wrong Ret.\ / Top-$1\%$ Frm (Err.\ \%) \\
\midrule
Descriptive Location (\texttt{DL})        & 0.33\% / 9.6 (6.9\%)   & 0.25\% / 6.8 (4.7\%)   & 0.11\% / 5.4 (2.5\%)    & 0.06\% / 2.6 (10.3\%) & 0.19\% / 6.1  & 7.63\% / 7.7 (6.1\%)  \\
Descriptive Object / Attr.\ (\texttt{DO}) & 0.47\% / 11.2 (11.4\%) & 0.32\% / 8.1 (7.4\%)   & 0.19\% / 7.0 (4.5\%)    & 0.07\% / 2.7 (11.8\%) & 0.26\% / 7.2  & 7.69\% / 8.3 (8.8\%)  \\
Causal How (\texttt{CH})                  & 0.60\% / 13.2 (17.3\%) & 0.33\% / 9.0 (9.4\%)   & 0.23\% / 8.5 (4.3\%)    & 0.08\% / 3.0 (14.8\%) & 0.31\% / 8.4  & 7.29\% / 9.5 (11.5\%) \\
Temporal Current Action (\texttt{TC})     & 0.54\% / 12.4 (18.5\%) & 0.42\% / 10.2 (11.4\%) & 0.28\% / 9.8 (7.0\%)    & 0.09\% / 3.4 (19.0\%) & 0.33\% / 8.9  & 7.02\% / 10.0 (14.0\%) \\
Causal Why (\texttt{CW})                  & 0.65\% / 13.8 (18.7\%) & 0.48\% / 10.8 (10.2\%) & 0.28\% / 10.2 (4.4\%)   & 0.10\% / 3.5 (16.1\%) & 0.38\% / 9.6  & 8.04\% / 8.8 (12.3\%) \\
Temporal Previous Action (\texttt{TP})    & 0.67\% / 14.6 (27.7\%) & 0.45\% / 11.3 (15.1\%) & 0.42\% / 12.7 (9.7\%)   & 0.13\% / 5.0 (25.5\%) & 0.42\% / 10.9 & 6.49\% / 9.9 (19.5\%) \\
Temporal Next Action (\texttt{TN})        & 0.77\% / 15.8 (25.4\%) & 0.57\% / 13.2 (15.5\%) & 0.41\% / 13.8 (9.4\%)   & 0.15\% / 5.2 (23.8\%) & 0.47\% / 12.0 & 6.33\% / 11.2 (18.5\%) \\
Descriptive Counting (\texttt{DC})        & \textbf{0.96\% / 17.2 (29.5\%)} & \textbf{0.84\% / 15.0 (21.2\%)} & \textbf{0.91\% / 16.8 (20.7\%)} & \textbf{0.47\% / 8.4 (28.0\%)} & \textbf{0.79\% / 14.3} & \textbf{8.01\% / 8.6 (24.9\%)} \\
\bottomrule
\end{tabular}}
\end{table}

\subsection{Extended Validations: Genuine Visual Evidence vs.\ Answer Steering}
\label{subsec:suppl_qe_validations}

\begin{figure}[!htbp]
\centering
\includegraphics[width=\textwidth]{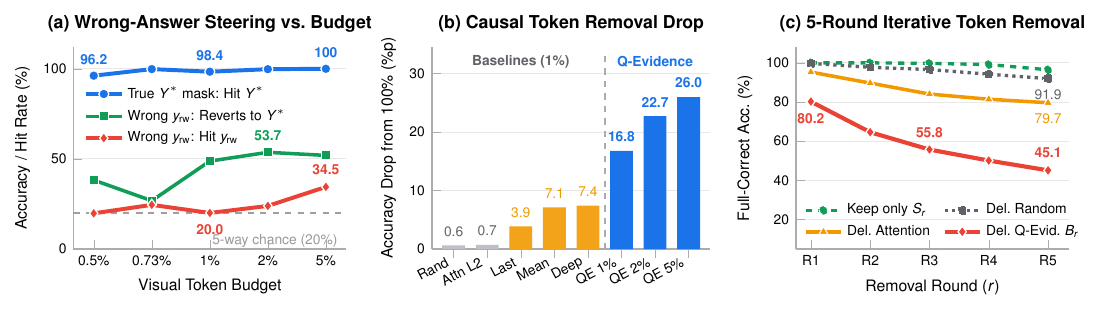}
\vspace{-4pt}
\caption{\textbf{Summary of \qevidence validation experiments on NExT-QA Val full-token correct questions} (LLaVA-OV-7B). \textbf{(a)} Wrong-answer steering across budgets (\Cref{tab:suppl_qe_rw}): true $Y^*$ masks retain $96$--$100\%$ accuracy, whereas wrong-answer masks ($y_{\text{rw}}$) stay near $20\%$ random chance at $1\%$ budget while $48.8\%$ of predictions revert to $Y^*$. \textbf{(b)} Causal token removal (\Cref{tab:suppl_qe_removal_attn}): removing top-$1\%$ \qevidence tokens drops accuracy by $16.8\%\text{p}$ (and up to $26.0\%\text{p}$ at $5\%$), far exceeding random or LLM attention definitions ($0.6$--$7.4\%\text{p}$). \textbf{(c)} 5-round iterative token removal (\Cref{tab:suppl_qe_knockout}): each disjoint subset $S_r$ alone suffices ($96.5$--$100\%$), while cumulatively deleting $B_r$ drops accuracy steadily to $45.1\%$ vs.\ $91.9\%$ (random) and $79.7\%$ (attention).}
\label{fig:sup_a3_validations}
\end{figure}

Because \qevidence uses the ground-truth answer $Y^*$ during mask optimization, a natural question is whether the masks capture genuine visual evidence or merely steer the model toward $Y^*$. We test this in four ways on NExT-QA Val (\Cref{fig:sup_a3_validations}, \Cref{tab:suppl_qe_rw}--\Cref{tab:suppl_qe_knockout}).

\paragraph{(i) Wrong-Answer Steering Across Token Budgets.}
We run the same optimization (\Cref{eq:suppl_optmask}) toward a random wrong option $y_{\text{rw}} \neq Y^*$ on questions that the full-token model answers correctly (LLaVA-OV-7B).
\Cref{tab:suppl_qe_rw} and \Cref{fig:sup_a3_validations}a expand \Cref{fig:mask}b across token budgets. At the $m_j > 0.5$ threshold, true $Y^*$ masks reach $99.83\%$ accuracy while keeping only $0.73\%$ of visual tokens on average, whereas forcing $y_{\text{rw}}$ requires $20.9\%$ of tokens on average ($40.4\times$ median and $28.6\times$ mean more tokens). Even scaling the sparsity term in \Cref{eq:optmask_obj} by $8\times$ still leaves wrong-answer masks at $16.21\%$ median retention.
Across budgets in \Cref{fig:sup_a3_validations}a, true $Y^*$ masks (blue curve) stay at $96.17\%$--$100.00\%$ accuracy from $0.5\%$ to $5\%$ tokens, whereas wrong-answer masks (red curve) hover near the $20\%$ 5-way chance line at $0.5\%$--$2\%$ ($19.81\%$--$23.92\%$) and reach only $34.46\%$ even at $5\%$. At the same time, the green curve shows that even under wrong-answer masks, the model still reverts to predicting the true answer $Y^*$ on $48.78\%$ of questions at $1\%$ budget (and $51.94\%$--$53.66\%$ at $2\%$--$5\%$). Likewise, when we match each question's wrong-answer budget to the exact number of tokens kept by its true $Y^*$ mask ($0.73\%$ on average), the wrong-answer hit rate is only $24.51\%$ versus $99.83\%$ for $Y^*$. Even when $y_{\text{rw}}$ is the model's 2nd-choice option ($n=454$), $1\%$ tokens reach only $43.17\%$ wrong-hit; for rank 3--5 options ($n=1{,}348$), wrong-hit drops to $12.24\%$ while $50.96\%$ of predictions revert to $Y^*$, confirming that while sparse answer-sufficient subsets reliably support true answers, steering the model toward wrong answers is substantially harder at sparse budgets.

\begin{table}[!htbp]
\centering\scriptsize
\caption{\textbf{True answer ($Y^*$) vs.\ random wrong answer ($y_{\text{rw}}$) mask optimization across token budgets} on NExT-QA Val visually dependent full-token correct questions (LLaVA-OV-7B). For each budget and mask target, we report how often the model predicts the targeted wrong option $y_{\text{rw}}$ versus how often it still predicts the true answer $Y^*$. \emph{Matched to $Y^*$ ($m_j > 0.5$)} sets each question's token count to the exact number of tokens with $m_j > 0.5$ in its true $Y^*$ mask ($0.73\%$ on average).}
\label{tab:suppl_qe_rw}
\setlength{\tabcolsep}{6pt}
\resizebox{\textwidth}{!}{%
\begin{tabular}{@{}ll|cc@{}}
\toprule
Token Budget & Mask Target & Predicts Wrong Target $y_{\text{rw}}$ (\%) & Predicts True Answer $Y^*$ (\%) \\
\midrule
\multirow{3}{*}{Matched to $Y^*$ ($m_j > 0.5$)}
 & True Answer $Y^*$        & 0.11  & \textbf{99.83} \\
 & Random Wrong $y_{\text{rw}}$ & 24.51 & 26.80 \\
 & Random Tokens (no opt.)  & 14.48 & 42.34 \\
\midrule
\multirow{3}{*}{$0.5\%$ budget}
 & True Answer $Y^*$        & 0.61  & \textbf{96.17} \\
 & Random Wrong $y_{\text{rw}}$ & 19.81 & 38.24 \\
 & Random Tokens (no opt.)  & 13.32 & 48.56 \\
\midrule
\multirow{4}{*}{$1.0\%$ budget (Main \Cref{fig:mask}b)}
 & True Answer $Y^*$        & 0.45  & \textbf{98.38} \\
 & Random Wrong $y_{\text{rw}}$ & 20.03 & 48.78 \\
 & Random Wrong $y_{\text{rw}}$ ($8\times$ sparsity) & 20.14 & 48.89 \\
 & Random Tokens (no opt.)  & 9.54  & 63.15 \\
\midrule
\multirow{2}{*}{$2.0\%$ budget}
 & True Answer $Y^*$        & 0.00  & \textbf{99.78} \\
 & Random Wrong $y_{\text{rw}}$ & 23.92 & 53.66 \\
\midrule
\multirow{2}{*}{$5.0\%$ budget}
 & True Answer $Y^*$        & 0.00  & \textbf{100.00} \\
 & Random Wrong $y_{\text{rw}}$ & 34.46 & 51.94 \\
\bottomrule
\end{tabular}}
\end{table}

\paragraph{(ii) Zero-Shot Cross-Backbone Mask Transfer.}
\Cref{tab:suppl_qe_xfer} details the cross-backbone transfer study in \Cref{fig:mask}b. Masks optimized on LLaVA-OneVision-7B are applied directly to LLaVA-Video-7B, Qwen2.5-VL-7B, and Qwen3-VL-8B without re-optimization, evaluated on each target model's full-token correct subset. Because Qwen2.5-VL and Qwen3-VL group pairs of frames into 2-frame tubes on a different spatial grid, we keep a Qwen tube whenever it overlaps the active LLaVA-OV mask.
True $Y^*$ masks retain $93.06\%$ accuracy on LLaVA-Video, $91.04\%$ on Qwen2.5-VL, and $90.10\%$ on Qwen3-VL. In contrast, even when transferring the large wrong-answer masks ($m_j > 0.5$, $20.9\%$ mean tokens), the target wrong-answer hit rate falls to $12.43\%$ on LLaVA-Video (with $79.62\%$ returning to $Y^*$) and to $3.92\%$ and $4.66\%$ on Qwen2.5-VL and Qwen3-VL. On both Qwen models, this is no higher than random tokens ($3.86\%$ and $4.40\%$), and the models recover the true answer $Y^*$ on $88.79\%$ and $87.42\%$ of questions.

\begin{table}[!htbp]
\centering\scriptsize
\caption{\textbf{Zero-shot cross-backbone transfer of \qevidence masks optimized on LLaVA-OneVision-7B} (NExT-QA Val, evaluated on each target backbone's full-token correct questions). True $Y^*$ masks retain $>90\%$ accuracy across all backbones, whereas wrong-answer masks ($y_{\text{rw}}$) fail to transfer their target wrong answer and instead allow the target Video-LLMs to recover the true answer $Y^*$.}
\label{tab:suppl_qe_xfer}
\setlength{\tabcolsep}{4pt}
\resizebox{\textwidth}{!}{%
\begin{tabular}{@{}lc|cc|ccc@{}}
\toprule
\multirow{2}{*}{Target Video-LLM Backbone} & \multirow{2}{*}{$N$} & \multicolumn{2}{c|}{True $Y^*$ Mask Transfer} & \multicolumn{3}{c}{Random-Wrong $y_{\text{rw}}$ Mask Transfer} \\
\cmidrule(lr){3-4}\cmidrule(lr){5-7}
 & & Predicts $Y^*$ (\%) & Random Tokens (\%) & Predicts $y_{\text{rw}}$ (\%) & Random $y_{\text{rw}}$ (\%) & Reverts to $Y^*$ (\%) \\
\midrule
LLaVA-Video-7B (same ViT, 1D RoPE)       & 1,874 & \textbf{93.06} & 46.85 & 12.43 & --   & 79.62 \\
Qwen2.5-VL-7B (independent ViT, M-RoPE)  & 1,837 & \textbf{91.04} & 71.91 & 3.92  & 3.86 & 88.79 \\
Qwen3-VL-8B (DeepStack ViT, M-RoPE)      & 1,908 & \textbf{90.10} & 62.68 & 4.66  & 4.40 & 87.42 \\
\bottomrule
\end{tabular}}
\end{table}

\paragraph{(iii) Extended Token Removal Across Attention Layers and Budgets.}
In \Cref{tab:qevidence_intervention} of the main paper, deleting the top-$1\%$ \qevidence tokens on NExT-QA Val lowered LLaVA-OV-7B accuracy from $80.40\%$ to $71.26\%$ ($100\% \to 83.24\%$ on visually dependent full-token correct questions), whereas attention-based removal as in FastV~\cite{chen2024image} left accuracy at $80.56\%$ ($99.28\%$).
To check whether deeper layers or larger removal budgets change this picture, \Cref{tab:suppl_qe_removal_attn} and \Cref{fig:sup_a3_validations}b test three more attention definitions (deep layers $L \in [16, 24]$, all-layer mean $L \in [0, 27]$, and last-query-token attention) as well as $2\%$ and $5\%$ removal budgets. As shown in \Cref{fig:sup_a3_validations}b, removing the top-$1\%$ tokens under any of the four attention definitions causes only a mild drop ($0.72\%$--$7.44\%\text{p}$, gray and amber bars), whereas deleting the top-$1\%$ \qevidence tokens produces a sharp $16.76\%\text{p}$ drop ($p < 10^{-30}$, McNemar's test), widening to $22.70\%\text{p}$ and $25.97\%\text{p}$ at $2\%$ and $5\%$ removal (blue bars).

\begin{table}[!htbp]
\centering\scriptsize
\caption{\textbf{Extended $1\%$--$5\%$ token removal on NExT-QA Val} (LLaVA-OV-7B), comparing \qevidence against four LLM attention definitions on all validation questions and on visually dependent full-token correct questions.}
\label{tab:suppl_qe_removal_attn}
\setlength{\tabcolsep}{6pt}
\begin{tabular}{@{}lcc|cc@{}}
\toprule
\multirow{2}{*}{Removed Token Set} & \multicolumn{2}{c|}{All Val} & \multicolumn{2}{c}{Visually Dependent Correct} \\
\cmidrule(lr){2-3}\cmidrule(lr){4-5}
 & Acc (\%) & $\Delta$ vs.\ Full & Acc (\%) & $\Delta$ vs.\ Full \\
\midrule
Full Video ($0\%$ removed)           & 80.40 & --      & 100.00 & --       \\
\midrule
\rowcolor{gray!10}\multicolumn{5}{@{}l}{\textit{Remove Top-$1\%$ Tokens}} \\
Random (3-seed mean)                 & 80.44 & $+0.04$ & 99.39  & $-0.61$  \\
Attention (Layer 2, FastV)           & 80.56 & $+0.16$ & 99.28  & $-0.72$  \\
Attention (Last-Token, All Layers)   & 79.52 & $-0.88$ & 96.12  & $-3.88$  \\
Attention (All-Layer Mean, L0--27)   & 79.04 & $-1.36$ & 92.90  & $-7.10$  \\
Attention (Deep Layers, L16--24)     & 78.66 & $-1.74$ & 92.56  & $-7.44$  \\
\rowcolor{blue!6}\textbf{\qevidence ($1\%$)} & \textbf{71.26} & \textbf{$-$9.14} & \textbf{83.24} & \textbf{$-$16.76} \\
\midrule
\rowcolor{gray!10}\multicolumn{5}{@{}l}{\textit{Remove Top-$2\%$ / Top-$5\%$ Tokens}} \\
Random ($2\%$ / $5\%$)               & 80.54 / 80.57 & $+0.14$ / $+0.17$ & 99.50 / 99.26 & $-0.50$ / $-0.74$ \\
Attention L2 ($2\%$ / $5\%$)         & 80.46 / 80.30 & $+0.06$ / $-0.10$ & 99.06 / 98.28 & $-0.94$ / $-1.72$ \\
\rowcolor{blue!6}\textbf{\qevidence ($2\%$ / $5\%$)} & \textbf{67.79 / 65.85} & \textbf{$-$12.61 / $-$14.55} & \textbf{77.30 / 74.03} & \textbf{$-$22.70 / $-$25.97} \\
\bottomrule
\end{tabular}
\end{table}

\paragraph{Multiple Evidence Subsets and Iterative Token Removal.}
Why does deleting the top-$1\%$ \qevidence mask still leave $83.24\%$ accuracy on full-token correct questions rather than dropping to $0\%$? In a video, an action or object typically appears across multiple neighboring frames, so even after the first evidence set is removed, other frames still contain alternative cues that support the same answer.
To verify this directly, we run a 5-round \emph{iterative token removal} experiment on $100$ NExT-QA Val videos ($N=339$ full-token correct questions; \Cref{tab:suppl_qe_knockout}, \Cref{fig:sup_a3_validations}c). Starting from the full video, Round~1 finds a minimal evidence set $S_1$ and removes it from the input. Round~2 then searches only the remaining tokens to find a second, non-overlapping evidence set $S_2$ and removes it as well, and this process repeats for $5$ rounds (cumulatively removing $B_r = \bigcup_{j=1}^{r} S_j$).
As plotted in \Cref{fig:sup_a3_validations}c, keeping any single non-overlapping subset $S_r$ alone still yields near-$100\%$ accuracy ($100.0\% \to 96.46\%$, green dashed curve), directly confirming that multiple redundant evidence subsets coexist across frames. Once these subsets are progressively deleted ($B_r$, red curve), accuracy drops steadily from $80.24\%$ (Round~1) $\to 64.60\% \to 55.75\% \to 50.15\% \to 45.13\%$ (Round~5), whereas deleting the exact same number of random tokens (gray curve, $91.94\%$) or top attention tokens (amber curve, $79.65\%$) leaves performance largely intact ($p = 2.87 \times 10^{-27}$).

\begin{table}[!htbp]
\centering\scriptsize
\caption{\textbf{5-round iterative token removal} on NExT-QA Val full-token correct questions ($N=339$, LLaVA-OV-7B). Each round finds a disjoint token subset $S_r$ outside $B_{r-1} = \bigcup_{j<r} S_j$.}
\label{tab:suppl_qe_knockout}
\setlength{\tabcolsep}{6pt}
\begin{tabular}{@{}ccccc@{}}
\toprule
Round $r$ & Keep Only $S_r$ (\%) & \textbf{Delete $B_r$ (\qevidence)} & Delete Matched Random & Delete Matched Attention \\
\midrule
Round 1 & 100.00 & \textbf{80.24} [75.6, 84.6] & 99.71 & 95.28 \\
Round 2 & 100.00 & \textbf{64.60} [59.1, 70.4] & 97.74 & 89.68 \\
Round 3 & 99.71  & \textbf{55.75} [50.3, 61.0] & 96.56 & 84.07 \\
Round 4 & 99.12  & \textbf{50.15} [44.7, 55.7] & 94.20 & 81.42 \\
Round 5 & 96.46  & \textbf{45.13} [39.0, 51.2] & 91.94 & 79.65 \\
\bottomrule
\end{tabular}
\end{table}

\paragraph{(iv) Additional Control Experiments.}
We further run seven control experiments on NExT-QA Val full-token correct questions (with human temporal alignment evaluated on NExT-GQA) to rule out remaining shortcuts or optimization artifacts:
\begin{enumerate}\setlength{\itemsep}{1pt}
    \item \emph{Query specificity:} Using each question's own mask retains $100.0\%$ accuracy, whereas applying a mask optimized for a different question on the same video drops accuracy to $63.42\%$. This shows that \qevidence selects query-specific tokens rather than generic salient frames.
    \item \emph{Option-order invariance:} Fixing the binary mask ($0.73\%$ tokens) and shuffling the A--E answer choices across $5$ different orders yields $98.89\%$ all-5-correct consistency. This rules out option-letter or positional shortcuts.
    \item \emph{Open-ended generation:} When we remove the A--E choices at test time and evaluate free-form answers (scored by Qwen3.5-27B), keeping only $0.75\%$ of tokens reaches $60.47\%$ accuracy, slightly exceeding the Full Video ($56.64\%$) and far above size-matched random tokens ($25.07\%$, $p = 2.8 \times 10^{-26}$). This indicates that the masks do not merely exploit multiple-choice formatting.
    \item \emph{$Y^*$-free optimization:} Optimizing masks without accessing ground-truth labels, by matching the model's own full-video answer distribution via $\operatorname{KL}(P_{\text{full}}(Y \mid \mathbf{V}, \mathbf{Q}) \parallel P_m(Y \mid \mathbf{V}, \mathbf{Q})) + \frac{1}{N}\|\mathbf{m}\|_1$, keeps only $0.26\%$ of tokens while preserving $98.82\%$ of the full-token predictions and sharing $48.08\%$ frame IoU with $Y^*$-guided masks. This shows that the extreme sparsity is not an artifact of using ground-truth labels.
    \item \emph{Human temporal alignment:} On NExT-GQA, after filtering out 1-pixel border sinks ($0.28\%$ tokens), \qevidence achieves $\text{IoP}@0.5 = 31.33\%$ and peak-frame $\text{Hit}@1 = 36.87\%$ against human temporal annotations, more than doubling size-matched random tokens ($15.59\%$). At test time, \tokgate ($1\%$ budget) reaches $\text{IoP}@0.5 = 33.36\%$, showing that the selected tokens align with human-relevant moments rather than arbitrary background tokens.
    \item \emph{Sparsity-weight robustness:} Varying the sparsity weight in \Cref{eq:optmask_obj} across a $16\times$ range ($0.5\times$ to $8\times$) consistently preserves $99.67\%$--$100.00\%$ accuracy while keeping $1.18\%$ down to $0.25\%$ of tokens ($95.99\%$--$100.00\%$ at a fixed $1\%$ budget). This shows that the sparse behavior does not depend on sensitive hyperparameter tuning.
    \item \emph{Mismatched-video control:} Optimizing for the true answer $Y^*$ on an unrelated video requires $10.29\%$ of tokens on average ($14.1\times$ more than on the true video) and drops to $36.12\%$ accuracy at a $1\%$ budget (vs.\ $98.66\%$ on the true video). This confirms that sparse masks cannot form when the video lacks visual support for $Y^*$.
\end{enumerate}

\section{\texorpdfstring{\matryovid}{MatryoVid}: Calibration, Architecture, and Inference Details}
\label{sec:suppl_matryovid}

\subsection{Reliable \texorpdfstring{\qevidence}{Q-Evidence} Supervision Calibration}
\label{subsec:suppl_calibration}

Following \Cref{subsec:label_filtering} of the main paper, we turn raw single-model \qevidence masks into clean supervision labels on NExT-QA (train) and LLaVA-Video-178K in three steps:
\begin{enumerate}\setlength{\itemsep}{1pt}
    \item \emph{Filtering unconverged runs:} On each backbone, we discard unconverged runs where keeping only the selected tokens fails to predict $Y^*$, keeping a training question whenever at least one backbone produces a valid mask.
    \item \emph{Regime-aware thresholding:} Masks on full-token correct questions already form tight cores, so after mapping onto a shared spatiotemporal grid we apply a standard foreground threshold ($\tau_{\text{pos}} = 0.45$ on LLaVA-OV/LLaVA-Video, $0.30$ on Qwen2.5-VL, and $0.20$ on Qwen3-VL, keeping at most ${\sim}3\%$ of tokens). Masks that flip full-token wrong answers leave a broader background tail in $(0.5, 0.8]$; for these noisier error-recovery masks, we apply a stricter adaptive cutoff $\tau_{\text{fix}} = \min(0.85, \max(0.45, 0.8 \cdot m_{(64)}))$ (where $m_{(64)}$ is the $64$th-largest gate value), cap the foreground at ${\sim}2\%$ of tokens, and down-weight their contribution to $0.65$ (vs.\ $1.0$ for full-token correct masks) during consensus averaging.
    \item \emph{Four-backbone consensus:} To obtain more reliable, model-agnostic supervision rather than relying on any single backbone, we combine the valid masks from all four models. Within each valid mask, foreground gates are linearly mapped to $[0.5, 1.0]$ and sub-threshold gates to $[0, 0.45]$. Taking the weighted average across valid backbones and zeroing tokens below the consensus cutoff yields the calibrated soft mask $\mathbf{G} \in [0, 1]^N$ (${\sim}2\%$ non-zero tokens per question on average; any sample with empty post-calibration support is excluded from training), which supervises \tokgate.
\end{enumerate}
All calibration thresholds are applied once offline during training-label construction and are never used at inference time.

\subsection{\texorpdfstring{\tokgate}{TokGate} Architecture and Training Details}
\label{subsec:suppl_tokgate_arch}

\paragraph{Input Representations and Cross-Encoder.}
\tokgate takes visual tokens $\mathbf{V} \in \mathbb{R}^{N \times d}$ and query token embeddings $\mathbf{Q} \in \mathbb{R}^{L_q \times d}$. Linear layers with LayerNorm project both inputs to hidden width $d_g = 768$. Visual tokens use factorized 3D $(t, h, w)$ positional embeddings (linearly interpolated along time to support arbitrary frame counts $T$), while question tokens use 1D positional embeddings.
We prepend $M = 8$ learnable query meta-tokens $\mathbf{H}_m \in \mathbb{R}^{M \times d_g}$ and feed $[\mathbf{H}_m ;\, \mathbf{H}_q ;\, \mathbf{H}_v]$ into a $4$-layer bidirectional Transformer ($d_g = 768$, $8$ heads). The output meta-tokens and visual tokens are projected to $d_{\text{key}} = 128$ and $\ell_2$-normalized to compute the cosine similarity matrix $\mathbf{S} \in [-1, 1]^{M \times N}$. Prefix scores $s_{r,j} = \frac{1}{r}\sum_{i=1}^r S_{i,j}$ are formed at scales $r \in \mathcal{R} = \{1, 2, 4, 8\}$ with softmax temperature $\tau_s = 0.05$.
We train \tokgate for $10$ epochs with AdamW ($\text{lr} = 2 \times 10^{-4}$, batch size $64$, weight decay $0.05$, $1{,}000$-step linear warmup, gradient clip $1.0$), which takes about $3$ hours on one H100 GPU. All core hyperparameters ($M$, $L$, $\tau_s$) and the dynamic budget penalty $\lambda^*$ are fixed on held-out validation splits rather than tuned on the test benchmarks.

\subsection{Budget-Elastic Inference and Cross-Backbone Transfer}
\label{subsec:suppl_inference}

\paragraph{Token Selection Strategies.}
At test time, we z-score normalize each prefix vector $s_r$ and average them into a single ranking $\bar{s} \in \mathbb{R}^N$. Given any retention ratio $\gamma \in (0, 1]$ and budget $K = \lfloor \gamma N \rfloor$, simply taking the global top-$K$ tokens by $\bar{s}$ already reaches $54.47\%$ average accuracy across all $8$ benchmarks (outperforming all prior Pre-LLM baselines by $>2.7\%\text{p}$; \Cref{tab:suppl_abl_sel}). On top of this ranking, we further examine two lightweight, training-free selection refinements:
\begin{itemize}\setlength{\itemsep}{1pt}
    \item \emph{Temporal Segment Quota:} We split the video into $8$ equal temporal segments, allocate half of the budget ($K/2$) evenly across segments, and pick the remaining $K/2$ tokens globally by $\bar{s}$ without merging.
    \item \emph{Similarity-Based Merging:} We take the global top-$K$ tokens by $\bar{s}$ and merge dropped tokens within each segment into their closest kept anchor by cosine similarity ($\tilde{\mathbf{v}}_k = 0.6\,\mathbf{v}_k + 0.4\,\bar{\mathbf{v}}_{\text{dropped}}$), then drop all unselected tokens.
\end{itemize}
In our empirical analysis (\Cref{tab:suppl_abl_sel}), Temporal Segment Quota is most helpful under extreme compression ($\gamma \le 1\%$), where plain global top-$K$ can concentrate on near-duplicate frames around a single peak and merging thousands of dropped tokens into a few anchors blurs fine visual details. By contrast, Similarity-Based Merging is more effective at moderate budgets ($\gamma \ge 2\%$), where the kept anchors are dense enough to absorb dropped scene context cleanly. Pairing Temporal Segment Quota for $\gamma \le 1\%$ with Similarity-Based Merging for $\gamma \ge 2\%$ adds a modest, consistent $+0.32\%\text{p}$ gain ($54.79\%$) over plain global top-$K$ ($54.47\%$). In all cases, only the $K$ selected tokens enter the frozen Video-LLM in temporal order with their original 1D or 3D RoPE position IDs.

\paragraph{Transfer to Backbones with Different Token Grids.}
A single \tokgate checkpoint trained on LLaVA-OneVision-7B is shared across all four Video-LLMs without retraining. Because Qwen2.5-VL-7B and Qwen3-VL-8B merge adjacent frames into 2-frame tubes ($T_{\text{native}} = T / 2$) on their own spatial grids, we map \tokgate's scores onto the Qwen grid via spatial interpolation and temporal pooling over each 2-frame pair. On Qwen3-VL-8B, the same selected indices and merge weights are applied to its intermediate \texttt{DeepStack} visual features.

\begin{figure}[!htbp]
\centering
\includegraphics[width=\textwidth]{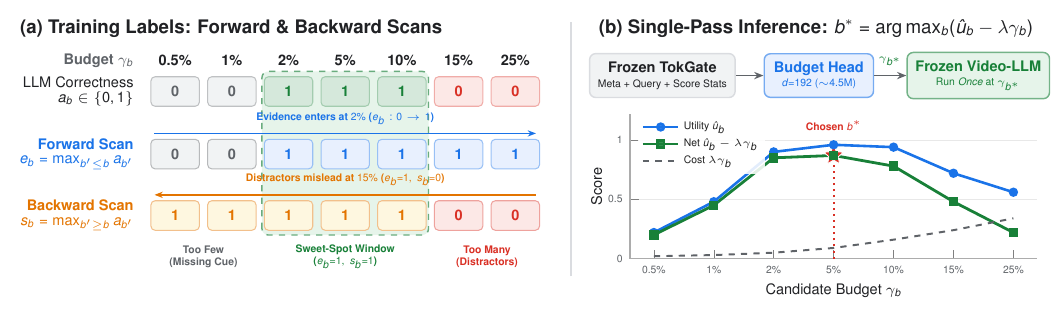}
\vspace{-4pt}
\caption{\textbf{Dynamic per-query budget head training and single-pass inference (illustrative example).} \textbf{(a)} On each training question, evaluating the frozen LLM across the 7-step budget ladder produces correctness labels $a_b \in \{0,1\}$; a forward scan ($e_b$) marks where visual evidence first becomes sufficient, and a backward scan ($s_b$) marks where surplus tokens begin distracting the model, isolating the sweet-spot window ($e_b=1, s_b=1$). \textbf{(b)} At inference time, a lightweight head (${\sim}4.5$\,M parameters) takes frozen \tokgate features, predicts per-budget utility $\hat{u}_b$ for each (video, question) pair, selects $b^* = \arg\max_b (\hat{u}_b - \lambda \gamma_b)$, and runs the Video-LLM once at budget $\gamma_{b^*}$.}
\label{fig:sup_b3_dynamic}
\end{figure}

\paragraph{Dynamic Per-Query Budget Head.}
To choose $\gamma$ per (video, question) pair before running the LLM (\Cref{subsec:inference}, \Cref{fig:sup_b3_dynamic}), we evaluate training questions on a 7-step budget ladder $\Gamma = \{0.5\%,\allowbreak 1\%,\allowbreak 2\%,\allowbreak 5\%,\allowbreak 10\%,\allowbreak 15\%,\allowbreak 25\%\}$. Let $a_b \in \{0, 1\}$ indicate whether the frozen LLM is correct at budget $\gamma_b$. As illustrated in \Cref{fig:sup_b3_dynamic}a, a forward cumulative scan $e_b = \max_{b' \le b} a_{b'}$ marks the onset of the first correct budget, while a backward cumulative scan $s_b = \max_{b' \ge b} a_{b'}$ marks the last surviving correct budget before degradation ($e_b = 1,\allowbreak s_b = 0$), defining a smoothed correctness window ($e_b = 1,\allowbreak s_b = 1$).
For each (video, question) pair, a lightweight head ($d = 192$, ${\sim}4.5$\,M parameters) applies meta-token cross-attention over frozen \tokgate features (meta-token states, query states, and score distribution summary statistics) and scores all seven candidate budgets in a single forward pass. Specifically, for each budget $\gamma_b$, it predicts the probability that visual evidence is sufficient ($\hat{e}_b$) and the distractor hazard probability ($\hat{d}_b$), supervised by binary cross-entropy with late-evidence weighting $w_b$ on the sufficiency term ($\mathcal{L}_{\text{budget}} = \sum_b w_b\,\mathrm{BCE}(\hat{e}_b, e_b) + \sum_{b:\,e_b=1}\mathrm{BCE}(\hat{d}_b, 1 - s_b)$) to down-weight transient early hits, and combines them into a net utility score $\hat{u}_b = \hat{e}_b - \alpha \hat{d}_b$ that peaks where evidence is sufficient ($\hat{e}_b$ high) before degradation ($\hat{d}_b$ low).
At test time (\Cref{fig:sup_b3_dynamic}b), we subtract a linear token-cost penalty $\lambda \gamma_b$ (with $\lambda = 0.0063$ fixed on a held-out validation split), select $b^* = \arg\max_b (\hat{u}_b - \lambda \gamma_b)$, and run the frozen Video-LLM once at budget $\gamma_{b^*}$.

\section{Evaluation Setup and Baseline Reproduction Details}
\label{sec:suppl_eval_setup}

\subsection{Evaluation Benchmarks and Protocols}
\label{subsec:suppl_benchmarks}

\begin{figure}[!htbp]
\centering
\includegraphics[width=\textwidth]{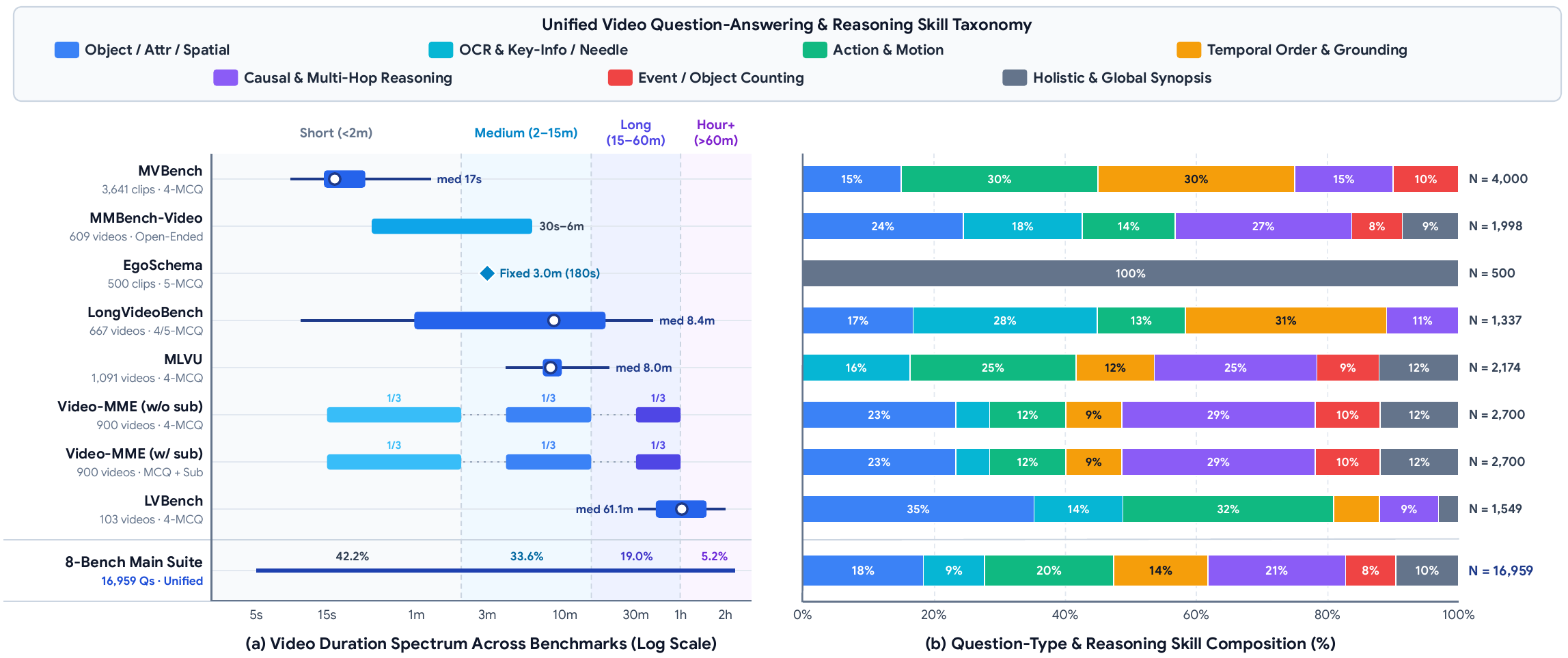}
\vspace{-4pt}
\caption{\textbf{Overview of the 8-benchmark evaluation suite ($16{,}959$ questions).} \textbf{(a)} Video duration spectrum on a log scale across short ($<2$\,min, $42.2\%$), medium ($2$--$15$\,min, $33.6\%$), long ($15$--$60$\,min, $19.0\%$), and hour-plus ($>60$\,min, $5.2\%$) regimes, from MVBench (median $17$\,s) to LVBench (median $61.1$\,min). \textbf{(b)} Question-type and reasoning skill composition (\%) mapped to a unified seven-category taxonomy, spanning localized detail/OCR retrieval (e.g., LongVideoBench, LVBench) to temporal order, counting, and holistic long-horizon synopsis (e.g., EgoSchema, Video-MME, MLVU).}
\label{fig:suppl_benchmark_overview}
\end{figure}

We evaluate all methods across $8$ video QA benchmarks totaling $16{,}959$ questions (\Cref{tab:suppl_benchmarks}, \Cref{fig:suppl_benchmark_overview}), with no benchmark overlap with our training QA sets (NExT-QA train and LLaVA-Video-178K). As summarized in \Cref{fig:suppl_benchmark_overview}a, the suite spans four duration regimes from short clips to hour-long videos ($42.2\%$ under $2$\,min, $33.6\%$ between $2$--$15$\,min, $19.0\%$ between $15$--$60$\,min, and $5.2\%$ over $60$\,min). \Cref{fig:suppl_benchmark_overview}b maps all benchmarks onto a unified seven-skill taxonomy covering causal and multi-hop reasoning ($21\%$), action and motion ($20\%$), object/attribute/spatial queries ($18\%$), temporal order and grounding ($14\%$), holistic synopsis ($10\%$), OCR and needle retrieval ($9\%$), and counting ($8\%$), ensuring that both localized fine-grained cues and long-horizon global comprehension are thoroughly tested:
\begin{itemize}\setlength{\itemsep}{1pt}
    \item \textbf{MVBench}~\cite{li2024mvbench} ($4{,}000$ questions): 20 fine-grained temporal understanding tasks (action sequence, action count, egocentric navigation, object interaction, moving direction, etc.) on short video clips ($5$--$35$\,s).
    \item \textbf{LongVideoBench}~\cite{wu2024longvideobench} ($1{,}337$ validation questions): multi-choice reasoning over videos up to $60$ minutes, testing temporal referring and detail retrieval.
    \item \textbf{MLVU}~\cite{zhou2025mlvu} ($2{,}175$ multi-choice questions across $7$ tasks): long-video understanding ($3$\,min to $2$\,hours), including needle QA, plot QA, ego reasoning, action order, and action count.
    \item \textbf{EgoSchema}~\cite{mangalam2023egoschema} ($500$ official subset questions): 3-minute egocentric videos requiring long-horizon high-level comprehension.
    \item \textbf{Video-MME (w/o and w/ subtitles)}~\cite{fu2025video} ($2{,}700$ questions each on $900$ videos): short ($\le 2$\,min), medium ($4$--$15$\,min), and long ($30$--$60$\,min) videos across $6$ visual domains, evaluated both without subtitles and with subtitles.
    \item \textbf{MMBench-Video (Open-Ended)}~\cite{fang2024mmbench} ($1{,}998$ questions; $1{,}961$ evaluated across all compared methods): free-form open-ended generation on videos up to $6$ minutes. Following the official rubric, generated responses are scored on a $0$--$3$ integer scale against ground-truth key points by an automatic LLM judge (Qwen3.5-27B) and rescaled to $[0, 100]$ via $\text{score} \times 100 / 3$.
    \item \textbf{LVBench}~\cite{wang2025lvbench} ($1{,}549$ questions): ultra-long videos averaging over $1$ hour across $6$ core capabilities (temporal grounding, entity recognition, event understanding, key information retrieval, reasoning, and summarization).
\end{itemize}
All models are evaluated with deterministic greedy decoding (temperature $0$).

\begin{table}[!htbp]
\centering\scriptsize
\caption{\textbf{Overview of the 8 evaluation benchmarks} ($16{,}959$ total questions). None of the evaluation benchmarks overlap with the training QA sets used to build \qevidence supervision.}
\label{tab:suppl_benchmarks}
\setlength{\tabcolsep}{5pt}
\resizebox{\textwidth}{!}{%
\begin{tabular}{@{}llrrll@{}}
\toprule
Benchmark & Task Format & Videos & Questions & Typical Duration & Evaluation Metric \\
\midrule
MVBench~\cite{li2024mvbench}              & 20-task Multi-Choice   & 3,641 & 4,000 & 5\,s -- 35\,s     & Top-1 Accuracy (\%) \\
LongVideoBench~\cite{wu2024longvideobench} & Multi-Choice (Val)     & 667   & 1,337 & 15\,s -- 60\,min  & Top-1 Accuracy (\%) \\
MLVU~\cite{zhou2025mlvu}                  & 7-task Multi-Choice    & 1,091 & 2,175 & 3\,min -- 2\,hr   & Top-1 Accuracy (\%) \\
EgoSchema~\cite{mangalam2023egoschema}    & 5-way Multi-Choice     & 500   & 500   & 3\,min            & Top-1 Accuracy (\%) \\
Video-MME (w/o sub.)~\cite{fu2025video}   & 4-way Multi-Choice     & 900   & 2,700 & 1\,min -- 60\,min & Top-1 Accuracy (\%) \\
Video-MME (w/ sub.)~\cite{fu2025video}    & 4-way Multi-Choice     & 900   & 2,700 & 1\,min -- 60\,min & Top-1 Accuracy (\%) \\
MMBench-Video~\cite{fang2024mmbench}      & Open-Ended Generation  & 609   & 1,998 & 30\,s -- 6\,min   & LLM-Judge 0--3 ($\times 100/3$) \\
LVBench~\cite{wang2025lvbench}            & Multi-Choice           & 103   & 1,549 & 30\,min -- 2\,hr  & Top-1 Accuracy (\%) \\
\bottomrule
\end{tabular}}
\end{table}

\subsection{Baseline Implementation and Reproduction Details}
\label{subsec:suppl_baselines}

All baselines are evaluated on the same sampled video frames and prompts across the five retention budgets $\gamma \in \{10\%,\allowbreak 5\%,\allowbreak 2\%,\allowbreak 1\%,\allowbreak 0.5\%\}$:
\begin{itemize}\setlength{\itemsep}{1pt}
    \item \textbf{Training-Free Pre-LLM Baselines:} \emph{Uniform Sampling} and \emph{Random Sampling} select $K = \lfloor \gamma N \rfloor$ tokens at regular stride or uniformly at random. \emph{VisionZip}~\cite{yang2025visionzip} applies its official dominant + contextual token merging (enforcing at least $2$ tokens per frame at $0.5\%$--$1\%$). \emph{VidCom2}~\cite{liu2025video} and \emph{FastVID}~\cite{shen2026fastvid} ($k=4$ density clustering) use their official token compression modules prior to the LLM. \emph{KiToke}~\cite{huang2026kitoke} and \emph{ReDiPrune}~\cite{yu2026rediprune} (query-aware diversity-redundancy pruning) follow their official scoring formulations. \emph{HoliTom (Pre-LLM)}~\cite{shao2026holitom}, \emph{FlashVID (Pre-LLM)}~\cite{fan2026flashvid}, and \emph{EarlyToM (Pre-LLM)}~\cite{wang2026earlytom} run only their pre-LLM reduction stage to compress directly to $\gamma$ before the LLM.
    \item \textbf{Learned Pre-LLM Baselines:} \emph{CaCoVID}~\cite{ma2026contribution} uses the official released RL policy checkpoint trained on LLaVA-OneVision-7B (applied natively to LLaVA-OV-7B and transferred across the shared $d=3{,}584$ projector interface to LLaVA-Video-7B and Qwen2.5-VL-7B). \emph{FlexSelect}~\cite{zhang2025flexselect} uses the official released selector checkpoints for Qwen2.5-VL-7B and LLaVA-Video-7B (and transfers the latter across the shared $3{,}584$-d SigLIP interface to LLaVA-OV-7B, denoted by $^{\S}$ in the per-benchmark tables). As noted in \Cref{tab:main}, neither CaCoVID nor FlexSelect releases weights compatible with Qwen3-VL-8B's $4{,}096$-d DeepStack architecture, so they are omitted on Qwen3-VL-8B.
    \item \textbf{In-LLM and Two-Stage (Pre + In-LLM) Baselines:} \emph{FastV}~\cite{chen2024image} passes $100\%$ of visual tokens into the LLM and prunes at Layer $2$ to $\gamma$. \emph{PruneVID}~\cite{huang2025prunevid} retains $1.6\times \gamma$ before the LLM and prunes inside the LLM at Layer $10$. \emph{HoliTom}~\cite{shao2026holitom} retains $2.0\times \gamma$ before the LLM and halves the tokens at Layer $18$ ($\tau = 0.65$) to reach $\gamma$. \emph{FlashVID}~\cite{fan2026flashvid} retains $3.33\times \gamma$ before the LLM and prunes $70\%$ of the remaining tokens at Layer $20$ to reach $\gamma$. In our two-stage variants, \emph{\matryovid (+HoliTom)} and \emph{\matryovid (+FlashVID)} replace the pre-LLM stage with \tokgate (retaining $2.0\times \gamma$ or $3.33\times \gamma$ tokens before the LLM) and apply the exact same inner-LLM pruning schedule at Layer $18$ or Layer $20$.
\end{itemize}

\section{Complete Quantitative Results and Generalization}
\label{sec:suppl_full_results}

\subsection{Per-Benchmark Breakdown of the Main Table}
\label{subsec:suppl_perbench}

\Cref{tab:appx_perbench_llava_ov_a,tab:appx_perbench_llava_ov_b,tab:appx_perbench_llava_video_a,tab:appx_perbench_llava_video_b,tab:appx_perbench_qwen25vl_a,tab:appx_perbench_qwen25vl_b,tab:appx_perbench_qwen3vl_a,tab:appx_perbench_qwen3vl_b} provide the complete per-benchmark accuracy breakdown across all $8$ benchmarks, $4$ Video-LLM backbones, and $5$ retention budgets ($\gamma \in \{10\%,\allowbreak 5\%,\allowbreak 2\%,\allowbreak 1\%,\allowbreak 0.5\%\}$), including all additional Pre-LLM, In-LLM, and two-stage baselines referenced in \Cref{sec:experiment} of the main paper (VisionZip, VidCom2, FastVID, EarlyToM, FastV, and PruneVID). Every 8-benchmark average in these tables matches \Cref{tab:main} of the main paper.

\begin{table}[!htbp]
\centering\scriptsize\renewcommand{\arraystretch}{0.92}
\caption{\textbf{Per-benchmark accuracy (\%) on LLaVA-OneVision-7B at 10\%, 5\%, 2\% retention.} 32 frames (6{,}272 visual tokens); MMBench-Video open-ended scores (0--3, Qwen3.5-27B judge) are rescaled by $\times100/3$. ``Pre'' is the fraction of visual tokens entering the LLM; In-LLM / two-stage methods prune further inside the LLM to the target ratio. Avg is the unweighted 8-benchmark mean (matches Table~\ref{tab:main} for methods shown there). Best per column in each block is \textbf{bold}; best Pre-LLM is \underline{underlined}.}
\label{tab:appx_perbench_llava_ov_a}
\setlength{\tabcolsep}{3pt}\resizebox{\textwidth}{!}{%
\begin{tabular}{@{}lc|cccccccc|c@{}}\toprule
Method & Pre (\%) & MVBench & LongVideoBench & MLVU & EgoSchema & Video-MME & Video-MME (sub) & MMBench-Video & LVBench & Avg \\\midrule
Full (all tokens) & 100 & 57.30 & 56.10 & 65.43 & 61.80 & 58.56 & 64.19 & 50.33 & 40.48 & 56.77 \\
Blind (text only) & 0 & 38.48 & 42.03 & 48.09 & 38.80 & 40.81 & 53.30 & 25.34 & 27.44 & 39.29 \\
\midrule\multicolumn{11}{@{}l}{\textit{Retention ratio 10\%}} \\\midrule
VisionZip~\cite{yang2025visionzip} & 10 & 53.00 & 50.34 & 60.74 & 61.20 & 52.48 & 60.33 & 41.61 & 36.93 & 52.08 \\
VidCom2~\cite{liu2025video} & 10 & 50.80 & 46.60 & 56.00 & 56.20 & 47.78 & 55.89 & 36.95 & 33.44 & 47.96 \\
FastVID~\cite{shen2026fastvid} & 10 & 55.88 & 54.45 & 62.39 & 62.20 & 55.00 & 62.30 & 43.64 & 38.09 & 54.24 \\
EarlyToM~\cite{wang2026earlytom} & 10 & 55.23 & 52.58 & 60.41 & 61.80 & 53.44 & 60.81 & 42.63 & 37.38 & 53.04 \\
HoliTom~\cite{shao2026holitom} & 10 & 56.35 & 55.27 & 62.67 & 64.00 & 55.67 & 62.00 & 45.15 & 37.38 & 54.81 \\
FlashVID~\cite{fan2026flashvid} & 10 & 55.20 & 55.12 & 62.76 & 62.00 & 55.56 & 62.44 & 44.58 & 39.12 & 54.60 \\
KiToke~\cite{huang2026kitoke} & 10 & 55.43 & 55.50 & 63.45 & 60.20 & 54.85 & 62.44 & 44.67 & 38.61 & 54.39 \\
ReDiPrune~\cite{yu2026rediprune} & 10 & 54.30 & 53.70 & 61.33 & 61.20 & 55.93 & 61.59 & 44.94 & 37.96 & 53.87 \\
CaCoVID~\cite{ma2026contribution} & 10 & 55.35 & 55.12 & 62.90 & 61.40 & 55.07 & 62.22 & 45.88 & 38.80 & 54.59 \\
FlexSelect~\cite{zhang2025flexselect}$^{\S}$ & 10 & 55.10 & 55.80 & 65.10 & 60.00 & 57.26 & 63.52 & 47.67 & 38.67 & 55.39 \\
\rowcolor{blue!6} \textsc{MatryoVid} & 10 & \underline{56.45} & \underline{56.99} & \underline{65.75} & 62.00 & \underline{57.78} & \underline{64.63} & \underline{48.85} & \underline{40.35} & \underline{56.60} \\
\cmidrule(l){1-11}
FastV~\cite{chen2024image} & 100 & 53.85 & 52.13 & 57.98 & 58.20 & 51.37 & 60.59 & 40.82 & 34.67 & 51.20 \\
PruneVID~\cite{huang2025prunevid} & 16 & 55.85 & 56.32 & 64.64 & 62.40 & 55.93 & 62.41 & 45.35 & 39.12 & 55.25 \\
\cmidrule(l){1-11}
EarlyToM ($2\times\!\to\!L_{18}$)~\cite{wang2026earlytom} & 20 & 56.00 & 53.78 & 61.89 & 60.80 & 54.89 & 61.85 & 43.58 & 37.44 & 53.78 \\
HoliTom ($2\times\!\to\!L_{18}$)~\cite{shao2026holitom} & 20 & 56.08 & 55.80 & 64.64 & 63.40 & 57.07 & 63.52 & 46.96 & 40.35 & 55.98 \\
FlashVID ($3.33\times\!\to\!L_{20}$)~\cite{fan2026flashvid} & 33.3 & 56.75 & 55.72 & 65.52 & 63.20 & 57.74 & 63.93 & 48.20 & \textbf{40.87} & 56.49 \\
\rowcolor{blue!6} \textsc{MatryoVid} (+HoliTom) & 20 & 56.50 & 56.77 & \textbf{65.84} & 62.00 & \textbf{58.67} & 64.85 & 49.15 & 39.96 & \textbf{56.72} \\
\rowcolor{blue!6} \textsc{MatryoVid} (+FlashVID) & 33.3 & \textbf{57.25} & \textbf{57.14} & 65.24 & 62.00 & 58.37 & \textbf{64.93} & \textbf{49.18} & 39.57 & 56.71 \\
\midrule\multicolumn{11}{@{}l}{\textit{Retention ratio 5\%}} \\\midrule
VisionZip~\cite{yang2025visionzip} & 5 & 45.80 & 46.90 & 56.60 & 54.40 & 47.96 & 56.70 & 35.79 & 33.83 & 47.25 \\
VidCom2~\cite{liu2025video} & 5 & 49.65 & 46.90 & 55.31 & 53.00 & 46.96 & 56.30 & 34.27 & 31.44 & 46.73 \\
FastVID~\cite{shen2026fastvid} & 5 & 53.68 & 50.49 & 57.47 & 61.00 & 53.30 & 61.00 & 41.36 & 36.67 & 51.87 \\
EarlyToM~\cite{wang2026earlytom} & 5 & 52.23 & 48.09 & 57.24 & 57.80 & 48.89 & 57.37 & 35.97 & 34.22 & 48.98 \\
HoliTom~\cite{shao2026holitom} & 5 & 54.60 & 52.21 & 59.95 & 62.40 & 52.15 & 58.93 & 40.71 & 36.48 & 52.18 \\
FlashVID~\cite{fan2026flashvid} & 5 & 53.75 & 51.31 & 59.72 & 62.40 & 51.78 & 59.48 & 41.84 & 36.28 & 52.07 \\
KiToke~\cite{huang2026kitoke} & 5 & 54.48 & 55.42 & 62.07 & 59.80 & 52.41 & 60.70 & 42.70 & 37.12 & 53.09 \\
ReDiPrune~\cite{yu2026rediprune} & 5 & 52.78 & 50.49 & 59.31 & \underline{62.80} & 53.41 & 60.67 & 42.44 & 38.15 & 52.51 \\
CaCoVID~\cite{ma2026contribution} & 5 & 54.10 & 52.43 & 61.29 & 60.80 & 53.81 & 60.62 & 41.88 & 37.31 & 52.78 \\
FlexSelect~\cite{zhang2025flexselect}$^{\S}$ & 5 & 53.85 & 54.90 & 63.68 & 56.40 & 55.78 & 61.81 & 46.17 & 37.44 & 53.75 \\
\rowcolor{blue!6} \textsc{MatryoVid} & 5 & \underline{55.45} & \underline{56.84} & \underline{\textbf{65.06}} & 61.80 & \underline{57.11} & \underline{63.93} & \underline{\textbf{49.04}} & \underline{39.32} & \underline{56.07} \\
\cmidrule(l){1-11}
FastV~\cite{chen2024image} & 100 & 50.40 & 50.19 & 56.46 & 56.60 & 48.63 & 58.70 & 37.67 & 33.63 & 49.04 \\
PruneVID~\cite{huang2025prunevid} & 8 & 55.25 & 53.18 & 62.90 & 62.40 & 55.41 & 62.41 & 43.16 & 38.41 & 54.14 \\
\cmidrule(l){1-11}
EarlyToM ($2\times\!\to\!L_{18}$)~\cite{wang2026earlytom} & 10 & 53.33 & 50.04 & 58.48 & 60.40 & 51.41 & 59.52 & 37.95 & 36.09 & 50.90 \\
HoliTom ($2\times\!\to\!L_{18}$)~\cite{shao2026holitom} & 10 & \textbf{56.55} & 54.75 & 62.85 & \textbf{64.20} & 55.48 & 62.22 & 44.28 & 37.64 & 54.75 \\
FlashVID ($3.33\times\!\to\!L_{20}$)~\cite{fan2026flashvid} & 16.7 & 56.30 & \textbf{57.89} & 64.51 & 62.80 & 57.22 & 63.22 & 45.10 & 38.93 & 55.75 \\
\rowcolor{blue!6} \textsc{MatryoVid} (+HoliTom) & 10 & 55.80 & 55.65 & 64.97 & 61.40 & 57.74 & 64.30 & 48.52 & 40.28 & 56.08 \\
\rowcolor{blue!6} \textsc{MatryoVid} (+FlashVID) & 16.7 & 56.35 & 56.25 & 64.74 & 61.00 & \textbf{58.19} & \textbf{64.67} & 48.37 & \textbf{40.74} & \textbf{56.29} \\
\midrule\multicolumn{11}{@{}l}{\textit{Retention ratio 2\%}} \\\midrule
Uniform Sampling & 2 & 49.50 & 49.89 & 58.07 & 56.60 & 49.48 & 58.33 & 38.40 & 31.57 & 48.98 \\
VisionZip~\cite{yang2025visionzip} & 2 & 42.55 & 45.47 & 54.30 & 48.00 & 45.93 & 55.59 & 32.23 & 31.70 & 44.47 \\
VidCom2~\cite{liu2025video} & 2 & 48.48 & 45.55 & 54.34 & 52.20 & 47.15 & 55.74 & 32.88 & 31.83 & 46.02 \\
FastVID~\cite{shen2026fastvid} & 2 & 48.08 & 46.67 & 54.62 & 54.40 & 49.33 & 57.04 & 36.02 & 33.38 & 47.44 \\
EarlyToM~\cite{wang2026earlytom} & 2 & 44.20 & 45.55 & 53.24 & 49.60 & 45.00 & 55.63 & 30.88 & 30.21 & 44.29 \\
HoliTom~\cite{shao2026holitom} & 2 & 51.30 & 47.57 & 56.18 & 53.60 & 48.56 & 56.81 & 35.20 & 33.18 & 47.80 \\
FlashVID~\cite{fan2026flashvid} & 2 & 47.70 & 47.20 & 55.26 & 55.00 & 47.96 & 57.26 & 34.18 & 31.63 & 47.02 \\
KiToke~\cite{huang2026kitoke} & 2 & 52.58 & 52.66 & 59.49 & 57.00 & 51.11 & 59.99 & 39.49 & 34.34 & 50.83 \\
ReDiPrune~\cite{yu2026rediprune} & 2 & 48.10 & 48.54 & 56.09 & 56.80 & 50.30 & 58.15 & 38.54 & 34.73 & 48.91 \\
CaCoVID~\cite{ma2026contribution} & 2 & 51.75 & 51.76 & 59.22 & 58.60 & 50.59 & 59.36 & 38.30 & 34.93 & 50.56 \\
FlexSelect~\cite{zhang2025flexselect}$^{\S}$ & 2 & 50.98 & 52.28 & 62.11 & 54.00 & 54.52 & 60.37 & 43.93 & 36.80 & 51.87 \\
\rowcolor{blue!6} \textsc{MatryoVid} & 2 & \underline{54.15} & \underline{\textbf{55.72}} & \underline{63.72} & \underline{62.80} & \underline{54.70} & \underline{63.04} & \underline{47.00} & \underline{39.19} & \underline{55.04} \\
\cmidrule(l){1-11}
FastV~\cite{chen2024image} & 100 & 49.08 & 46.45 & 54.16 & 51.40 & 45.59 & 55.85 & 34.42 & 32.28 & 46.15 \\
PruneVID~\cite{huang2025prunevid} & 3.2 & 53.20 & 49.81 & 59.17 & 61.00 & 52.56 & 59.56 & 40.67 & 36.67 & 51.58 \\
\cmidrule(l){1-11}
EarlyToM ($2\times\!\to\!L_{18}$)~\cite{wang2026earlytom} & 4 & 46.85 & 44.88 & 52.92 & 47.60 & 44.52 & 55.04 & 31.18 & 30.08 & 44.13 \\
HoliTom ($2\times\!\to\!L_{18}$)~\cite{shao2026holitom} & 4 & 54.28 & 49.36 & 59.17 & \textbf{64.20} & 50.48 & 58.78 & 39.17 & 34.93 & 51.30 \\
FlashVID ($3.33\times\!\to\!L_{20}$)~\cite{fan2026flashvid} & 6.6 & 54.78 & 52.95 & 60.69 & 62.60 & 54.00 & 60.78 & 42.78 & 38.41 & 53.37 \\
\rowcolor{blue!6} \textsc{MatryoVid} (+HoliTom) & 4 & 54.73 & 54.45 & 64.00 & 61.40 & 56.67 & 63.37 & 46.85 & 38.41 & 54.99 \\
\rowcolor{blue!6} \textsc{MatryoVid} (+FlashVID) & 6.6 & \textbf{55.78} & 55.50 & \textbf{64.60} & 61.60 & \textbf{57.78} & \textbf{64.48} & \textbf{47.26} & \textbf{40.80} & \textbf{55.98} \\
\bottomrule\end{tabular}}
\end{table}

\begin{table}[!htbp]
\centering\scriptsize\renewcommand{\arraystretch}{0.92}
\caption{\textbf{Per-benchmark accuracy (\%) on LLaVA-OneVision-7B at 1\%, 0.5\% retention.} 32 frames (6{,}272 visual tokens); MMBench-Video open-ended scores (0--3, Qwen3.5-27B judge) are rescaled by $\times100/3$. ``Pre'' is the fraction of visual tokens entering the LLM; In-LLM / two-stage methods prune further inside the LLM to the target ratio. Avg is the unweighted 8-benchmark mean (matches Table~\ref{tab:main} for methods shown there). Best per column in each block is \textbf{bold}; best Pre-LLM is \underline{underlined}.}
\label{tab:appx_perbench_llava_ov_b}
\setlength{\tabcolsep}{3pt}\resizebox{\textwidth}{!}{%
\begin{tabular}{@{}lc|cccccccc|c@{}}\toprule
Method & Pre (\%) & MVBench & LongVideoBench & MLVU & EgoSchema & Video-MME & Video-MME (sub) & MMBench-Video & LVBench & Avg \\\midrule
Full (all tokens) & 100 & 57.30 & 56.10 & 65.43 & 61.80 & 58.56 & 64.19 & 50.33 & 40.48 & 56.77 \\
Blind (text only) & 0 & 38.48 & 42.03 & 48.09 & 38.80 & 40.81 & 53.30 & 25.34 & 27.44 & 39.29 \\
\midrule\multicolumn{11}{@{}l}{\textit{Retention ratio 1\%}} \\\midrule
Uniform Sampling & 1 & 47.43 & 47.05 & 56.87 & 49.80 & 48.04 & 57.07 & 35.12 & 31.31 & 46.59 \\
VisionZip~\cite{yang2025visionzip} & 1 & 41.68 & 44.28 & 53.38 & 46.80 & 44.00 & 55.19 & 29.80 & 31.25 & 43.30 \\
VidCom2~\cite{liu2025video} & 1 & 45.88 & 45.47 & 54.21 & 48.40 & 45.70 & 55.85 & 30.71 & 31.25 & 44.68 \\
FastVID~\cite{shen2026fastvid} & 1 & 43.20 & 44.43 & 53.61 & 46.60 & 46.70 & 56.22 & 32.43 & 32.92 & 44.51 \\
EarlyToM~\cite{wang2026earlytom} & 1 & 41.18 & 43.75 & 50.80 & 43.60 & 42.89 & 54.30 & 29.36 & 29.18 & 41.88 \\
HoliTom~\cite{shao2026holitom} & 1 & 46.58 & 44.95 & 54.76 & 50.00 & 45.70 & 55.44 & 31.85 & 30.21 & 44.94 \\
FlashVID~\cite{fan2026flashvid} & 1 & 40.83 & 44.13 & 51.45 & 43.40 & 42.44 & 54.33 & 28.71 & 30.08 & 41.92 \\
KiToke~\cite{huang2026kitoke} & 1 & 50.90 & 49.74 & 57.29 & 52.60 & 49.19 & 58.99 & 36.82 & 31.70 & 48.40 \\
ReDiPrune~\cite{yu2026rediprune} & 1 & 43.63 & 46.30 & 53.98 & 55.80 & 48.00 & 56.93 & 34.02 & 32.80 & 46.43 \\
CaCoVID~\cite{ma2026contribution} & 1 & 49.50 & 48.77 & 56.74 & 53.80 & 48.67 & 58.14 & 35.80 & 32.02 & 47.93 \\
FlexSelect~\cite{zhang2025flexselect}$^{\S}$ & 1 & 48.85 & 51.08 & 60.41 & 48.80 & 53.41 & 59.56 & 41.50 & 34.60 & 49.78 \\
\rowcolor{blue!6} \textsc{MatryoVid} & 1 & \underline{53.18} & \underline{54.08} & \underline{62.02} & \underline{\textbf{62.80}} & \underline{54.00} & \underline{61.78} & \underline{44.69} & \underline{38.67} & \underline{53.90} \\
\cmidrule(l){1-11}
FastV~\cite{chen2024image} & 100 & 47.55 & 45.77 & 53.75 & 47.40 & 44.96 & 55.30 & 31.60 & 31.83 & 44.77 \\
PruneVID~\cite{huang2025prunevid} & 1.6 & 51.08 & 48.32 & 57.61 & 58.60 & 50.52 & 58.63 & 38.20 & 34.47 & 49.68 \\
\cmidrule(l){1-11}
EarlyToM ($2\times\!\to\!L_{18}$)~\cite{wang2026earlytom} & 2 & 42.30 & 43.31 & 48.55 & 40.00 & 41.30 & 53.48 & 27.41 & 27.95 & 40.54 \\
HoliTom ($2\times\!\to\!L_{18}$)~\cite{shao2026holitom} & 2 & 51.28 & 48.09 & 56.32 & 54.20 & 48.67 & 56.78 & 34.08 & 33.57 & 47.87 \\
FlashVID ($3.33\times\!\to\!L_{20}$)~\cite{fan2026flashvid} & 3.3 & 51.15 & 49.59 & 58.71 & 60.00 & 50.19 & 58.93 & 37.87 & 35.25 & 50.21 \\
\rowcolor{blue!6} \textsc{MatryoVid} (+HoliTom) & 2 & 53.80 & \textbf{54.75} & 63.22 & 62.00 & 54.56 & 62.41 & 44.83 & 38.86 & 54.30 \\
\rowcolor{blue!6} \textsc{MatryoVid} (+FlashVID) & 3.3 & \textbf{54.80} & 54.45 & \textbf{64.05} & 62.20 & \textbf{55.93} & \textbf{63.15} & \textbf{46.06} & \textbf{39.06} & \textbf{54.96} \\
\midrule\multicolumn{11}{@{}l}{\textit{Retention ratio 0.5\%}} \\\midrule
VisionZip~\cite{yang2025visionzip} & 0.5 & 41.45 & 43.38 & 52.09 & 44.00 & 43.44 & 54.63 & 28.21 & 30.15 & 42.17 \\
VidCom2~\cite{liu2025video} & 0.5 & 43.98 & 44.13 & 51.68 & 46.40 & 42.96 & 53.93 & 28.16 & 29.31 & 42.57 \\
FastVID~\cite{shen2026fastvid} & 0.5 & 42.10 & 44.50 & 53.29 & 45.60 & 45.44 & 55.85 & 29.98 & 31.31 & 43.51 \\
EarlyToM~\cite{wang2026earlytom} & 0.5 & 39.60 & 43.08 & 49.15 & 41.40 & 41.52 & 53.44 & 27.09 & 28.79 & 40.51 \\
HoliTom~\cite{shao2026holitom} & 0.5 & 42.18 & 43.83 & 51.59 & 45.60 & 43.70 & 54.44 & 29.13 & 30.02 & 42.56 \\
FlashVID~\cite{fan2026flashvid} & 0.5 & 41.08 & 44.13 & 51.40 & 46.00 & 43.15 & 54.41 & 28.09 & 29.57 & 42.23 \\
KiToke~\cite{huang2026kitoke} & 0.5 & 48.98 & 47.57 & 53.06 & 44.40 & 46.78 & 57.55 & 33.38 & 31.18 & 45.36 \\
ReDiPrune~\cite{yu2026rediprune} & 0.5 & 42.40 & 44.05 & 51.77 & 49.60 & 45.37 & 56.15 & 30.90 & 31.50 & 43.97 \\
CaCoVID~\cite{ma2026contribution} & 0.5 & 46.85 & 46.52 & 53.93 & 47.80 & 46.22 & 56.84 & 34.17 & 32.34 & 45.58 \\
FlexSelect~\cite{zhang2025flexselect}$^{\S}$ & 0.5 & 47.12 & 48.99 & 58.62 & 45.60 & 51.07 & 58.37 & 39.00 & 33.18 & 47.74 \\
\rowcolor{blue!6} \textsc{MatryoVid} & 0.5 & \underline{51.48} & \underline{52.06} & \underline{60.78} & \underline{59.80} & \underline{52.85} & \underline{61.26} & \underline{42.85} & \underline{37.51} & \underline{52.32} \\
\cmidrule(l){1-11}
FastV~\cite{chen2024image} & 100 & 45.25 & 45.25 & 52.60 & 46.00 & 43.30 & 54.85 & 29.23 & 30.21 & 43.34 \\
PruneVID~\cite{huang2025prunevid} & 0.8 & 46.35 & 46.45 & 55.49 & 49.80 & 48.74 & 57.52 & 34.30 & 31.83 & 46.31 \\
\cmidrule(l){1-11}
EarlyToM ($2\times\!\to\!L_{18}$)~\cite{wang2026earlytom} & 1 & 39.30 & 42.48 & 47.45 & 37.80 & 40.74 & 53.41 & 26.11 & 28.02 & 39.41 \\
HoliTom ($2\times\!\to\!L_{18}$)~\cite{shao2026holitom} & 1 & 46.83 & 45.33 & 54.71 & 50.40 & 45.59 & 55.33 & 30.38 & 30.86 & 44.93 \\
FlashVID ($3.33\times\!\to\!L_{20}$)~\cite{fan2026flashvid} & 1.7 & 45.08 & 45.40 & 54.48 & 54.00 & 47.11 & 56.78 & 32.05 & 31.50 & 45.80 \\
\rowcolor{blue!6} \textsc{MatryoVid} (+HoliTom) & 1 & 52.70 & 52.51 & 62.62 & 61.40 & 53.67 & 62.22 & 42.68 & 37.83 & 53.20 \\
\rowcolor{blue!6} \textsc{MatryoVid} (+FlashVID) & 1.7 & \textbf{53.55} & \textbf{54.15} & \textbf{62.85} & \textbf{62.60} & \textbf{54.70} & \textbf{62.44} & \textbf{43.58} & \textbf{38.41} & \textbf{54.04} \\
\bottomrule\end{tabular}}
\end{table}

\begin{table}[!htbp]
\centering\scriptsize\renewcommand{\arraystretch}{0.92}
\caption{\textbf{Per-benchmark accuracy (\%) on LLaVA-Video-7B at 10\%, 5\%, 2\% retention.} 32 frames (6{,}272 visual tokens); MMBench-Video open-ended scores (0--3, Qwen3.5-27B judge) are rescaled by $\times100/3$. ``Pre'' is the fraction of visual tokens entering the LLM; In-LLM / two-stage methods prune further inside the LLM to the target ratio. Avg is the unweighted 8-benchmark mean (matches Table~\ref{tab:main} for methods shown there). Best per column in each block is \textbf{bold}; best Pre-LLM is \underline{underlined}.}
\label{tab:appx_perbench_llava_video_a}
\setlength{\tabcolsep}{3pt}\resizebox{\textwidth}{!}{%
\begin{tabular}{@{}lc|cccccccc|c@{}}\toprule
Method & Pre (\%) & MVBench & LongVideoBench & MLVU & EgoSchema & Video-MME & Video-MME (sub) & MMBench-Video & LVBench & Avg \\\midrule
Full (all tokens) & 100 & 60.63 & 58.19 & 67.63 & 59.20 & 62.19 & 68.15 & 52.40 & 41.96 & 58.79 \\
Blind (text only) & 0 & 39.20 & 42.71 & 49.47 & 26.20 & 42.59 & 55.07 & 25.38 & 27.18 & 38.48 \\
\midrule\multicolumn{11}{@{}l}{\textit{Retention ratio 10\%}} \\\midrule
Uniform Sampling & 10 & 55.20 & 55.42 & 63.03 & 49.80 & 57.52 & 64.41 & 45.22 & 37.70 & 53.54 \\
Random Sampling & 10 & 55.83 & 54.53 & 63.22 & 51.60 & 56.44 & 63.78 & 45.74 & 37.25 & 53.55 \\
VisionZip~\cite{yang2025visionzip} & 10 & 53.50 & 52.06 & 58.25 & 53.40 & 52.30 & 60.48 & 41.78 & 34.93 & 50.84 \\
VidCom2~\cite{liu2025video} & 10 & 52.48 & 46.45 & 55.82 & 46.40 & 48.63 & 58.00 & 37.27 & 31.70 & 47.09 \\
FastVID~\cite{shen2026fastvid} & 10 & 56.50 & 54.67 & 59.54 & 54.20 & 54.93 & 62.59 & 46.56 & 36.93 & 53.24 \\
EarlyToM~\cite{wang2026earlytom} & 10 & 56.38 & 54.30 & 58.34 & 55.20 & 53.37 & 62.04 & 44.11 & 35.51 & 52.41 \\
HoliTom~\cite{shao2026holitom} & 10 & 56.25 & 54.82 & 60.00 & 56.20 & 54.96 & 62.15 & 45.98 & 36.22 & 53.32 \\
FlashVID~\cite{fan2026flashvid} & 10 & 55.90 & 54.90 & 60.97 & 54.80 & 54.26 & 62.52 & 46.00 & 36.60 & 53.24 \\
KiToke~\cite{huang2026kitoke} & 10 & 58.05 & \underline{57.89} & 65.15 & 49.40 & 57.52 & 64.52 & 46.61 & 38.93 & 54.76 \\
ReDiPrune~\cite{yu2026rediprune} & 10 & 55.08 & 53.63 & 58.67 & 53.40 & 55.52 & 62.78 & 46.41 & 37.06 & 52.82 \\
CaCoVID~\cite{ma2026contribution} & 10 & 55.93 & 55.50 & 60.83 & \underline{56.40} & 56.56 & 65.81 & 47.25 & 39.25 & 54.69 \\
FlexSelect~\cite{zhang2025flexselect}$^{\S}$ & 10 & 57.90 & 56.47 & 64.60 & \underline{56.40} & 59.41 & 64.74 & 49.47 & 39.70 & 56.09 \\
\rowcolor{blue!6} \textsc{MatryoVid} & 10 & \underline{59.53} & 57.82 & \underline{66.02} & 56.00 & \underline{61.00} & \underline{67.41} & \underline{50.60} & \underline{40.93} & \underline{57.41} \\
\cmidrule(l){1-11}
FastV~\cite{chen2024image} & 100 & 55.70 & 52.80 & 59.45 & 50.40 & 54.85 & 63.11 & 43.53 & 36.48 & 52.04 \\
PruneVID~\cite{huang2025prunevid} & 16 & 57.63 & 57.07 & 61.10 & 56.40 & 57.93 & 64.81 & 48.08 & 37.57 & 55.07 \\
\cmidrule(l){1-11}
EarlyToM ($2\times\!\to\!L_{18}$)~\cite{wang2026earlytom} & 20 & 55.58 & 51.98 & 59.63 & 55.60 & 55.44 & 62.74 & 44.29 & 35.83 & 52.64 \\
HoliTom ($2\times\!\to\!L_{18}$)~\cite{shao2026holitom} & 20 & 57.90 & 55.95 & 62.34 & 57.80 & 57.67 & 64.30 & 47.66 & 38.48 & 55.26 \\
FlashVID ($3.33\times\!\to\!L_{20}$)~\cite{fan2026flashvid} & 33.3 & 59.88 & \textbf{58.56} & 64.18 & \textbf{59.00} & 59.44 & 66.26 & 50.58 & 38.09 & 57.00 \\
\rowcolor{blue!6} \textsc{MatryoVid} (+HoliTom) & 20 & \textbf{60.05} & 58.26 & 67.40 & 57.80 & 61.74 & \textbf{67.85} & 51.07 & \textbf{42.74} & 58.36 \\
\rowcolor{blue!6} \textsc{MatryoVid} (+FlashVID) & 33.3 & 59.90 & 58.41 & \textbf{68.00} & 58.80 & \textbf{61.89} & 67.81 & \textbf{51.72} & 42.29 & \textbf{58.60} \\
\midrule\multicolumn{11}{@{}l}{\textit{Retention ratio 5\%}} \\\midrule
Uniform Sampling & 5 & 53.60 & 52.43 & 60.09 & 46.60 & 54.41 & 62.63 & 42.77 & 36.09 & 51.08 \\
Random Sampling & 5 & 53.65 & 53.10 & 60.51 & 46.80 & 54.30 & 62.48 & 42.63 & 36.09 & 51.20 \\
VisionZip~\cite{yang2025visionzip} & 5 & 45.93 & 46.45 & 54.44 & 41.40 & 48.00 & 58.33 & 35.92 & 31.12 & 45.20 \\
VidCom2~\cite{liu2025video} & 5 & 50.95 & 45.25 & 53.79 & 43.40 & 47.52 & 57.30 & 34.77 & 31.57 & 45.57 \\
FastVID~\cite{shen2026fastvid} & 5 & 54.45 & 51.23 & 56.83 & 50.40 & 52.74 & 61.81 & 42.53 & 34.93 & 50.62 \\
EarlyToM~\cite{wang2026earlytom} & 5 & 51.93 & 48.84 & 56.05 & 45.00 & 48.70 & 58.56 & 36.54 & 31.31 & 47.12 \\
HoliTom~\cite{shao2026holitom} & 5 & 55.30 & 52.21 & 56.87 & 51.40 & 51.11 & 59.67 & 40.79 & 33.57 & 50.12 \\
FlashVID~\cite{fan2026flashvid} & 5 & 53.35 & 51.76 & 57.89 & 52.60 & 51.70 & 60.93 & 42.64 & 34.60 & 50.68 \\
KiToke~\cite{huang2026kitoke} & 5 & 57.25 & \underline{56.62} & 63.72 & 47.00 & 55.70 & 63.41 & 44.20 & 37.12 & 53.13 \\
ReDiPrune~\cite{yu2026rediprune} & 5 & 53.80 & 52.66 & 58.44 & 52.00 & 53.15 & 60.70 & 44.06 & 34.60 & 51.18 \\
CaCoVID~\cite{ma2026contribution} & 5 & 55.00 & 53.63 & 58.80 & \underline{54.40} & 54.85 & 63.81 & 44.48 & 37.25 & 52.78 \\
FlexSelect~\cite{zhang2025flexselect}$^{\S}$ & 5 & 55.88 & 54.90 & 62.53 & 52.60 & 56.93 & 63.70 & 46.23 & 39.32 & 54.01 \\
\rowcolor{blue!6} \textsc{MatryoVid} & 5 & \underline{58.70} & 56.54 & \underline{65.75} & 52.60 & \underline{60.00} & \underline{66.48} & \underline{49.53} & \underline{41.70} & \underline{56.41} \\
\cmidrule(l){1-11}
FastV~\cite{chen2024image} & 100 & 53.48 & 52.06 & 57.56 & 45.60 & 51.93 & 61.67 & 40.92 & 34.47 & 49.71 \\
PruneVID~\cite{huang2025prunevid} & 8 & 55.65 & 53.40 & 60.41 & 53.80 & 55.19 & 63.30 & 45.98 & 35.70 & 52.93 \\
\cmidrule(l){1-11}
EarlyToM ($2\times\!\to\!L_{18}$)~\cite{wang2026earlytom} & 10 & 53.50 & 49.59 & 56.74 & 52.00 & 51.89 & 60.22 & 39.34 & 32.28 & 49.45 \\
HoliTom ($2\times\!\to\!L_{18}$)~\cite{shao2026holitom} & 10 & 56.20 & 55.12 & 59.82 & 56.40 & 54.89 & 62.26 & 44.58 & 36.35 & 53.20 \\
FlashVID ($3.33\times\!\to\!L_{20}$)~\cite{fan2026flashvid} & 16.7 & 57.90 & 56.54 & 61.70 & 57.00 & 56.74 & 64.41 & 47.75 & 38.28 & 55.04 \\
\rowcolor{blue!6} \textsc{MatryoVid} (+HoliTom) & 10 & 59.40 & \textbf{57.97} & 66.62 & 57.20 & 60.85 & \textbf{67.56} & 49.15 & 41.70 & 57.56 \\
\rowcolor{blue!6} \textsc{MatryoVid} (+FlashVID) & 16.7 & \textbf{59.88} & 57.74 & \textbf{67.17} & \textbf{57.60} & \textbf{61.52} & 67.52 & \textbf{50.75} & \textbf{42.29} & \textbf{58.06} \\
\midrule\multicolumn{11}{@{}l}{\textit{Retention ratio 2\%}} \\\midrule
Uniform Sampling & 2 & 50.63 & 50.71 & 57.75 & 41.00 & 52.30 & 60.41 & 38.45 & 34.28 & 48.19 \\
Random Sampling & 2 & 49.93 & 50.41 & 58.02 & 42.40 & 51.89 & 60.63 & 38.25 & 32.99 & 48.07 \\
VisionZip~\cite{yang2025visionzip} & 2 & 42.60 & 44.43 & 53.93 & 35.00 & 46.70 & 57.11 & 31.67 & 29.57 & 42.63 \\
VidCom2~\cite{liu2025video} & 2 & 46.85 & 44.50 & 53.66 & 38.00 & 46.52 & 56.89 & 32.43 & 29.63 & 43.56 \\
FastVID~\cite{shen2026fastvid} & 2 & 48.93 & 47.34 & 54.90 & 43.00 & 50.00 & 59.48 & 36.79 & 32.67 & 46.64 \\
EarlyToM~\cite{wang2026earlytom} & 2 & 44.93 & 44.95 & 53.29 & 34.00 & 45.89 & 56.93 & 31.10 & 29.70 & 42.60 \\
HoliTom~\cite{shao2026holitom} & 2 & 49.48 & 47.57 & 56.00 & 37.20 & 47.85 & 57.96 & 35.24 & 30.02 & 45.17 \\
FlashVID~\cite{fan2026flashvid} & 2 & 46.68 & 47.94 & 54.62 & 40.60 & 48.44 & 58.22 & 35.27 & 29.89 & 45.21 \\
KiToke~\cite{huang2026kitoke} & 2 & 54.83 & 53.03 & 60.46 & 43.00 & 53.78 & 62.26 & 40.56 & 35.64 & 50.45 \\
ReDiPrune~\cite{yu2026rediprune} & 2 & 49.05 & 48.84 & 55.82 & 45.20 & 51.15 & 59.07 & 39.27 & 32.15 & 47.57 \\
CaCoVID~\cite{ma2026contribution} & 2 & 51.93 & 50.79 & 56.05 & 50.40 & 51.22 & 62.22 & 40.56 & 36.35 & 49.94 \\
FlexSelect~\cite{zhang2025flexselect}$^{\S}$ & 2 & 53.27 & 54.15 & 60.09 & 50.40 & 55.00 & 61.81 & 42.70 & 35.77 & 51.65 \\
\rowcolor{blue!6} \textsc{MatryoVid} & 2 & \underline{56.40} & \underline{55.12} & \underline{62.94} & \underline{51.20} & \underline{57.74} & \underline{65.70} & \underline{47.19} & \underline{40.48} & \underline{54.60} \\
\cmidrule(l){1-11}
FastV~\cite{chen2024image} & 100 & 50.18 & 47.57 & 55.86 & 42.40 & 49.74 & 59.56 & 35.64 & 33.83 & 46.85 \\
PruneVID~\cite{huang2025prunevid} & 3.2 & 52.68 & 51.08 & 58.53 & 46.60 & 53.19 & 61.11 & 42.94 & 34.15 & 50.04 \\
\cmidrule(l){1-11}
EarlyToM ($2\times\!\to\!L_{18}$)~\cite{wang2026earlytom} & 4 & 46.48 & 45.40 & 53.84 & 34.40 & 46.19 & 56.70 & 30.01 & 27.76 & 42.60 \\
HoliTom ($2\times\!\to\!L_{18}$)~\cite{shao2026holitom} & 4 & 53.60 & 49.89 & 57.29 & 46.40 & 50.41 & 59.41 & 37.74 & 32.15 & 48.36 \\
FlashVID ($3.33\times\!\to\!L_{20}$)~\cite{fan2026flashvid} & 6.6 & 54.48 & 54.23 & 59.03 & 53.80 & 53.19 & 61.67 & 43.49 & 36.02 & 51.99 \\
\rowcolor{blue!6} \textsc{MatryoVid} (+HoliTom) & 4 & 57.95 & 56.39 & 65.10 & 53.40 & 59.59 & 66.30 & 47.53 & 40.67 & 55.87 \\
\rowcolor{blue!6} \textsc{MatryoVid} (+FlashVID) & 6.6 & \textbf{59.08} & \textbf{57.44} & \textbf{65.24} & \textbf{55.20} & \textbf{60.33} & \textbf{67.26} & \textbf{47.85} & \textbf{41.64} & \textbf{56.76} \\
\bottomrule\end{tabular}}
\end{table}

\begin{table}[!htbp]
\centering\scriptsize\renewcommand{\arraystretch}{0.92}
\caption{\textbf{Per-benchmark accuracy (\%) on LLaVA-Video-7B at 1\%, 0.5\% retention.} 32 frames (6{,}272 visual tokens); MMBench-Video open-ended scores (0--3, Qwen3.5-27B judge) are rescaled by $\times100/3$. ``Pre'' is the fraction of visual tokens entering the LLM; In-LLM / two-stage methods prune further inside the LLM to the target ratio. Avg is the unweighted 8-benchmark mean (matches Table~\ref{tab:main} for methods shown there). Best per column in each block is \textbf{bold}; best Pre-LLM is \underline{underlined}.}
\label{tab:appx_perbench_llava_video_b}
\setlength{\tabcolsep}{3pt}\resizebox{\textwidth}{!}{%
\begin{tabular}{@{}lc|cccccccc|c@{}}\toprule
Method & Pre (\%) & MVBench & LongVideoBench & MLVU & EgoSchema & Video-MME & Video-MME (sub) & MMBench-Video & LVBench & Avg \\\midrule
Full (all tokens) & 100 & 60.63 & 58.19 & 67.63 & 59.20 & 62.19 & 68.15 & 52.40 & 41.96 & 58.79 \\
Blind (text only) & 0 & 39.20 & 42.71 & 49.47 & 26.20 & 42.59 & 55.07 & 25.38 & 27.18 & 38.48 \\
\midrule\multicolumn{11}{@{}l}{\textit{Retention ratio 1\%}} \\\midrule
Uniform Sampling & 1 & 48.33 & 48.47 & 56.05 & 36.20 & 49.81 & 59.41 & 34.83 & 31.89 & 45.62 \\
Random Sampling & 1 & 47.53 & 48.54 & 56.55 & 36.60 & 48.85 & 59.15 & 34.20 & 31.38 & 45.35 \\
VisionZip~\cite{yang2025visionzip} & 1 & 41.65 & 43.75 & 53.15 & 32.60 & 45.59 & 56.41 & 30.76 & 30.15 & 41.76 \\
VidCom2~\cite{liu2025video} & 1 & 43.43 & 44.05 & 52.51 & 34.00 & 46.11 & 57.30 & 30.56 & 29.63 & 42.20 \\
FastVID~\cite{shen2026fastvid} & 1 & 42.83 & 44.35 & 53.52 & 34.20 & 47.74 & 57.78 & 33.22 & 30.54 & 43.02 \\
EarlyToM~\cite{wang2026earlytom} & 1 & 41.58 & 43.38 & 51.63 & 33.20 & 44.44 & 55.89 & 29.06 & 29.63 & 41.10 \\
HoliTom~\cite{shao2026holitom} & 1 & 45.35 & 45.33 & 53.70 & 33.80 & 46.33 & 57.33 & 32.12 & 29.95 & 42.99 \\
FlashVID~\cite{fan2026flashvid} & 1 & 41.85 & 43.98 & 52.55 & 33.00 & 44.74 & 56.33 & 29.21 & 28.66 & 41.29 \\
KiToke~\cite{huang2026kitoke} & 1 & 52.03 & 51.31 & 57.79 & 39.40 & 51.41 & 61.04 & 37.17 & 33.44 & 47.95 \\
ReDiPrune~\cite{yu2026rediprune} & 1 & 44.80 & 46.67 & 54.34 & 38.40 & 48.93 & 58.11 & 35.59 & 31.12 & 44.75 \\
CaCoVID~\cite{ma2026contribution} & 1 & 50.18 & 49.21 & 54.39 & 46.20 & 48.41 & 60.48 & 36.46 & 34.02 & 47.42 \\
FlexSelect~\cite{zhang2025flexselect}$^{\S}$ & 1 & 50.67 & 51.46 & 57.43 & 46.40 & 54.56 & 60.89 & 39.80 & 35.18 & 49.55 \\
\rowcolor{blue!6} \textsc{MatryoVid} & 1 & \underline{55.15} & \underline{54.23} & \underline{60.74} & \underline{50.20} & \underline{56.00} & \underline{64.37} & \underline{44.25} & \underline{38.02} & \underline{52.87} \\
\cmidrule(l){1-11}
FastV~\cite{chen2024image} & 100 & 48.20 & 46.00 & 54.02 & 39.60 & 47.26 & 58.41 & 32.28 & 32.21 & 44.75 \\
PruneVID~\cite{huang2025prunevid} & 1.6 & 50.65 & 48.47 & 56.69 & 42.20 & 50.89 & 59.96 & 39.12 & 31.76 & 47.47 \\
\cmidrule(l){1-11}
EarlyToM ($2\times\!\to\!L_{18}$)~\cite{wang2026earlytom} & 2 & 42.23 & 42.93 & 50.16 & 29.00 & 42.63 & 55.00 & 26.74 & 27.05 & 39.47 \\
HoliTom ($2\times\!\to\!L_{18}$)~\cite{shao2026holitom} & 2 & 49.50 & 47.20 & 55.59 & 37.40 & 47.70 & 57.78 & 34.52 & 29.50 & 44.90 \\
FlashVID ($3.33\times\!\to\!L_{20}$)~\cite{fan2026flashvid} & 3.3 & 51.28 & 50.93 & 56.92 & 48.80 & 51.11 & 60.59 & 38.46 & 33.63 & 48.97 \\
\rowcolor{blue!6} \textsc{MatryoVid} (+HoliTom) & 2 & 56.53 & 55.50 & 62.53 & 52.20 & 57.85 & 65.52 & 45.48 & \textbf{40.22} & 54.48 \\
\rowcolor{blue!6} \textsc{MatryoVid} (+FlashVID) & 3.3 & \textbf{58.23} & \textbf{56.69} & \textbf{64.60} & \textbf{53.20} & \textbf{58.48} & \textbf{66.67} & \textbf{46.40} & \textbf{40.22} & \textbf{55.56} \\
\midrule\multicolumn{11}{@{}l}{\textit{Retention ratio 0.5\%}} \\\midrule
Uniform Sampling & 0.5 & 44.10 & 46.00 & 54.30 & 32.40 & 47.07 & 57.81 & 31.16 & 30.66 & 42.94 \\
Random Sampling & 0.5 & 44.95 & 45.47 & 54.48 & 33.00 & 46.85 & 58.04 & 31.43 & 30.41 & 43.08 \\
VisionZip~\cite{yang2025visionzip} & 0.5 & 41.50 & 43.46 & 52.05 & 32.20 & 44.52 & 56.11 & 28.56 & 29.50 & 40.99 \\
VidCom2~\cite{liu2025video} & 0.5 & 42.93 & 43.53 & 51.26 & 32.20 & 44.81 & 56.44 & 29.31 & 28.86 & 41.17 \\
FastVID~\cite{shen2026fastvid} & 0.5 & 42.05 & 44.05 & 52.83 & 32.20 & 47.41 & 57.56 & 31.41 & 30.47 & 42.25 \\
EarlyToM~\cite{wang2026earlytom} & 0.5 & 41.00 & 43.83 & 50.94 & 30.00 & 43.59 & 55.56 & 27.98 & 28.86 & 40.22 \\
HoliTom~\cite{shao2026holitom} & 0.5 & 41.88 & 43.46 & 52.05 & 32.20 & 44.78 & 56.26 & 29.23 & 29.44 & 41.16 \\
FlashVID~\cite{fan2026flashvid} & 0.5 & 41.63 & 43.38 & 52.14 & 31.80 & 44.93 & 56.56 & 29.20 & 28.73 & 41.05 \\
KiToke~\cite{huang2026kitoke} & 0.5 & 48.30 & 48.92 & 55.54 & 37.00 & 49.00 & 59.30 & 33.72 & 30.60 & 45.30 \\
ReDiPrune~\cite{yu2026rediprune} & 0.5 & 43.18 & 44.73 & 52.78 & 33.00 & 46.96 & 57.33 & 31.73 & 30.73 & 42.56 \\
CaCoVID~\cite{ma2026contribution} & 0.5 & 48.15 & 48.09 & 52.23 & 41.00 & 47.78 & 59.00 & 34.42 & 32.67 & 45.42 \\
FlexSelect~\cite{zhang2025flexselect}$^{\S}$ & 0.5 & 47.80 & 49.59 & 56.37 & 42.40 & 52.19 & 60.11 & 36.73 & 34.80 & 47.50 \\
\rowcolor{blue!6} \textsc{MatryoVid} & 0.5 & \underline{52.85} & \underline{52.95} & \underline{59.13} & \underline{45.60} & \underline{53.00} & \underline{62.44} & \underline{41.85} & \underline{36.22} & \underline{50.51} \\
\cmidrule(l){1-11}
FastV~\cite{chen2024image} & 100 & 45.50 & 45.33 & 52.69 & 36.40 & 46.04 & 57.41 & 30.21 & 30.79 & 43.05 \\
PruneVID~\cite{huang2025prunevid} & 0.8 & 45.38 & 45.77 & 53.93 & 34.00 & 47.63 & 58.56 & 35.00 & 30.08 & 43.79 \\
\cmidrule(l){1-11}
EarlyToM ($2\times\!\to\!L_{18}$)~\cite{wang2026earlytom} & 1 & 39.68 & 42.48 & 49.84 & 27.60 & 42.37 & 55.07 & 26.06 & 27.24 & 38.79 \\
HoliTom ($2\times\!\to\!L_{18}$)~\cite{shao2026holitom} & 1 & 45.63 & 45.47 & 53.61 & 33.80 & 46.52 & 57.33 & 30.56 & 30.08 & 42.88 \\
FlashVID ($3.33\times\!\to\!L_{20}$)~\cite{fan2026flashvid} & 1.7 & 45.53 & 46.30 & 53.93 & 39.00 & 47.26 & 57.85 & 32.95 & 30.54 & 44.17 \\
\rowcolor{blue!6} \textsc{MatryoVid} (+HoliTom) & 1 & 54.70 & 53.70 & 61.56 & 49.60 & 55.85 & 64.74 & 42.54 & 37.31 & 52.50 \\
\rowcolor{blue!6} \textsc{MatryoVid} (+FlashVID) & 1.7 & \textbf{55.75} & \textbf{54.60} & \textbf{62.57} & \textbf{51.00} & \textbf{57.67} & \textbf{65.11} & \textbf{43.28} & \textbf{39.25} & \textbf{53.65} \\
\bottomrule\end{tabular}}
\end{table}

\begin{table}[!htbp]
\centering\scriptsize\renewcommand{\arraystretch}{0.92}
\caption{\textbf{Per-benchmark accuracy (\%) on Qwen2.5-VL-7B at 10\%, 5\%, 2\% retention.} 32 frames (native dynamic-resolution 2-frame tubes); MMBench-Video open-ended scores (0--3, Qwen3.5-27B judge) are rescaled by $\times100/3$. ``Pre'' is the fraction of visual tokens entering the LLM; In-LLM / two-stage methods prune further inside the LLM to the target ratio. Avg is the unweighted 8-benchmark mean (matches Table~\ref{tab:main} for methods shown there). Best per column in each block is \textbf{bold}; best Pre-LLM is \underline{underlined}.}
\label{tab:appx_perbench_qwen25vl_a}
\setlength{\tabcolsep}{3pt}\resizebox{\textwidth}{!}{%
\begin{tabular}{@{}lc|cccccccc|c@{}}\toprule
Method & Pre (\%) & MVBench & LongVideoBench & MLVU & EgoSchema & Video-MME & Video-MME (sub) & MMBench-Video & LVBench & Avg \\\midrule
Full (all tokens) & 100 & 68.50 & 57.89 & 63.68 & 60.40 & 63.15 & 66.93 & 54.59 & 40.93 & 59.51 \\
Blind (text only) & 0 & 40.60 & 41.29 & 46.07 & 26.80 & 40.37 & 53.70 & 25.29 & 26.28 & 37.55 \\
\midrule\multicolumn{11}{@{}l}{\textit{Retention ratio 10\%}} \\\midrule
Uniform Sampling & 10 & 62.50 & 55.27 & 60.60 & 56.80 & 56.67 & 62.11 & 45.52 & 36.35 & 54.48 \\
Random Sampling & 10 & 61.98 & 56.02 & 59.17 & 55.40 & 56.44 & 62.37 & 44.69 & 36.60 & 54.08 \\
VisionZip~\cite{yang2025visionzip} & 10 & 62.80 & 53.93 & 60.09 & 56.20 & 57.96 & 63.56 & 46.60 & 36.67 & 54.73 \\
VidCom2~\cite{liu2025video} & 10 & 56.90 & 50.71 & 56.87 & 50.80 & 49.67 & 57.81 & 37.17 & 31.96 & 48.99 \\
FastVID~\cite{shen2026fastvid} & 10 & 63.20 & 54.08 & 60.97 & 55.80 & 57.33 & 63.22 & 46.98 & 37.06 & 54.83 \\
EarlyToM~\cite{wang2026earlytom} & 10 & 63.13 & 53.10 & 59.45 & 57.20 & 58.37 & 63.33 & 47.46 & 38.02 & 55.01 \\
HoliTom~\cite{shao2026holitom} & 10 & 63.83 & 54.15 & 59.91 & 58.20 & 57.52 & 62.85 & 47.31 & 38.35 & 55.27 \\
FlashVID~\cite{fan2026flashvid} & 10 & 63.55 & 56.25 & 60.83 & 57.00 & 55.96 & 62.63 & 44.11 & 36.54 & 54.61 \\
KiToke~\cite{huang2026kitoke} & 10 & 63.05 & 55.05 & 58.34 & 56.40 & 52.70 & 60.78 & 41.15 & 36.09 & 52.95 \\
ReDiPrune~\cite{yu2026rediprune} & 10 & 62.00 & 55.05 & 60.51 & 54.60 & 57.33 & 63.00 & 45.90 & 37.06 & 54.43 \\
CaCoVID~\cite{ma2026contribution} & 10 & 63.70 & 55.20 & 59.17 & 57.80 & 56.44 & 63.07 & 45.66 & 36.15 & 54.65 \\
FlexSelect~\cite{zhang2025flexselect} & 10 & 63.75 & \underline{56.69} & 61.06 & 59.60 & \underline{59.70} & 63.63 & 48.73 & 38.28 & 56.43 \\
\rowcolor{blue!6} \textsc{MatryoVid} & 10 & \underline{65.23} & 54.82 & \underline{61.75} & \underline{60.40} & 58.70 & \underline{63.96} & \underline{50.67} & \underline{39.38} & \underline{56.86} \\
\cmidrule(l){1-11}
FastV~\cite{chen2024image} & 100 & 61.40 & 49.89 & 57.06 & 55.20 & 57.04 & 62.41 & 45.90 & 35.70 & 53.08 \\
PruneVID~\cite{huang2025prunevid} & 16 & 64.80 & 56.39 & 60.60 & 57.80 & 55.56 & 63.26 & 44.69 & 36.09 & 54.90 \\
\cmidrule(l){1-11}
EarlyToM ($2\times\!\to\!L_{3}$)~\cite{wang2026earlytom} & 20 & 63.60 & 53.55 & 58.99 & 59.40 & 58.81 & 63.89 & 47.48 & 36.60 & 55.29 \\
HoliTom ($2\times\!\to\!L_{18}$)~\cite{shao2026holitom} & 20 & 65.70 & 56.32 & 61.52 & 60.40 & 59.56 & \textbf{65.30} & 50.28 & 38.86 & 57.24 \\
FlashVID ($3.33\times\!\to\!L_{20}$)~\cite{fan2026flashvid} & 33.3 & 66.78 & 57.52 & 61.70 & 59.20 & 59.78 & 64.89 & 49.52 & 38.67 & 57.26 \\
\rowcolor{blue!6} \textsc{MatryoVid} (+HoliTom) & 20 & 67.23 & 56.99 & 62.76 & \textbf{61.60} & 60.63 & 64.93 & 51.16 & 40.67 & 58.25 \\
\rowcolor{blue!6} \textsc{MatryoVid} (+FlashVID) & 33.3 & \textbf{67.63} & \textbf{58.71} & \textbf{63.26} & 60.40 & \textbf{61.89} & 64.96 & \textbf{51.98} & \textbf{40.87} & \textbf{58.71} \\
\midrule\multicolumn{11}{@{}l}{\textit{Retention ratio 5\%}} \\\midrule
Uniform Sampling & 5 & 59.30 & 52.66 & 58.71 & 51.40 & 53.44 & 60.78 & 42.97 & 34.93 & 51.77 \\
Random Sampling & 5 & 58.90 & 52.66 & 56.97 & 54.80 & 55.04 & 61.00 & 42.29 & 34.41 & 52.01 \\
VisionZip~\cite{yang2025visionzip} & 5 & 58.93 & 51.91 & 57.66 & 54.00 & 55.37 & 61.00 & 43.94 & 33.96 & 52.10 \\
VidCom2~\cite{liu2025video} & 5 & 54.70 & 47.42 & 53.38 & 47.00 & 45.74 & 55.93 & 31.97 & 31.18 & 45.92 \\
FastVID~\cite{shen2026fastvid} & 5 & 60.18 & 52.88 & 58.99 & 54.20 & 55.07 & 61.30 & 43.74 & 35.70 & 52.76 \\
EarlyToM~\cite{wang2026earlytom} & 5 & 60.33 & 51.53 & 57.29 & 54.40 & 54.89 & 62.04 & 44.76 & 35.12 & 52.55 \\
HoliTom~\cite{shao2026holitom} & 5 & 61.20 & 52.21 & 57.84 & 54.60 & 54.74 & 61.33 & 44.53 & 35.70 & 52.77 \\
FlashVID~\cite{fan2026flashvid} & 5 & 60.33 & 54.82 & 59.13 & 53.20 & 53.26 & 61.04 & 40.97 & 35.31 & 52.26 \\
KiToke~\cite{huang2026kitoke} & 5 & 61.48 & 54.45 & 57.43 & 55.20 & 51.30 & 60.07 & 38.23 & 34.54 & 51.59 \\
ReDiPrune~\cite{yu2026rediprune} & 5 & 58.75 & 53.78 & 58.48 & 52.00 & 55.26 & 61.81 & 42.63 & 35.44 & 52.27 \\
CaCoVID~\cite{ma2026contribution} & 5 & 60.65 & 54.00 & 57.79 & 54.60 & 55.04 & 61.41 & 42.36 & 35.12 & 52.62 \\
FlexSelect~\cite{zhang2025flexselect} & 5 & 61.20 & \underline{56.47} & 59.40 & 55.60 & \underline{58.89} & 62.56 & 46.26 & 38.22 & 54.83 \\
\rowcolor{blue!6} \textsc{MatryoVid} & 5 & \underline{63.53} & 54.08 & \underline{61.06} & \underline{57.80} & 57.52 & \underline{64.19} & \underline{48.65} & \underline{38.67} & \underline{55.69} \\
\cmidrule(l){1-11}
FastV~\cite{chen2024image} & 100 & 52.48 & 45.92 & 54.11 & 47.20 & 52.96 & 59.37 & 39.89 & 32.47 & 48.05 \\
PruneVID~\cite{huang2025prunevid} & 8 & 63.28 & 54.38 & 59.91 & 57.00 & 53.56 & 61.30 & 41.98 & 34.80 & 53.28 \\
\cmidrule(l){1-11}
EarlyToM ($2\times\!\to\!L_{3}$)~\cite{wang2026earlytom} & 10 & 60.63 & 50.34 & 56.97 & 54.80 & 56.63 & 62.15 & 44.04 & 34.67 & 52.53 \\
HoliTom ($2\times\!\to\!L_{18}$)~\cite{shao2026holitom} & 10 & 63.48 & 54.08 & 59.95 & 58.20 & 57.96 & 62.81 & 47.11 & 38.48 & 55.26 \\
FlashVID ($3.33\times\!\to\!L_{20}$)~\cite{fan2026flashvid} & 16.7 & 64.98 & \textbf{56.77} & 61.52 & 58.20 & 57.11 & 62.96 & 45.60 & 37.31 & 55.56 \\
\rowcolor{blue!6} \textsc{MatryoVid} (+HoliTom) & 10 & 65.45 & 55.65 & 62.11 & 60.00 & 58.89 & 64.15 & 50.30 & 38.86 & 56.93 \\
\rowcolor{blue!6} \textsc{MatryoVid} (+FlashVID) & 16.7 & \textbf{66.23} & 56.17 & \textbf{62.30} & \textbf{61.20} & \textbf{60.22} & \textbf{64.85} & \textbf{50.50} & \textbf{40.54} & \textbf{57.75} \\
\midrule\multicolumn{11}{@{}l}{\textit{Retention ratio 2\%}} \\\midrule
Uniform Sampling & 2 & 54.60 & 50.34 & 55.08 & 49.40 & 52.00 & 59.85 & 39.08 & 32.60 & 49.12 \\
Random Sampling & 2 & 53.95 & 51.31 & 55.26 & 48.40 & 49.26 & 58.78 & 38.25 & 32.02 & 48.40 \\
VisionZip~\cite{yang2025visionzip} & 2 & 54.08 & 47.72 & 55.08 & 46.20 & 51.78 & 59.41 & 37.75 & 31.44 & 47.93 \\
VidCom2~\cite{liu2025video} & 2 & 53.03 & 45.85 & 53.84 & 45.00 & 45.96 & 56.26 & 30.55 & 29.37 & 44.98 \\
FastVID~\cite{shen2026fastvid} & 2 & 54.83 & 50.64 & 55.45 & 46.60 & 52.19 & 59.89 & 38.61 & 32.15 & 48.80 \\
EarlyToM~\cite{wang2026earlytom} & 2 & 55.20 & 47.79 & 54.85 & 48.00 & 51.63 & 59.74 & 38.22 & 31.83 & 48.41 \\
HoliTom~\cite{shao2026holitom} & 2 & 56.60 & 48.24 & 55.68 & 48.80 & 51.96 & 59.78 & 39.94 & 33.25 & 49.28 \\
FlashVID~\cite{fan2026flashvid} & 2 & 57.00 & 52.95 & 55.63 & 50.60 & 50.78 & 60.04 & 38.12 & 34.22 & 49.92 \\
KiToke~\cite{huang2026kitoke} & 2 & 57.50 & 52.58 & 55.72 & 51.60 & 49.15 & 59.63 & 36.75 & 33.76 & 49.59 \\
ReDiPrune~\cite{yu2026rediprune} & 2 & 54.33 & 50.41 & 56.00 & 48.60 & 51.63 & 59.48 & 38.52 & 32.60 & 48.95 \\
CaCoVID~\cite{ma2026contribution} & 2 & 56.30 & 50.93 & 55.77 & 51.60 & 50.70 & 60.22 & 38.52 & 32.73 & 49.60 \\
FlexSelect~\cite{zhang2025flexselect} & 2 & 58.40 & \underline{54.00} & 58.48 & 50.40 & \underline{56.81} & 61.19 & 41.98 & 35.96 & 52.15 \\
\rowcolor{blue!6} \textsc{MatryoVid} & 2 & \underline{60.20} & 52.66 & \underline{59.86} & \underline{53.00} & 55.67 & \underline{62.26} & \underline{45.66} & \underline{36.35} & \underline{53.21} \\
\cmidrule(l){1-11}
FastV~\cite{chen2024image} & 100 & 46.80 & 44.20 & 51.59 & 35.40 & 46.37 & 55.85 & 32.80 & 29.37 & 42.80 \\
PruneVID~\cite{huang2025prunevid} & 3.2 & 59.40 & 52.43 & 57.01 & 53.80 & 51.44 & 60.48 & 39.06 & 34.47 & 51.01 \\
\cmidrule(l){1-11}
EarlyToM ($2\times\!\to\!L_{3}$)~\cite{wang2026earlytom} & 4 & 55.85 & 46.75 & 54.80 & 48.80 & 52.81 & 59.74 & 37.80 & 32.15 & 48.59 \\
HoliTom ($2\times\!\to\!L_{18}$)~\cite{shao2026holitom} & 4 & 59.83 & 50.86 & 57.52 & 53.80 & 54.26 & 61.52 & 42.98 & 34.15 & 51.87 \\
FlashVID ($3.33\times\!\to\!L_{20}$)~\cite{fan2026flashvid} & 6.6 & 62.05 & \textbf{55.72} & 59.72 & 55.60 & 54.15 & 61.44 & 41.54 & 36.09 & 53.29 \\
\rowcolor{blue!6} \textsc{MatryoVid} (+HoliTom) & 4 & 63.30 & 54.53 & 61.01 & \textbf{57.40} & 56.30 & 63.33 & 47.32 & 37.31 & 55.06 \\
\rowcolor{blue!6} \textsc{MatryoVid} (+FlashVID) & 6.6 & \textbf{64.58} & 54.82 & \textbf{61.79} & 57.20 & \textbf{58.59} & \textbf{64.19} & \textbf{49.12} & \textbf{38.28} & \textbf{56.07} \\
\bottomrule\end{tabular}}
\end{table}

\begin{table}[!htbp]
\centering\scriptsize\renewcommand{\arraystretch}{0.92}
\caption{\textbf{Per-benchmark accuracy (\%) on Qwen2.5-VL-7B at 1\%, 0.5\% retention.} 32 frames (native dynamic-resolution 2-frame tubes); MMBench-Video open-ended scores (0--3, Qwen3.5-27B judge) are rescaled by $\times100/3$. ``Pre'' is the fraction of visual tokens entering the LLM; In-LLM / two-stage methods prune further inside the LLM to the target ratio. Avg is the unweighted 8-benchmark mean (matches Table~\ref{tab:main} for methods shown there). Best per column in each block is \textbf{bold}; best Pre-LLM is \underline{underlined}.}
\label{tab:appx_perbench_qwen25vl_b}
\setlength{\tabcolsep}{3pt}\resizebox{\textwidth}{!}{%
\begin{tabular}{@{}lc|cccccccc|c@{}}\toprule
Method & Pre (\%) & MVBench & LongVideoBench & MLVU & EgoSchema & Video-MME & Video-MME (sub) & MMBench-Video & LVBench & Avg \\\midrule
Full (all tokens) & 100 & 68.50 & 57.89 & 63.68 & 60.40 & 63.15 & 66.93 & 54.59 & 40.93 & 59.51 \\
Blind (text only) & 0 & 40.60 & 41.29 & 46.07 & 26.80 & 40.37 & 53.70 & 25.29 & 26.28 & 37.55 \\
\midrule\multicolumn{11}{@{}l}{\textit{Retention ratio 1\%}} \\\midrule
Uniform Sampling & 1 & 51.50 & 49.59 & 52.55 & 44.20 & 48.56 & 57.85 & 35.83 & 30.54 & 46.33 \\
Random Sampling & 1 & 51.60 & 49.81 & 52.74 & 42.80 & 49.37 & 57.22 & 36.50 & 29.31 & 46.17 \\
VisionZip~\cite{yang2025visionzip} & 1 & 51.00 & 45.77 & 52.09 & 39.00 & 48.44 & 57.59 & 33.40 & 29.24 & 44.57 \\
VidCom2~\cite{liu2025video} & 1 & 50.45 & 46.45 & 52.14 & 40.00 & 46.37 & 55.78 & 31.43 & 29.50 & 44.02 \\
FastVID~\cite{shen2026fastvid} & 1 & 52.08 & 47.12 & 53.20 & 40.20 & 48.59 & 58.30 & 33.87 & 29.24 & 45.33 \\
EarlyToM~\cite{wang2026earlytom} & 1 & 52.38 & 45.55 & 52.05 & 40.80 & 48.81 & 57.89 & 33.17 & 29.31 & 45.00 \\
HoliTom~\cite{shao2026holitom} & 1 & 54.40 & 47.05 & 52.83 & 44.60 & 50.56 & 58.67 & 35.44 & 30.73 & 46.79 \\
FlashVID~\cite{fan2026flashvid} & 1 & 54.30 & 49.36 & 54.44 & 48.80 & 49.67 & 58.81 & 35.94 & 32.80 & 48.02 \\
KiToke~\cite{huang2026kitoke} & 1 & 55.25 & 51.98 & 53.70 & 49.00 & 48.78 & 58.37 & 35.07 & 31.44 & 47.95 \\
ReDiPrune~\cite{yu2026rediprune} & 1 & 51.35 & 47.87 & 51.95 & 42.80 & 49.22 & 58.00 & 35.25 & 30.60 & 45.88 \\
CaCoVID~\cite{ma2026contribution} & 1 & 52.88 & 49.44 & 53.52 & 46.60 & 49.30 & 58.00 & 36.17 & 31.83 & 47.22 \\
FlexSelect~\cite{zhang2025flexselect} & 1 & 55.73 & 52.43 & 57.10 & 47.60 & \underline{55.11} & 59.85 & 38.84 & \underline{36.86} & 50.44 \\
\rowcolor{blue!6} \textsc{MatryoVid} & 1 & \underline{58.38} & \underline{52.80} & \underline{58.44} & \underline{49.80} & 53.85 & \underline{61.96} & \underline{43.21} & 34.73 & \underline{51.65} \\
\cmidrule(l){1-11}
FastV~\cite{chen2024image} & 100 & 43.80 & 44.58 & 49.70 & 32.60 & 43.07 & 54.48 & 29.15 & 28.15 & 40.69 \\
PruneVID~\cite{huang2025prunevid} & 1.6 & 55.60 & 50.04 & 55.49 & 50.20 & 49.93 & 59.11 & 37.02 & 32.67 & 48.76 \\
\cmidrule(l){1-11}
EarlyToM ($2\times\!\to\!L_{3}$)~\cite{wang2026earlytom} & 2 & 51.95 & 45.70 & 52.87 & 38.60 & 49.00 & 57.63 & 31.68 & 30.34 & 44.72 \\
HoliTom ($2\times\!\to\!L_{18}$)~\cite{shao2026holitom} & 2 & 56.95 & 47.94 & 55.91 & 49.20 & 52.11 & 59.67 & 37.84 & 33.12 & 49.09 \\
FlashVID ($3.33\times\!\to\!L_{20}$)~\cite{fan2026flashvid} & 3.3 & 58.58 & \textbf{54.38} & 57.61 & 52.20 & 52.11 & 60.70 & 39.64 & 35.31 & 51.32 \\
\rowcolor{blue!6} \textsc{MatryoVid} (+HoliTom) & 2 & 59.98 & 52.73 & 59.59 & 53.00 & 55.44 & 62.59 & 44.35 & 35.57 & 52.91 \\
\rowcolor{blue!6} \textsc{MatryoVid} (+FlashVID) & 3.3 & \textbf{61.95} & 53.93 & \textbf{61.33} & \textbf{55.00} & \textbf{56.30} & \textbf{62.89} & \textbf{46.97} & \textbf{37.31} & \textbf{54.46} \\
\midrule\multicolumn{11}{@{}l}{\textit{Retention ratio 0.5\%}} \\\midrule
Uniform Sampling & 0.5 & 48.63 & 46.15 & 50.99 & 40.80 & 46.30 & 56.41 & 33.98 & 29.63 & 44.11 \\
Random Sampling & 0.5 & 48.15 & 46.90 & 51.36 & 40.60 & 46.56 & 57.63 & 32.91 & 29.31 & 44.18 \\
VisionZip~\cite{yang2025visionzip} & 0.5 & 47.78 & 43.61 & 50.62 & 36.80 & 46.30 & 56.15 & 29.90 & 30.34 & 42.69 \\
VidCom2~\cite{liu2025video} & 0.5 & 48.95 & 44.28 & 51.72 & 34.40 & 45.56 & 55.59 & 30.78 & 28.99 & 42.53 \\
FastVID~\cite{shen2026fastvid} & 0.5 & 48.18 & 44.80 & 50.76 & 36.20 & 45.89 & 56.41 & 30.60 & 28.47 & 42.66 \\
EarlyToM~\cite{wang2026earlytom} & 0.5 & 49.25 & 43.16 & 49.33 & 36.00 & 45.63 & 56.44 & 29.16 & 28.92 & 42.24 \\
HoliTom~\cite{shao2026holitom} & 0.5 & 52.43 & 45.40 & 49.56 & 39.40 & 47.41 & 56.78 & 32.32 & 29.31 & 44.08 \\
FlashVID~\cite{fan2026flashvid} & 0.5 & 51.15 & 48.39 & 50.99 & 45.00 & 47.81 & 58.15 & 33.65 & 30.86 & 45.75 \\
KiToke~\cite{huang2026kitoke} & 0.5 & 52.65 & 48.17 & 53.15 & 45.20 & 46.67 & 57.63 & 33.76 & 30.60 & 45.98 \\
ReDiPrune~\cite{yu2026rediprune} & 0.5 & 46.43 & 44.88 & 50.53 & 34.00 & 46.07 & 56.30 & 31.41 & 29.95 & 42.45 \\
CaCoVID~\cite{ma2026contribution} & 0.5 & 49.78 & 48.39 & 52.32 & 40.00 & 46.96 & 57.41 & 32.62 & 30.66 & 44.77 \\
FlexSelect~\cite{zhang2025flexselect} & 0.5 & 53.68 & 50.56 & 55.63 & 43.40 & \underline{52.70} & 57.96 & 36.32 & \underline{\textbf{36.09}} & 48.29 \\
\rowcolor{blue!6} \textsc{MatryoVid} & 0.5 & \underline{56.10} & \underline{50.93} & \underline{55.82} & \underline{47.20} & 51.93 & \underline{60.78} & \underline{41.34} & 33.96 & \underline{49.76} \\
\cmidrule(l){1-11}
FastV~\cite{chen2024image} & 100 & 42.55 & 43.01 & 47.08 & 31.00 & 41.70 & 54.04 & 27.06 & 27.50 & 39.24 \\
PruneVID~\cite{huang2025prunevid} & 0.8 & 52.18 & 47.27 & 53.24 & 42.80 & 47.56 & 57.89 & 34.17 & 30.86 & 45.75 \\
\cmidrule(l){1-11}
EarlyToM ($2\times\!\to\!L_{3}$)~\cite{wang2026earlytom} & 1 & 48.63 & 45.10 & 49.61 & 34.80 & 45.00 & 55.48 & 26.96 & 28.41 & 41.75 \\
HoliTom ($2\times\!\to\!L_{18}$)~\cite{shao2026holitom} & 1 & 54.70 & 47.27 & 52.78 & 44.60 & 50.37 & 58.70 & 34.15 & 30.79 & 46.67 \\
FlashVID ($3.33\times\!\to\!L_{20}$)~\cite{fan2026flashvid} & 1.7 & 56.00 & \textbf{52.36} & 55.63 & 50.00 & 49.78 & 59.56 & 36.57 & 35.12 & 49.38 \\
\rowcolor{blue!6} \textsc{MatryoVid} (+HoliTom) & 1 & 56.70 & 52.06 & 57.66 & 50.20 & 53.04 & 61.85 & 42.61 & 34.67 & 51.10 \\
\rowcolor{blue!6} \textsc{MatryoVid} (+FlashVID) & 1.7 & \textbf{59.65} & 52.13 & \textbf{58.94} & \textbf{53.00} & \textbf{54.89} & \textbf{62.15} & \textbf{44.99} & 35.18 & \textbf{52.62} \\
\bottomrule\end{tabular}}
\end{table}

\begin{table}[!htbp]
\centering\scriptsize\renewcommand{\arraystretch}{0.92}
\caption{\textbf{Per-benchmark accuracy (\%) on Qwen3-VL-8B at 10\%, 5\%, 2\% retention.} 32 frames (native dynamic-resolution 2-frame tubes); MMBench-Video open-ended scores (0--3, Qwen3.5-27B judge) are rescaled by $\times100/3$. ``Pre'' is the fraction of visual tokens entering the LLM; In-LLM / two-stage methods prune further inside the LLM to the target ratio. Avg is the unweighted 8-benchmark mean (matches Table~\ref{tab:main} for methods shown there). Best per column in each block is \textbf{bold}; best Pre-LLM is \underline{underlined}.}
\label{tab:appx_perbench_qwen3vl_a}
\setlength{\tabcolsep}{3pt}\resizebox{\textwidth}{!}{%
\begin{tabular}{@{}lc|cccccccc|c@{}}\toprule
Method & Pre (\%) & MVBench & LongVideoBench & MLVU & EgoSchema & Video-MME & Video-MME (sub) & MMBench-Video & LVBench & Avg \\\midrule
Full (all tokens) & 100 & 68.53 & 60.21 & 67.26 & 66.80 & 65.00 & 70.19 & 61.18 & 40.99 & 62.52 \\
Blind (text only) & 0 & 38.55 & 43.68 & 45.33 & 34.80 & 43.11 & 55.33 & 26.19 & 27.18 & 39.27 \\
\midrule\multicolumn{11}{@{}l}{\textit{Retention ratio 10\%}} \\\midrule
Uniform Sampling & 10 & 60.43 & 56.84 & 61.38 & 60.80 & 57.74 & 64.89 & 51.56 & 34.15 & 55.97 \\
Random Sampling & 10 & 61.48 & 56.69 & 61.43 & 61.60 & 58.52 & 64.63 & 51.96 & 34.99 & 56.41 \\
VisionZip~\cite{yang2025visionzip} & 10 & 61.25 & 55.27 & 60.92 & 60.80 & 59.74 & 65.93 & 51.27 & 35.77 & 56.37 \\
VidCom2~\cite{liu2025video} & 10 & 55.85 & 50.41 & 57.15 & 57.20 & 53.37 & 60.89 & 43.34 & 33.63 & 51.48 \\
FastVID~\cite{shen2026fastvid} & 10 & 61.45 & 57.44 & 61.10 & 61.20 & 60.00 & 67.11 & 49.70 & 36.41 & 56.80 \\
EarlyToM~\cite{wang2026earlytom} & 10 & 64.65 & 54.60 & 61.38 & 62.20 & 60.19 & 66.96 & 52.24 & 35.96 & 57.27 \\
HoliTom~\cite{shao2026holitom} & 10 & 65.30 & 55.20 & 60.87 & 61.60 & 60.11 & 66.59 & 53.19 & 36.22 & 57.39 \\
FlashVID~\cite{fan2026flashvid} & 10 & 63.98 & 57.97 & 62.16 & 61.00 & 59.26 & 66.41 & 50.12 & 36.22 & 57.14 \\
KiToke~\cite{huang2026kitoke} & 10 & 62.23 & 58.49 & 62.76 & 61.20 & 59.59 & 65.66 & 52.01 & 36.99 & 57.37 \\
ReDiPrune~\cite{yu2026rediprune} & 10 & 61.93 & 56.92 & 61.66 & 61.60 & 60.33 & 66.70 & 52.04 & 37.06 & 57.28 \\
\rowcolor{blue!6} \textsc{MatryoVid} & 10 & \underline{65.53} & \underline{58.56} & \underline{65.33} & \underline{63.60} & \underline{62.63} & \underline{67.59} & \underline{57.45} & \underline{39.12} & \underline{59.98} \\
\cmidrule(l){1-11}
FastV~\cite{chen2024image} & 100 & 58.83 & 52.06 & 58.39 & 54.00 & 56.00 & 63.63 & 47.03 & 34.86 & 53.10 \\
PruneVID~\cite{huang2025prunevid} & 16 & 66.08 & 59.01 & 63.91 & 64.20 & 60.63 & 67.33 & 51.33 & 37.77 & 58.78 \\
\cmidrule(l){1-11}
EarlyToM ($2\times\!\to\!L_{3}$)~\cite{wang2026earlytom} & 20 & 65.88 & 55.50 & 61.43 & 62.20 & 60.59 & 67.26 & 54.94 & 37.19 & 58.12 \\
HoliTom ($2\times\!\to\!L_{18}$)~\cite{shao2026holitom} & 20 & 66.80 & 57.44 & 63.63 & 64.00 & 62.74 & 68.44 & 56.69 & 38.67 & 59.80 \\
FlashVID ($3.33\times\!\to\!L_{20}$)~\cite{fan2026flashvid} & 33.3 & \textbf{68.08} & 59.54 & 65.38 & 65.20 & 63.26 & 68.63 & 53.94 & 39.64 & 60.46 \\
\rowcolor{blue!6} \textsc{MatryoVid} (+HoliTom) & 20 & 66.78 & \textbf{59.91} & 66.34 & 66.20 & 62.78 & 68.63 & \textbf{58.01} & 40.15 & 61.10 \\
\rowcolor{blue!6} \textsc{MatryoVid} (+FlashVID) & 33.3 & 67.95 & 59.46 & \textbf{66.39} & \textbf{66.60} & \textbf{63.85} & \textbf{69.26} & 57.79 & \textbf{40.54} & \textbf{61.48} \\
\midrule\multicolumn{11}{@{}l}{\textit{Retention ratio 5\%}} \\\midrule
Uniform Sampling & 5 & 57.23 & 53.78 & 58.39 & 58.20 & 56.33 & 63.89 & 48.50 & 34.54 & 53.86 \\
Random Sampling & 5 & 56.25 & 53.70 & 58.62 & 57.60 & 55.74 & 62.96 & 48.16 & 32.80 & 53.23 \\
VisionZip~\cite{yang2025visionzip} & 5 & 53.48 & 51.98 & 55.77 & 53.60 & 56.07 & 64.07 & 45.23 & 32.60 & 51.60 \\
VidCom2~\cite{liu2025video} & 5 & 52.45 & 48.99 & 54.48 & 51.20 & 50.11 & 59.37 & 39.44 & 31.83 & 48.48 \\
FastVID~\cite{shen2026fastvid} & 5 & 55.63 & 55.20 & 57.61 & 53.60 & 56.41 & 64.59 & 44.56 & 33.83 & 52.68 \\
EarlyToM~\cite{wang2026earlytom} & 5 & 58.00 & 51.91 & 57.15 & 54.20 & 56.26 & 64.11 & 46.23 & 33.83 & 52.71 \\
HoliTom~\cite{shao2026holitom} & 5 & 60.35 & 53.10 & 57.38 & 54.60 & 56.78 & 63.96 & 47.46 & 33.38 & 53.38 \\
FlashVID~\cite{fan2026flashvid} & 5 & 60.10 & 55.80 & 59.40 & 59.20 & 56.67 & 65.30 & 45.50 & 35.18 & 54.64 \\
KiToke~\cite{huang2026kitoke} & 5 & 59.68 & 56.32 & 61.24 & 57.40 & 57.26 & 64.77 & 48.12 & 34.86 & 54.96 \\
ReDiPrune~\cite{yu2026rediprune} & 5 & 57.38 & 54.67 & 58.94 & 58.20 & 57.67 & 64.96 & 49.68 & 34.67 & 54.52 \\
\rowcolor{blue!6} \textsc{MatryoVid} & 5 & \underline{63.43} & \underline{56.62} & \underline{63.72} & \underline{61.00} & \underline{60.63} & \underline{66.78} & \underline{55.96} & \underline{37.83} & \underline{58.25} \\
\cmidrule(l){1-11}
FastV~\cite{chen2024image} & 100 & 52.28 & 49.96 & 55.45 & 52.20 & 52.89 & 61.74 & 41.09 & 34.09 & 49.96 \\
PruneVID~\cite{huang2025prunevid} & 8 & 62.73 & 58.12 & 61.56 & 60.20 & 56.96 & 64.93 & 47.51 & 37.12 & 56.14 \\
\cmidrule(l){1-11}
EarlyToM ($2\times\!\to\!L_{3}$)~\cite{wang2026earlytom} & 10 & 62.55 & 52.28 & 58.94 & 59.60 & 57.89 & 65.37 & 49.38 & 34.54 & 55.07 \\
HoliTom ($2\times\!\to\!L_{18}$)~\cite{shao2026holitom} & 10 & 64.33 & 54.90 & 60.60 & 61.60 & 59.89 & 66.78 & 52.39 & 36.15 & 57.08 \\
FlashVID ($3.33\times\!\to\!L_{20}$)~\cite{fan2026flashvid} & 16.7 & \textbf{66.73} & 58.12 & 63.13 & 63.20 & 60.56 & 67.04 & 50.02 & 37.83 & 58.33 \\
\rowcolor{blue!6} \textsc{MatryoVid} (+HoliTom) & 10 & 65.45 & 57.82 & 65.43 & 63.40 & 61.96 & 67.33 & 55.92 & 39.06 & 59.55 \\
\rowcolor{blue!6} \textsc{MatryoVid} (+FlashVID) & 16.7 & 66.60 & \textbf{59.24} & \textbf{66.30} & \textbf{65.80} & \textbf{62.78} & \textbf{68.04} & \textbf{56.60} & \textbf{39.38} & \textbf{60.59} \\
\midrule\multicolumn{11}{@{}l}{\textit{Retention ratio 2\%}} \\\midrule
Uniform Sampling & 2 & 52.28 & 51.98 & 56.74 & \underline{56.00} & 52.44 & 61.19 & 43.14 & 31.96 & 50.72 \\
Random Sampling & 2 & 50.63 & 50.79 & 55.91 & 52.00 & 51.89 & 61.11 & 42.39 & 30.66 & 49.42 \\
VisionZip~\cite{yang2025visionzip} & 2 & 45.50 & 48.99 & 53.01 & 46.00 & 49.96 & 59.78 & 37.37 & 29.95 & 46.32 \\
VidCom2~\cite{liu2025video} & 2 & 49.13 & 47.27 & 53.29 & 48.00 & 49.15 & 58.22 & 37.22 & 30.99 & 46.66 \\
FastVID~\cite{shen2026fastvid} & 2 & 48.35 & 51.83 & 54.30 & 49.80 & 51.22 & 60.93 & 39.06 & 30.73 & 48.28 \\
EarlyToM~\cite{wang2026earlytom} & 2 & 47.85 & 48.69 & 53.56 & 48.60 & 50.00 & 59.59 & 37.30 & 29.31 & 46.86 \\
HoliTom~\cite{shao2026holitom} & 2 & 49.83 & 48.92 & 53.52 & 49.60 & 51.07 & 60.07 & 38.97 & 29.95 & 47.74 \\
FlashVID~\cite{fan2026flashvid} & 2 & 54.88 & 53.03 & 56.18 & 51.80 & 53.33 & 62.44 & 41.34 & 32.54 & 50.69 \\
KiToke~\cite{huang2026kitoke} & 2 & 53.88 & 54.60 & 56.92 & 55.00 & 52.37 & 61.71 & 42.85 & 32.15 & 51.19 \\
ReDiPrune~\cite{yu2026rediprune} & 2 & 51.95 & 52.51 & 55.22 & 50.60 & 54.89 & 62.70 & 44.18 & 33.18 & 50.65 \\
\rowcolor{blue!6} \textsc{MatryoVid} & 2 & \underline{60.10} & \underline{56.69} & \underline{61.66} & 55.80 & \underline{58.11} & \underline{65.15} & \underline{51.90} & \underline{35.18} & \underline{55.57} \\
\cmidrule(l){1-11}
FastV~\cite{chen2024image} & 100 & 42.55 & 46.97 & 52.51 & 40.00 & 48.67 & 58.59 & 34.80 & 30.28 & 44.30 \\
PruneVID~\cite{huang2025prunevid} & 3.2 & 56.93 & 54.75 & 58.44 & 55.80 & 53.52 & 62.67 & 43.03 & 32.86 & 52.25 \\
\cmidrule(l){1-11}
EarlyToM ($2\times\!\to\!L_{3}$)~\cite{wang2026earlytom} & 4 & 52.70 & 49.21 & 53.98 & 49.80 & 51.96 & 61.33 & 39.31 & 31.05 & 48.67 \\
HoliTom ($2\times\!\to\!L_{18}$)~\cite{shao2026holitom} & 4 & 58.05 & 51.38 & 55.86 & 51.60 & 55.48 & 63.30 & 43.86 & 32.15 & 51.46 \\
FlashVID ($3.33\times\!\to\!L_{20}$)~\cite{fan2026flashvid} & 6.6 & 60.80 & 56.69 & 60.69 & 60.00 & 57.89 & 65.44 & 45.10 & 35.12 & 55.22 \\
\rowcolor{blue!6} \textsc{MatryoVid} (+HoliTom) & 4 & 63.00 & 56.84 & 63.54 & 59.20 & 59.11 & 65.48 & \textbf{52.83} & 37.31 & 57.16 \\
\rowcolor{blue!6} \textsc{MatryoVid} (+FlashVID) & 6.6 & \textbf{64.33} & \textbf{56.99} & \textbf{65.06} & \textbf{62.80} & \textbf{61.04} & \textbf{67.30} & 52.71 & \textbf{37.96} & \textbf{58.52} \\
\bottomrule\end{tabular}}
\end{table}

\begin{table}[!htbp]
\centering\scriptsize\renewcommand{\arraystretch}{0.92}
\caption{\textbf{Per-benchmark accuracy (\%) on Qwen3-VL-8B at 1\%, 0.5\% retention.} 32 frames (native dynamic-resolution 2-frame tubes); MMBench-Video open-ended scores (0--3, Qwen3.5-27B judge) are rescaled by $\times100/3$. ``Pre'' is the fraction of visual tokens entering the LLM; In-LLM / two-stage methods prune further inside the LLM to the target ratio. Avg is the unweighted 8-benchmark mean (matches Table~\ref{tab:main} for methods shown there). Best per column in each block is \textbf{bold}; best Pre-LLM is \underline{underlined}.}
\label{tab:appx_perbench_qwen3vl_b}
\setlength{\tabcolsep}{3pt}\resizebox{\textwidth}{!}{%
\begin{tabular}{@{}lc|cccccccc|c@{}}\toprule
Method & Pre (\%) & MVBench & LongVideoBench & MLVU & EgoSchema & Video-MME & Video-MME (sub) & MMBench-Video & LVBench & Avg \\\midrule
Full (all tokens) & 100 & 68.53 & 60.21 & 67.26 & 66.80 & 65.00 & 70.19 & 61.18 & 40.99 & 62.52 \\
Blind (text only) & 0 & 38.55 & 43.68 & 45.33 & 34.80 & 43.11 & 55.33 & 26.19 & 27.18 & 39.27 \\
\midrule\multicolumn{11}{@{}l}{\textit{Retention ratio 1\%}} \\\midrule
Uniform Sampling & 1 & 49.00 & 50.79 & 54.25 & 49.60 & 50.07 & 59.59 & 38.57 & 30.15 & 47.75 \\
Random Sampling & 1 & 48.40 & 49.29 & 54.07 & 48.20 & 50.59 & 59.41 & 38.01 & 29.83 & 47.23 \\
VisionZip~\cite{yang2025visionzip} & 1 & 42.40 & 45.47 & 51.22 & 41.20 & 46.15 & 56.78 & 32.93 & 28.60 & 43.09 \\
VidCom2~\cite{liu2025video} & 1 & 46.33 & 46.30 & 52.23 & 44.00 & 48.33 & 57.81 & 34.90 & 29.57 & 44.93 \\
FastVID~\cite{shen2026fastvid} & 1 & 44.03 & 48.02 & 52.14 & 43.20 & 48.63 & 58.48 & 35.14 & 29.50 & 44.89 \\
EarlyToM~\cite{wang2026earlytom} & 1 & 43.95 & 46.37 & 51.77 & 44.00 & 47.07 & 57.07 & 32.88 & 28.47 & 43.95 \\
HoliTom~\cite{shao2026holitom} & 1 & 45.35 & 46.67 & 51.59 & 44.00 & 47.52 & 57.67 & 34.00 & 28.53 & 44.42 \\
FlashVID~\cite{fan2026flashvid} & 1 & 48.58 & 50.04 & 53.56 & 47.20 & 50.81 & 60.89 & 38.25 & 29.31 & 47.33 \\
KiToke~\cite{huang2026kitoke} & 1 & 50.90 & 51.76 & 55.59 & 51.40 & 50.63 & 60.48 & 39.15 & 31.31 & 48.90 \\
ReDiPrune~\cite{yu2026rediprune} & 1 & 46.08 & 49.74 & 53.66 & 45.40 & 52.56 & 60.67 & 40.24 & 31.70 & 47.51 \\
\rowcolor{blue!6} \textsc{MatryoVid} & 1 & \underline{58.58} & \underline{55.20} & \underline{60.28} & \underline{54.00} & \underline{55.59} & \underline{63.00} & \underline{48.68} & \underline{34.41} & \underline{53.72} \\
\cmidrule(l){1-11}
FastV~\cite{chen2024image} & 100 & 39.90 & 46.07 & 49.47 & 36.60 & 45.41 & 56.78 & 30.16 & 28.02 & 41.55 \\
PruneVID~\cite{huang2025prunevid} & 1.6 & 52.18 & 52.43 & 56.37 & 50.20 & 52.33 & 61.41 & 39.39 & 31.83 & 49.52 \\
\cmidrule(l){1-11}
EarlyToM ($2\times\!\to\!L_{3}$)~\cite{wang2026earlytom} & 2 & 45.65 & 47.20 & 51.68 & 45.20 & 46.78 & 57.56 & 33.68 & 28.02 & 44.47 \\
HoliTom ($2\times\!\to\!L_{18}$)~\cite{shao2026holitom} & 2 & 49.43 & 48.99 & 53.52 & 48.40 & 50.44 & 60.22 & 37.29 & 29.44 & 47.22 \\
FlashVID ($3.33\times\!\to\!L_{20}$)~\cite{fan2026flashvid} & 3.3 & 57.30 & 54.08 & 57.52 & 57.80 & 54.19 & 63.78 & 40.56 & 33.51 & 52.34 \\
\rowcolor{blue!6} \textsc{MatryoVid} (+HoliTom) & 2 & 60.00 & 56.10 & 61.47 & 55.40 & 57.67 & 64.41 & 48.85 & 35.31 & 54.90 \\
\rowcolor{blue!6} \textsc{MatryoVid} (+FlashVID) & 3.3 & \textbf{62.35} & \textbf{57.22} & \textbf{62.80} & \textbf{58.80} & \textbf{59.22} & \textbf{65.48} & \textbf{49.91} & \textbf{36.80} & \textbf{56.57} \\
\midrule\multicolumn{11}{@{}l}{\textit{Retention ratio 0.5\%}} \\\midrule
Uniform Sampling & 0.5 & 45.10 & 47.57 & 52.09 & 43.80 & 47.41 & 57.67 & 34.32 & 29.24 & 44.65 \\
Random Sampling & 0.5 & 45.43 & 47.49 & 52.60 & 44.40 & 47.78 & 57.22 & 34.40 & 29.37 & 44.84 \\
VisionZip~\cite{yang2025visionzip} & 0.5 & 39.70 & 44.80 & 47.95 & 38.80 & 44.41 & 55.96 & 28.19 & 28.02 & 40.98 \\
VidCom2~\cite{liu2025video} & 0.5 & 45.08 & 45.47 & 51.03 & 43.20 & 46.15 & 57.19 & 32.93 & 28.34 & 43.67 \\
FastVID~\cite{shen2026fastvid} & 0.5 & 41.38 & 45.18 & 49.61 & 40.60 & 44.78 & 56.70 & 30.58 & 28.53 & 42.17 \\
EarlyToM~\cite{wang2026earlytom} & 0.5 & 41.25 & 44.65 & 48.87 & 40.20 & 44.33 & 56.11 & 29.16 & 28.02 & 41.57 \\
HoliTom~\cite{shao2026holitom} & 0.5 & 42.75 & 45.25 & 49.47 & 40.40 & 45.11 & 56.15 & 30.31 & 28.34 & 42.22 \\
FlashVID~\cite{fan2026flashvid} & 0.5 & 44.80 & 47.49 & 52.18 & 42.80 & 47.78 & 58.04 & 34.22 & 28.60 & 44.49 \\
KiToke~\cite{huang2026kitoke} & 0.5 & 48.08 & 50.86 & 53.89 & 46.60 & 48.96 & 58.85 & 36.22 & 28.86 & 46.54 \\
ReDiPrune~\cite{yu2026rediprune} & 0.5 & 41.95 & 47.42 & 51.17 & 35.80 & 48.41 & 58.30 & 35.10 & 29.57 & 43.47 \\
\rowcolor{blue!6} \textsc{MatryoVid} & 0.5 & \underline{55.53} & \underline{52.80} & \underline{57.56} & \underline{49.20} & \underline{53.63} & \underline{62.19} & \underline{44.11} & \underline{32.02} & \underline{50.88} \\
\cmidrule(l){1-11}
FastV~\cite{chen2024image} & 100 & 38.68 & 45.25 & 46.02 & 36.00 & 43.56 & 55.93 & 27.69 & 27.31 & 40.06 \\
PruneVID~\cite{huang2025prunevid} & 0.8 & 48.63 & 50.49 & 54.07 & 45.80 & 50.07 & 60.22 & 36.27 & 30.73 & 47.04 \\
\cmidrule(l){1-11}
EarlyToM ($2\times\!\to\!L_{3}$)~\cite{wang2026earlytom} & 1 & 41.23 & 44.43 & 48.23 & 40.20 & 43.70 & 55.85 & 28.01 & 27.50 & 41.14 \\
HoliTom ($2\times\!\to\!L_{18}$)~\cite{shao2026holitom} & 1 & 45.48 & 46.60 & 51.26 & 43.00 & 47.44 & 57.85 & 32.78 & 28.15 & 44.07 \\
FlashVID ($3.33\times\!\to\!L_{20}$)~\cite{fan2026flashvid} & 1.7 & 52.48 & 52.95 & 55.49 & 51.60 & 52.52 & 62.26 & 36.85 & 31.38 & 49.44 \\
\rowcolor{blue!6} \textsc{MatryoVid} (+HoliTom) & 1 & 57.53 & 55.50 & 59.77 & 53.00 & 54.85 & 63.74 & \textbf{44.79} & 34.60 & 52.97 \\
\rowcolor{blue!6} \textsc{MatryoVid} (+FlashVID) & 1.7 & \textbf{59.03} & \textbf{56.25} & \textbf{60.78} & \textbf{54.40} & \textbf{57.33} & \textbf{64.37} & \textbf{44.79} & \textbf{36.09} & \textbf{54.13} \\
\bottomrule\end{tabular}}
\end{table}

\clearpage

\subsection{Robustness When Excluding Text-Solvable (Blind) Questions}
\label{subsec:suppl_blind_excl}

As noted in \Cref{sec:optmask}, frozen Video-LLMs can answer roughly $38\%$--$39\%$ of benchmark questions from the text prompt alone ($0$ visual tokens) through language priors or guessing. On those questions, even random token sampling can look accurate without keeping relevant visual frames, which narrows the gap between methods.
To evaluate strictly vision-dependent questions, we remove all items solved by the Blind ($0$-token) model on each backbone (using the binarized pass threshold of judge score $\ge 2$ on MMBench-Video) and recompute the 8-benchmark average (\Cref{tab:suppl_blind_excl}; Blind pass rate is $0.00\%$ by definition).
Across all $4$ backbones and $5$ budgets ($20 / 20$ settings), single-stage \matryovid ranks first among Pre-LLM selectors, and two-stage \matryovid (+FlashVID) ranks first overall. On LLaVA-OneVision-7B at $\gamma = 0.5\%$ and $1\%$, \matryovid reaches $32.82\%$ and $36.39\%$ ($77.1\%$ and $85.5\%$ of the $42.57\%$ Full score), beating FlexSelect ($24.09\%$ and $28.81\%$) by $+8.73\%\text{p}$ and $+7.58\%\text{p}$, and CaCoVID ($20.10\%$ and $25.69\%$) by $+12.72\%\text{p}$ and $+10.70\%\text{p}$.

\begin{table}[!htbp]
\centering\scriptsize
\caption{\textbf{8-benchmark average accuracy (\%) after excluding all Blind-solvable questions} (questions answered correctly with $0$ visual tokens; Blind accuracy $= 0.00\%$ across all backbones). Best overall per column is in \textbf{bold}; best Pre-LLM is \underline{underlined}. Removing text-solvable questions widens \matryovid's lead over prior methods across all four backbones.}
\label{tab:suppl_blind_excl}
\setlength{\tabcolsep}{4pt}
\resizebox{\textwidth}{!}{%
\begin{tabular}{@{}ll|cccccc|cccccc@{}}
\toprule
\multirow{2}{*}{Stage} & \multirow{2}{*}{Method} & \multicolumn{6}{c|}{\textbf{LLaVA-OneVision-7B} (Full $= 42.57\%$, Blind $= 0.00\%$)} & \multicolumn{6}{c}{\textbf{LLaVA-Video-7B} (Full $= 43.44\%$, Blind $= 0.00\%$)} \\
\cmidrule(lr){3-8}\cmidrule(lr){9-14}
 & & $0.5\%$ & $1\%$ & $2\%$ & $5\%$ & $10\%$ & Avg $\uparrow$ & $0.5\%$ & $1\%$ & $2\%$ & $5\%$ & $10\%$ & Avg $\uparrow$ \\
\midrule
\multirow{7}{*}{Pre-LLM}
 & HoliTom~\cite{shao2026holitom}       & 12.60 & 18.66 & 25.09 & 34.67 & 40.03 & 26.21 &  9.11 & 13.46 & 18.89 & 28.95 & 34.89 & 21.06 \\
 & FlashVID~\cite{fan2026flashvid}      & 12.00 & 12.14 & 23.59 & 34.42 & 39.24 & 24.28 &  8.82 & 10.54 & 19.48 & 30.45 & 34.91 & 20.84 \\
 & KiToke~\cite{huang2026kitoke}        & 18.23 & 25.08 & 30.01 & 35.08 & 37.99 & 29.27 & 18.16 & 23.53 & 28.23 & 33.72 & 36.84 & 28.10 \\
 & ReDiPrune~\cite{yu2026rediprune}     & 16.37 & 21.45 & 27.35 & 34.81 & 38.26 & 27.65 & 12.90 & 17.80 & 24.02 & 30.67 & 34.15 & 23.91 \\
 & CaCoVID~\cite{ma2026contribution}    & 20.10 & 25.69 & 30.61 & 35.68 & 39.05 & 30.23 & 20.30 & 24.69 & 29.27 & 34.60 & 37.82 & 29.34 \\
 & FlexSelect~\cite{zhang2025flexselect} & 24.09 & 28.81 & 33.12 & 38.20 & 41.24 & 33.09 & 22.84 & 26.72 & 30.84 & 35.39 & 38.57 & 30.87 \\
 & \cellcolor{blue!6}\textbf{\matryovid} & \cellcolor{blue!6}\underline{32.82} & \cellcolor{blue!6}\underline{36.39} & \cellcolor{blue!6}\underline{38.31} & \cellcolor{blue!6}\underline{40.93} & \cellcolor{blue!6}\underline{42.26} & \cellcolor{blue!6}\underline{38.14} & \cellcolor{blue!6}\underline{28.47} & \cellcolor{blue!6}\underline{32.49} & \cellcolor{blue!6}\underline{35.55} & \cellcolor{blue!6}\underline{39.17} & \cellcolor{blue!6}\underline{40.88} & \cellcolor{blue!6}\underline{35.31} \\
\cmidrule(l){1-14}
\multirow{4}{*}{Pre + In-LLM}
 & HoliTom~\cite{shao2026holitom}       & 18.41 & 25.15 & 32.98 & 39.92 & 42.04 & 31.70 & 13.21 & 18.67 & 25.78 & 34.69 & 38.27 & 26.12 \\
 & FlashVID~\cite{fan2026flashvid}      & 20.98 & 30.67 & 36.79 & 41.13 & 42.33 & 34.38 & 17.37 & 26.84 & 32.88 & 37.74 & 40.84 & 31.13 \\
 & \cellcolor{blue!6}\textbf{\matryovid (+HoliTom)}  & \cellcolor{blue!6}35.42 & \cellcolor{blue!6}37.82 & \cellcolor{blue!6}39.95 & \cellcolor{blue!6}41.83 & \cellcolor{blue!6}\textbf{42.93} & \cellcolor{blue!6}39.59 & \cellcolor{blue!6}32.21 & \cellcolor{blue!6}35.82 & \cellcolor{blue!6}38.42 & \cellcolor{blue!6}41.46 & \cellcolor{blue!6}42.49 & \cellcolor{blue!6}38.08 \\
 & \cellcolor{blue!6}\textbf{\matryovid (+FlashVID)} & \cellcolor{blue!6}\textbf{37.10} & \cellcolor{blue!6}\textbf{39.52} & \cellcolor{blue!6}\textbf{41.21} & \cellcolor{blue!6}\textbf{42.41} & \cellcolor{blue!6}42.89 & \cellcolor{blue!6}\textbf{40.63} & \cellcolor{blue!6}\textbf{34.66} & \cellcolor{blue!6}\textbf{37.85} & \cellcolor{blue!6}\textbf{40.17} & \cellcolor{blue!6}\textbf{42.13} & \cellcolor{blue!6}\textbf{43.09} & \cellcolor{blue!6}\textbf{39.58} \\
\midrule\midrule
\multirow{2}{*}{Stage} & \multirow{2}{*}{Method} & \multicolumn{6}{c|}{\textbf{Qwen2.5-VL-7B} (Full $= 46.17\%$, Blind $= 0.00\%$)} & \multicolumn{6}{c}{\textbf{Qwen3-VL-8B} (Full $= 48.81\%$, Blind $= 0.00\%$)} \\
\cmidrule(lr){3-8}\cmidrule(lr){9-14}
 & & $0.5\%$ & $1\%$ & $2\%$ & $5\%$ & $10\%$ & Avg $\uparrow$ & $0.5\%$ & $1\%$ & $2\%$ & $5\%$ & $10\%$ & Avg $\uparrow$ \\
\midrule
\multirow{7}{*}{Pre-LLM}
 & HoliTom~\cite{shao2026holitom}       & 22.14 & 26.87 & 30.97 & 36.41 & 39.99 & 31.28 &  9.11 & 15.33 & 22.75 & 33.10 & 40.41 & 24.14 \\
 & FlashVID~\cite{fan2026flashvid}      & 24.95 & 28.97 & 31.93 & 35.47 & 38.87 & 32.04 & 15.39 & 21.64 & 28.29 & 35.34 & 39.61 & 28.05 \\
 & KiToke~\cite{huang2026kitoke}        & 25.24 & 28.91 & 31.86 & 34.90 & 36.69 & 31.52 & 20.80 & 25.83 & 30.29 & 36.74 & 40.29 & 30.79 \\
 & ReDiPrune~\cite{yu2026rediprune}     & 18.13 & 25.37 & 30.25 & 35.01 & 38.24 & 29.40 & 13.47 & 21.90 & 28.27 & 34.86 & 39.49 & 27.60 \\
 & CaCoVID~\cite{ma2026contribution}    & 23.41 & 27.62 & 31.65 & 35.99 & 39.07 & 31.55 & --    & --    & --    & --    & --    & --    \\
 & FlexSelect~\cite{zhang2025flexselect} & 29.62 & 33.05 & 35.75 & 39.61 & 41.89 & 35.98 & --    & --    & --    & --    & --    & --    \\
 & \cellcolor{blue!6}\textbf{\matryovid} & \cellcolor{blue!6}\underline{31.64} & \cellcolor{blue!6}\underline{35.18} & \cellcolor{blue!6}\underline{36.94} & \cellcolor{blue!6}\underline{40.33} & \cellcolor{blue!6}\underline{42.50} & \cellcolor{blue!6}\underline{37.32} & \cellcolor{blue!6}\underline{29.50} & \cellcolor{blue!6}\underline{34.39} & \cellcolor{blue!6}\underline{37.42} & \cellcolor{blue!6}\underline{41.98} & \cellcolor{blue!6}\underline{44.54} & \cellcolor{blue!6}\underline{37.57} \\
\cmidrule(l){1-14}
\multirow{4}{*}{Pre + In-LLM}
 & HoliTom~\cite{shao2026holitom}       & 26.68 & 30.70 & 34.74 & 39.90 & 43.03 & 35.01 & 14.54 & 21.64 & 29.85 & 39.80 & 44.12 & 29.99 \\
 & FlashVID~\cite{fan2026flashvid}      & 31.19 & 33.97 & 37.20 & 40.37 & 43.19 & 37.18 & 26.16 & 31.38 & 36.22 & 41.72 & 45.10 & 36.12 \\
 & \cellcolor{blue!6}\textbf{\matryovid (+HoliTom)}  & \cellcolor{blue!6}34.19 & \cellcolor{blue!6}36.94 & \cellcolor{blue!6}39.68 & \cellcolor{blue!6}42.60 & \cellcolor{blue!6}44.46 & \cellcolor{blue!6}39.57 & \cellcolor{blue!6}32.91 & \cellcolor{blue!6}36.75 & \cellcolor{blue!6}40.45 & \cellcolor{blue!6}43.98 & \cellcolor{blue!6}46.52 & \cellcolor{blue!6}40.12 \\
 & \cellcolor{blue!6}\textbf{\matryovid (+FlashVID)} & \cellcolor{blue!6}\textbf{36.42} & \cellcolor{blue!6}\textbf{38.84} & \cellcolor{blue!6}\textbf{41.40} & \cellcolor{blue!6}\textbf{43.73} & \cellcolor{blue!6}\textbf{45.13} & \cellcolor{blue!6}\textbf{41.10} & \cellcolor{blue!6}\textbf{35.76} & \cellcolor{blue!6}\textbf{39.54} & \cellcolor{blue!6}\textbf{42.54} & \cellcolor{blue!6}\textbf{45.79} & \cellcolor{blue!6}\textbf{47.34} & \cellcolor{blue!6}\textbf{42.19} \\
\bottomrule
\end{tabular}}
\end{table}
\clearpage

\subsection{Frame-Count Scaling (\texorpdfstring{$64$ and $128$}{64 and 128} Frames), Additional Budgets, and Generalization}
\label{subsec:suppl_scaling_and_ext}

\paragraph{Scaling Input Frames ($32 \to 64 \to 128$ Frames).}
Although \tokgate is trained only on $32$-frame sequences ($N = 6{,}272$), its 3D temporal positional embeddings linearly interpolate to longer frame counts $T \in \{64, 128\}$ ($12{,}544$ and $25{,}088$ visual tokens on LLaVA; up to $9{,}216$ and $18{,}432$ dynamic-resolution 2-frame tubes on Qwen under per-frame pixel caps) without any retraining. \Cref{tab:suppl_frame_scaling} reports zero-shot frame-scaling accuracy across MVBench, LongVideoBench, MLVU, EgoSchema, and Video-MME across all four Video-LLMs.
At $64$ frames, \matryovid achieves the highest Pre-LLM average on LLaVA-OV-7B ($58.48\%$, surpassing even two-stage FlashVID at $57.37\%$), Qwen2.5-VL-7B ($57.87\%$, $+2.15\%\text{p}$ over the best Pre-LLM baseline), and Qwen3-VL-8B ($60.43\%$, $+2.89\%\text{p}$ over the best Pre-LLM baseline), while outperforming all baselines at $\gamma \in \{0.5\%, 1\%, 2\%\}$ and matching FlexSelect on LLaVA-Video-7B ($56.58\%$ vs.\ $56.72\%$, surpassing two-stage FlashVID at $56.35\%$).
Scaling further to $128$ frames ($25{,}088$ tokens) consistently improves \matryovid across all four backbones: $58.99\%$ on LLaVA-OV-7B (exceeding every Pre-LLM and two-stage baseline), $57.30\%$ on LLaVA-Video-7B, $60.40\%$ on Qwen2.5-VL-7B ($+2.43\%\text{p}$ over the best Pre-LLM baseline and surpassing two-stage HoliTom), and $62.27\%$ on Qwen3-VL-8B ($+2.02\%\text{p}$ over the best Pre-LLM baseline and $+2.22\%\text{p}$ over two-stage HoliTom).
When combined with In-LLM pruning, two-stage \matryovid (+FlashVID) ranks first overall across all four backbones at both $64$ and $128$ frames ($60.13\%$ / $59.85\%$ on LLaVA-OV-7B, $60.36\%$ / $60.81\%$ on LLaVA-Video-7B, $60.87\%$ / $63.29\%$ on Qwen2.5-VL-7B, and $63.35\%$ / $65.42\%$ on Qwen3-VL-8B), outperforming two-stage FlashVID by $+1.44\%\text{p}$ to $+4.01\%\text{p}$ on average.

\begin{table}[!htbp]
\centering\scriptsize
\caption{\textbf{Zero-shot frame-count scaling to $64$ and $128$ frames} ($N = 12{,}544$ and $25{,}088$ tokens on LLaVA; native dynamic-resolution 2-frame tubes on Qwen) across all four Video-LLMs without retraining \tokgate (average accuracy \% across MVBench, LongVideoBench, MLVU, EgoSchema, and Video-MME). Best overall per column is in \textbf{bold}; best Pre-LLM is \underline{underlined}.}
\label{tab:suppl_frame_scaling}
\setlength{\tabcolsep}{4pt}
\resizebox{\textwidth}{!}{%
\begin{tabular}{@{}ll|cccccc|cccccc@{}}
\toprule
\multirow{2}{*}{Stage} & \multirow{2}{*}{Method} & \multicolumn{6}{c|}{\textbf{LLaVA-OneVision-7B ($64$ Frames, Full $= 60.48\%$)}} & \multicolumn{6}{c}{\textbf{LLaVA-OneVision-7B ($128$ Frames, Full $= 60.72\%$)}} \\
\cmidrule(lr){3-8}\cmidrule(lr){9-14}
 & & $0.5\%$ & $1\%$ & $2\%$ & $5\%$ & $10\%$ & Avg $\uparrow$ & $0.5\%$ & $1\%$ & $2\%$ & $5\%$ & $10\%$ & Avg $\uparrow$ \\
\midrule
\multirow{7}{*}{Pre-LLM}
 & HoliTom~\cite{shao2026holitom}       & 46.88 & 50.28 & 53.44 & 57.40 & 59.66 & 53.53 & 48.60 & 51.59 & 54.60 & 58.53 & 60.24 & 54.71 \\
 & FlashVID~\cite{fan2026flashvid}      & 46.14 & 45.57 & 51.97 & 57.74 & 59.07 & 52.10 & 47.30 & 46.87 & 53.74 & 58.89 & 60.51 & 53.46 \\
 & KiToke~\cite{huang2026kitoke}        & 51.07 & 53.80 & 56.27 & 57.98 & 59.01 & 55.63 & 53.00 & 55.60 & 56.41 & 58.47 & 59.13 & 56.52 \\
 & ReDiPrune~\cite{yu2026rediprune}     & 47.88 & 50.65 & 53.61 & 57.03 & 58.41 & 53.52 & 49.50 & 51.37 & 55.06 & 58.62 & 60.09 & 54.93 \\
 & CaCoVID~\cite{ma2026contribution}    & 51.18 & 54.00 & 56.91 & 58.14 & 59.66 & 55.98 & 53.56 & 56.07 & 57.56 & 59.53 & 60.73 & 57.49 \\
 & FlexSelect~\cite{zhang2025flexselect} & 53.62 & 55.67 & 57.04 & 58.24 & 59.74 & 56.86 & 55.54 & 57.13 & 58.14 & 59.81 & \underline{61.46} & 58.42 \\
 & \cellcolor{blue!6}\textbf{\matryovid (Ours)} & \cellcolor{blue!6}\underline{56.09} & \cellcolor{blue!6}\underline{57.34} & \cellcolor{blue!6}\underline{58.78} & \cellcolor{blue!6}\underline{59.98} & \cellcolor{blue!6}\underline{60.21} & \cellcolor{blue!6}\underline{58.48} & \cellcolor{blue!6}\underline{56.71} & \cellcolor{blue!6}\underline{58.32} & \cellcolor{blue!6}\underline{59.05} & \cellcolor{blue!6}\underline{60.11} & \cellcolor{blue!6}60.74 & \cellcolor{blue!6}\underline{58.99} \\
\cmidrule(l){1-14}
\multirow{4}{*}{Pre + In-LLM}
 & HoliTom~\cite{shao2026holitom}       & 50.14 & 53.59 & 56.60 & 59.68 & 60.31 & 56.06 & 51.36 & 54.62 & 57.76 & 60.08 & 61.38 & 57.04 \\
 & FlashVID~\cite{fan2026flashvid}      & 51.12 & 55.23 & 58.80 & 60.45 & \textbf{61.28} & 57.37 & 52.12 & 56.86 & 59.40 & \textbf{61.89} & \textbf{61.79} & 58.41 \\
 & \cellcolor{blue!6}\textbf{\matryovid (+HoliTom)}  & \cellcolor{blue!6}57.63 & \cellcolor{blue!6}59.07 & \cellcolor{blue!6}59.80 & \cellcolor{blue!6}60.79 & \cellcolor{blue!6}61.14 & \cellcolor{blue!6}59.69 & \cellcolor{blue!6}58.43 & \cellcolor{blue!6}\textbf{59.44} & \cellcolor{blue!6}59.27 & \cellcolor{blue!6}60.24 & \cellcolor{blue!6}60.35 & \cellcolor{blue!6}59.55 \\
 & \cellcolor{blue!6}\textbf{\matryovid (+FlashVID)} & \cellcolor{blue!6}\textbf{58.89} & \cellcolor{blue!6}\textbf{59.70} & \cellcolor{blue!6}\textbf{60.12} & \cellcolor{blue!6}\textbf{60.94} & \cellcolor{blue!6}61.00 & \cellcolor{blue!6}\textbf{60.13} & \cellcolor{blue!6}\textbf{58.92} & \cellcolor{blue!6}59.43 & \cellcolor{blue!6}\textbf{59.93} & \cellcolor{blue!6}60.55 & \cellcolor{blue!6}60.42 & \cellcolor{blue!6}\textbf{59.85} \\
\midrule\midrule
\multirow{2}{*}{Stage} & \multirow{2}{*}{Method} & \multicolumn{6}{c|}{\textbf{LLaVA-Video-7B ($64$ Frames, Full $= 62.89\%$)}} & \multicolumn{6}{c}{\textbf{LLaVA-Video-7B ($128$ Frames, Full $= 62.36\%$)}} \\
\cmidrule(lr){3-8}\cmidrule(lr){9-14}
 & & $0.5\%$ & $1\%$ & $2\%$ & $5\%$ & $10\%$ & Avg $\uparrow$ & $0.5\%$ & $1\%$ & $2\%$ & $5\%$ & $10\%$ & Avg $\uparrow$ \\
\midrule
\multirow{7}{*}{Pre-LLM}
 & HoliTom~\cite{shao2026holitom}       & 43.98 & 46.44 & 49.64 & 54.77 & 58.68 & 50.70 & 45.01 & 47.84 & 51.33 & 57.03 & 60.54 & 52.35 \\
 & FlashVID~\cite{fan2026flashvid}      & 43.71 & 43.85 & 49.74 & 55.31 & 58.66 & 50.25 & 44.71 & 45.07 & 51.50 & 57.24 & 60.71 & 51.85 \\
 & KiToke~\cite{huang2026kitoke}        & 49.37 & 52.18 & 55.25 & 57.71 & 59.35 & 54.77 & 51.77 & 54.37 & 56.50 & 58.68 & 60.09 & 56.28 \\
 & ReDiPrune~\cite{yu2026rediprune}     & 45.53 & 47.99 & 51.87 & 55.29 & 57.56 & 51.65 & 46.62 & 49.41 & 53.16 & 57.13 & 59.98 & 53.26 \\
 & CaCoVID~\cite{ma2026contribution}    & 50.20 & 52.43 & 54.51 & 57.14 & 59.63 & 54.78 & 51.44 & 54.41 & 56.84 & 59.39 & 62.09 & 56.83 \\
 & FlexSelect~\cite{zhang2025flexselect} & 51.78 & 54.30 & 56.22 & \underline{59.86} & \underline{61.43} & \underline{56.72} & \underline{54.52} & \underline{56.38} & \underline{58.32} & \underline{61.42} & \underline{62.45} & \underline{58.62} \\
 & \cellcolor{blue!6}\textbf{\matryovid (Ours)} & \cellcolor{blue!6}\underline{52.73} & \cellcolor{blue!6}\underline{55.10} & \cellcolor{blue!6}\underline{56.59} & \cellcolor{blue!6}58.48 & \cellcolor{blue!6}60.00 & \cellcolor{blue!6}56.58 & \cellcolor{blue!6}53.65 & \cellcolor{blue!6}55.76 & \cellcolor{blue!6}57.35 & \cellcolor{blue!6}59.20 & \cellcolor{blue!6}60.52 & \cellcolor{blue!6}57.30 \\
\cmidrule(l){1-14}
\multirow{4}{*}{Pre + In-LLM}
 & HoliTom~\cite{shao2026holitom}       & 46.58 & 49.66 & 53.27 & 58.60 & 61.35 & 53.89 & 47.95 & 51.24 & 55.42 & 60.37 & 62.40 & 55.48 \\
 & FlashVID~\cite{fan2026flashvid}      & 48.51 & 53.30 & 57.05 & 60.69 & 62.22 & 56.35 & 50.31 & 54.47 & 58.98 & \textbf{62.04} & \textbf{62.90} & 57.74 \\
 & \cellcolor{blue!6}\textbf{\matryovid (+HoliTom)}  & \cellcolor{blue!6}56.52 & \cellcolor{blue!6}57.56 & \cellcolor{blue!6}59.61 & \cellcolor{blue!6}61.35 & \cellcolor{blue!6}62.30 & \cellcolor{blue!6}59.47 & \cellcolor{blue!6}56.80 & \cellcolor{blue!6}58.73 & \cellcolor{blue!6}60.68 & \cellcolor{blue!6}61.54 & \cellcolor{blue!6}62.21 & \cellcolor{blue!6}59.99 \\
 & \cellcolor{blue!6}\textbf{\matryovid (+FlashVID)} & \cellcolor{blue!6}\textbf{57.09} & \cellcolor{blue!6}\textbf{59.18} & \cellcolor{blue!6}\textbf{60.85} & \cellcolor{blue!6}\textbf{62.09} & \cellcolor{blue!6}\textbf{62.58} & \cellcolor{blue!6}\textbf{60.36} & \cellcolor{blue!6}\textbf{58.36} & \cellcolor{blue!6}\textbf{60.00} & \cellcolor{blue!6}\textbf{61.65} & \cellcolor{blue!6}61.99 & \cellcolor{blue!6}62.07 & \cellcolor{blue!6}\textbf{60.81} \\
\midrule\midrule
\multirow{2}{*}{Stage} & \multirow{2}{*}{Method} & \multicolumn{6}{c|}{\textbf{Qwen2.5-VL-7B ($64$ Frames, Full $= 63.71\%$)}} & \multicolumn{6}{c}{\textbf{Qwen2.5-VL-7B ($128$ Frames, Full $= 64.06\%$)}} \\
\cmidrule(lr){3-8}\cmidrule(lr){9-14}
 & & $0.5\%$ & $1\%$ & $2\%$ & $5\%$ & $10\%$ & Avg $\uparrow$ & $0.5\%$ & $1\%$ & $2\%$ & $5\%$ & $10\%$ & Avg $\uparrow$ \\
\midrule
\multirow{5}{*}{Pre-LLM}
 & HoliTom~\cite{shao2026holitom}       & 48.89 & 52.22 & 55.28 & 58.54 & 61.08 & 55.20 & 51.70 & 55.09 & 57.46 & 61.07 & 63.23 & 57.71 \\
 & FlashVID~\cite{fan2026flashvid}      & 50.99 & 53.26 & 55.45 & 58.69 & 60.22 & 55.72 & 52.59 & 55.20 & 58.08 & 61.14 & 62.83 & 57.97 \\
 & KiToke~\cite{huang2026kitoke}        & 51.11 & 53.58 & 55.21 & 57.92 & 59.28 & 55.42 & 53.38 & 55.49 & 57.23 & 60.04 & 61.47 & 57.52 \\
 & ReDiPrune~\cite{yu2026rediprune}     & 46.34 & 51.09 & 54.70 & 57.75 & 59.85 & 53.95 & 47.94 & 53.66 & 57.26 & 60.74 & 63.22 & 56.57 \\
 & \cellcolor{blue!6}\textbf{\matryovid (Ours)} & \cellcolor{blue!6}\underline{53.66} & \cellcolor{blue!6}\underline{56.05} & \cellcolor{blue!6}\underline{57.75} & \cellcolor{blue!6}\underline{60.18} & \cellcolor{blue!6}\underline{61.72} & \cellcolor{blue!6}\underline{57.87} & \cellcolor{blue!6}\underline{56.63} & \cellcolor{blue!6}\underline{58.70} & \cellcolor{blue!6}\underline{60.51} & \cellcolor{blue!6}\underline{62.28} & \cellcolor{blue!6}\underline{63.88} & \cellcolor{blue!6}\underline{60.40} \\
\cmidrule(l){1-14}
\multirow{4}{*}{Pre + In-LLM}
 & HoliTom~\cite{shao2026holitom}       & 52.28 & 55.03 & 57.51 & 61.08 & 62.47 & 57.67 & 54.93 & 57.37 & 60.42 & 63.12 & 64.91 & 60.15 \\
 & FlashVID~\cite{fan2026flashvid}      & 54.42 & 56.97 & 59.44 & 61.60 & 63.10 & 59.11 & 57.08 & 59.65 & 62.03 & 63.79 & 64.91 & 61.49 \\
 & \cellcolor{blue!6}\textbf{\matryovid (+HoliTom)}  & \cellcolor{blue!6}56.33 & \cellcolor{blue!6}57.95 & \cellcolor{blue!6}59.96 & \cellcolor{blue!6}61.72 & \cellcolor{blue!6}62.90 & \cellcolor{blue!6}59.77 & \cellcolor{blue!6}58.35 & \cellcolor{blue!6}60.75 & \cellcolor{blue!6}61.94 & \cellcolor{blue!6}64.23 & \cellcolor{blue!6}65.07 & \cellcolor{blue!6}62.07 \\
 & \cellcolor{blue!6}\textbf{\matryovid (+FlashVID)} & \cellcolor{blue!6}\textbf{57.78} & \cellcolor{blue!6}\textbf{59.31} & \cellcolor{blue!6}\textbf{61.02} & \cellcolor{blue!6}\textbf{62.72} & \cellcolor{blue!6}\textbf{63.52} & \cellcolor{blue!6}\textbf{60.87} & \cellcolor{blue!6}\textbf{60.57} & \cellcolor{blue!6}\textbf{62.05} & \cellcolor{blue!6}\textbf{63.44} & \cellcolor{blue!6}\textbf{64.78} & \cellcolor{blue!6}\textbf{65.62} & \cellcolor{blue!6}\textbf{63.29} \\
\midrule\midrule
\multirow{2}{*}{Stage} & \multirow{2}{*}{Method} & \multicolumn{6}{c|}{\textbf{Qwen3-VL-8B ($64$ Frames, Full $= 67.83\%$)}} & \multicolumn{6}{c}{\textbf{Qwen3-VL-8B ($128$ Frames, Full $= 69.91\%$)}} \\
\cmidrule(lr){3-8}\cmidrule(lr){9-14}
 & & $0.5\%$ & $1\%$ & $2\%$ & $5\%$ & $10\%$ & Avg $\uparrow$ & $0.5\%$ & $1\%$ & $2\%$ & $5\%$ & $10\%$ & Avg $\uparrow$ \\
\midrule
\multirow{5}{*}{Pre-LLM}
 & HoliTom~\cite{shao2026holitom}       & 45.90 & 49.27 & 52.92 & 59.05 & 63.02 & 54.03 & 47.65 & 51.63 & 55.52 & 61.64 & 65.96 & 56.48 \\
 & FlashVID~\cite{fan2026flashvid}      & 48.63 & 52.06 & 56.00 & 60.57 & 63.28 & 56.11 & 50.44 & 54.00 & 58.01 & 63.15 & 65.85 & 58.29 \\
 & KiToke~\cite{huang2026kitoke}        & 51.39 & 54.35 & 57.15 & 61.30 & 63.54 & 57.54 & 54.73 & 57.05 & 59.79 & 63.88 & 65.80 & 60.25 \\
 & ReDiPrune~\cite{yu2026rediprune}     & 45.94 & 51.56 & 55.30 & 59.52 & 62.37 & 54.94 & 46.64 & 52.84 & 58.31 & 62.48 & 64.82 & 57.02 \\
 & \cellcolor{blue!6}\textbf{\matryovid (Ours)} & \cellcolor{blue!6}\underline{55.72} & \cellcolor{blue!6}\underline{58.62} & \cellcolor{blue!6}\underline{60.44} & \cellcolor{blue!6}\underline{62.67} & \cellcolor{blue!6}\underline{64.71} & \cellcolor{blue!6}\underline{60.43} & \cellcolor{blue!6}\underline{57.81} & \cellcolor{blue!6}\underline{60.35} & \cellcolor{blue!6}\underline{62.10} & \cellcolor{blue!6}\underline{64.73} & \cellcolor{blue!6}\underline{66.36} & \cellcolor{blue!6}\underline{62.27} \\
\cmidrule(l){1-14}
\multirow{4}{*}{Pre + In-LLM}
 & HoliTom~\cite{shao2026holitom}       & 48.91 & 52.86 & 56.83 & 62.63 & 65.42 & 57.33 & 51.40 & 55.63 & 59.98 & 65.41 & 67.84 & 60.05 \\
 & FlashVID~\cite{fan2026flashvid}      & 54.69 & 58.51 & 61.55 & 64.92 & 66.66 & 61.27 & 56.80 & 61.04 & 64.42 & 66.79 & 68.65 & 63.54 \\
 & \cellcolor{blue!6}\textbf{\matryovid (+HoliTom)}  & \cellcolor{blue!6}57.58 & \cellcolor{blue!6}59.82 & \cellcolor{blue!6}61.63 & \cellcolor{blue!6}64.09 & \cellcolor{blue!6}66.14 & \cellcolor{blue!6}61.85 & \cellcolor{blue!6}60.36 & \cellcolor{blue!6}61.91 & \cellcolor{blue!6}63.87 & \cellcolor{blue!6}66.38 & \cellcolor{blue!6}67.86 & \cellcolor{blue!6}64.08 \\
 & \cellcolor{blue!6}\textbf{\matryovid (+FlashVID)} & \cellcolor{blue!6}\textbf{59.46} & \cellcolor{blue!6}\textbf{61.48} & \cellcolor{blue!6}\textbf{63.25} & \cellcolor{blue!6}\textbf{65.54} & \cellcolor{blue!6}\textbf{67.03} & \cellcolor{blue!6}\textbf{63.35} & \cellcolor{blue!6}\textbf{61.61} & \cellcolor{blue!6}\textbf{63.58} & \cellcolor{blue!6}\textbf{65.28} & \cellcolor{blue!6}\textbf{67.76} & \cellcolor{blue!6}\textbf{68.87} & \cellcolor{blue!6}\textbf{65.42} \\
\bottomrule
\end{tabular}}
\end{table}

\paragraph{Additional Token Retention Budgets ($\gamma \in \{15\%, 25\%\}$).}
In addition to $\gamma \in \{0.5\%,\allowbreak 1\%,\allowbreak 2\%,\allowbreak 5\%,\allowbreak 10\%\}$, \matryovid supports any continuous budget from a single ranking. On the dynamic-budget ladder on LLaVA-OneVision-7B (8-benchmark average, Full $= 56.77\%$), fixed retention at $15\%$ and $25\%$ reaches $56.75\%$ and $56.80\%$ ($100.1\%$ of Full accuracy), demonstrating that mild pruning already matches the unpruned model while our dynamic per-query budget head surpasses every static operating point (\Cref{fig:dynamic_budget}).

\begin{figure}[!htbp]
\centering
\includegraphics[width=\textwidth]{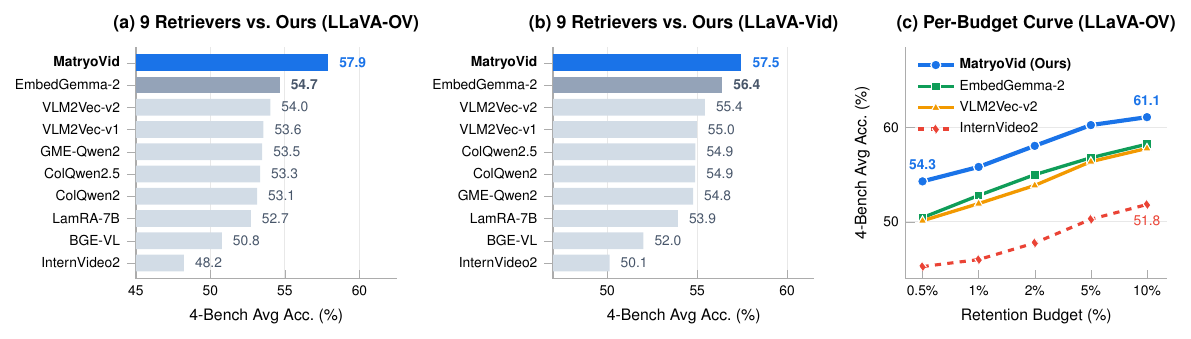}
\vspace{-4pt}
\caption{\textbf{Comparison against nine multimodal retrievers} across four benchmarks (MVBench, LongVideoBench, MLVU, Video-MME w/o sub.; \Cref{tab:suppl_ret8}). \textbf{(a,b)} 5-budget average accuracy on LLaVA-OneVision-7B and LLaVA-Video-7B: \matryovid ($47.4$\,M) outperforms every external retriever including EmbeddingGemma-2 and VLM2Vec-v2. \textbf{(c)} Per-budget accuracy curve on LLaVA-OneVision-7B from $0.5\%$ to $10\%$.}
\label{fig:sup_d3_retrievers}
\end{figure}

\paragraph{Comparison Against Off-the-Shelf Multimodal Retrievers.}
A natural alternative to training a lightweight token selector is to score visual tokens or frames using an off-the-shelf multimodal embedding model (e.g., late-interaction or contrastive VLMs). \Cref{tab:suppl_ret8} and \Cref{fig:sup_d3_retrievers} compare \matryovid against nine strong multimodal retrievers (EmbeddingGemma-2, VLM2Vec-v2, VLM2Vec-v1, GME-Qwen2-VL, ColQwen2.5, ColQwen2, LamRA-7B, BGE-VL, and InternVideo2-CLIP) across four benchmarks (MVBench, LongVideoBench, MLVU, and Video-MME w/o sub.) on both LLaVA-OneVision-7B and LLaVA-Video-7B. On 5-budget average, \matryovid outperforms all nine retrievers by $+3.25\%\text{p}$ to $+9.67\%\text{p}$ on LLaVA-OneVision-7B ($57.90\%$ vs.\ best retriever EmbeddingGemma-2 at $54.65\%$ and VLM2Vec-v2 at $54.02\%$, leading at every budget from $0.5\%$ to $10\%$) and by $+1.07\%\text{p}$ to $+7.33\%\text{p}$ on LLaVA-Video-7B ($57.46\%$ vs.\ $56.39\%$ and $55.43\%$, leading across $0.5\%$--$5\%$ with $+2.49\%\text{p}$ and $+2.34\%\text{p}$ gains at $0.5\%$ and $1\%$), even though external retrievers rely on heavy multi-billion-parameter retrieval encoders whereas \tokgate uses only $47.4$\,M parameters. Adding local token merging still leaves every retriever well below \matryovid, confirming that generic vision--text retrieval similarity is no substitute for causal \qevidence supervision.

\begin{table}[!htbp]
\centering\scriptsize
\caption{\textbf{Comparison against nine multimodal retrievers} across four benchmarks (MVBench, LongVideoBench, MLVU, Video-MME w/o sub.; 4-benchmark mean accuracy \%). For each retriever, we report its best similarity scoring (MaxSim or cosine) under Top-$K$ selection. \matryovid achieves the highest 5-budget average on both backbones, leading at every budget on LLaVA-OV-7B and across $0.5\%$--$5\%$ on LLaVA-Video-7B.}
\label{tab:suppl_ret8}
\setlength{\tabcolsep}{4.5pt}
\resizebox{\textwidth}{!}{%
\begin{tabular}{@{}l|cccccc|cccccc@{}}
\toprule
\multirow{2}{*}{Token Selector / Retriever} & \multicolumn{6}{c|}{\textbf{LLaVA-OneVision-7B} (4-Bench Avg \%)} & \multicolumn{6}{c}{\textbf{LLaVA-Video-7B} (4-Bench Avg \%)} \\
\cmidrule(lr){2-7}\cmidrule(lr){8-13}
 & $0.5\%$ & $1\%$ & $2\%$ & $5\%$ & $10\%$ & Avg $\uparrow$ & $0.5\%$ & $1\%$ & $2\%$ & $5\%$ & $10\%$ & Avg $\uparrow$ \\
\midrule
InternVideo2-CLIP (MaxSim) & 45.27 & 46.01 & 47.77 & 50.28 & 51.84 & 48.23 & 46.81 & 48.01 & 49.69 & 52.07 & 54.06 & 50.13 \\
BGE-VL (MaxSim)            & 47.15 & 48.87 & 50.58 & 52.89 & 54.38 & 50.77 & 48.04 & 49.88 & 51.62 & 54.48 & 56.03 & 52.01 \\
LamRA-7B (MaxSim)          & 48.60 & 50.12 & 52.94 & 55.27 & 56.61 & 52.71 & 49.34 & 51.70 & 54.10 & 56.52 & 57.98 & 53.93 \\
ColQwen2 (MaxSim)          & 49.00 & 50.85 & 52.93 & 55.61 & 57.27 & 53.13 & 50.23 & 52.90 & 54.59 & 57.72 & 59.03 & 54.89 \\
ColQwen2.5 (Cosine)        & 49.20 & 51.34 & 53.48 & 55.60 & 57.02 & 53.33 & 49.99 & 52.94 & 55.21 & 57.42 & 58.93 & 54.90 \\
GME-Qwen2-VL (MaxSim)      & 48.94 & 51.45 & 53.58 & 56.18 & 57.27 & 53.48 & 50.41 & 52.42 & 54.74 & 57.45 & 58.83 & 54.77 \\
VLM2Vec-v1 (MaxSim)        & 49.52 & 51.62 & 53.42 & 55.69 & 57.57 & 53.56 & 50.73 & 52.60 & 54.94 & 57.69 & 58.94 & 54.98 \\
VLM2Vec-v2 (MaxSim)        & 50.12 & 51.94 & 53.86 & 56.38 & 57.78 & 54.02 & 51.25 & 53.42 & 55.52 & 57.71 & 59.23 & 55.43 \\
EmbeddingGemma-2           & 50.45 & 52.80 & 55.00 & 56.79 & 58.23 & 54.65 & 51.99 & 54.19 & 56.44 & 58.89 & \textbf{60.47} & 56.39 \\
\midrule
\rowcolor{blue!6}\textbf{\matryovid (Ours, $47.4$\,M)} & \textbf{54.29} & \textbf{55.82} & \textbf{58.05} & \textbf{60.25} & \textbf{61.09} & \textbf{57.90} & \textbf{54.48} & \textbf{56.53} & \textbf{57.10} & \textbf{59.05} & 60.12 & \textbf{57.46} \\
\bottomrule
\end{tabular}}
\end{table}

\clearpage
\section{Additional Ablation Studies}
\label{sec:suppl_ablations}

All ablations in this section are evaluated across all $8$ benchmarks on LLaVA-OneVision-7B under the exact same budget-adaptive inference protocol as the main paper unless stated otherwise.

\subsection{Supervision Signals and Multi-Granular Target Construction}
\label{subsec:suppl_abl_sup}

\paragraph{Why \qevidence Supervision Matters.}
In \Cref{tab:ablation_arch} of the main paper, we compared \qevidence supervision against LLM attention distillation at $\gamma \in \{0.5\%, 1\%, 2\%\}$. \Cref{tab:suppl_abl_supervision}(a) extends this comparison across all five budgets ($\gamma \in \{0.5\%,\allowbreak 1\%,\allowbreak 2\%,\allowbreak 5\%,\allowbreak 10\%\}$) and adds two simpler training signals under the same \tokgate architecture: unsupervised \emph{Visual Saliency} (based on visual distinctiveness and frame-to-frame motion; $45.14\%$ mean, $39.61\%$ at $0.5\%$) and \emph{Query--Visual Similarity} (token-level cosine similarity between query and visual features; $51.80\%$ mean, $47.62\%$ at $0.5\%$). Deep-layer \emph{LLM Attention Distillation} ($L \in [16, 24]$) reaches $53.11\%$ ($48.95\%$ at $0.5\%$). Because these three signals are proxy scores computed on full unpruned tokens without testing whether deleting tokens preserves the answer, they lag behind \qevidence, which directly optimizes answer preservation under token masking: calibrated \qevidence reaches $54.79\%$ ($52.32\%$ at $0.5\%$), outperforming Visual Saliency by $+9.65\%\text{p}$, Query--Visual Similarity by $+2.99\%\text{p}$, and attention distillation by $+1.68\%\text{p}$ on average (and by $+12.71\%\text{p}$, $+4.70\%\text{p}$, and $+3.37\%\text{p}$ at $\gamma = 0.5\%$).

\paragraph{Multi-Granular Target Construction and Soft Calibration.}
Given the calibrated \qevidence mask $\mathbf{G}$, \Cref{tab:suppl_abl_supervision}(b) compares how we construct training targets across the four Matryoshka prefixes ($r \in \{1, 2, 4, 8\}$):
(i) \emph{Feature-Similarity Expansion} expands sparse \qevidence masks by pulling in feature-similar tokens across the video rather than using the nested top-$k_r$ truncation of $\mathbf{G}$ (\Cref{subsec:progressive_targets}), which drops the 8-benchmark mean by $-0.87\%\text{p}$ ($53.92\%$ vs.\ $54.79\%$, and $-1.35\%\text{p}$ at $1\%$) because visually similar background patches from unrelated frames are dragged in; and
(ii) \emph{Static Target across Prefixes} (extending \Cref{tab:ablation_arch} to $5\%$ and $10\%$) trains all four prefixes on the same single \qevidence target without budget-matched top-$k_r$ truncation, matching at $10\%$ ($56.64\%$ vs.\ $56.60\%$) but trailing at tight budgets ($51.95\%$ vs.\ $52.32\%$ at $0.5\%$, $54.67\%$ vs.\ $54.79\%$ mean) where coarse-to-fine hierarchy matters most.
Separately, replacing soft calibrated consensus weights with uncalibrated binary \qevidence masks still reaches $54.18\%$ on average (well above all prior Pre-LLM baselines), confirming that the core gain comes from \qevidence itself rather than fragile calibration, while soft calibrated consensus adds a consistent $+0.43\%\text{p}$ boost ($54.61\%$ vs.\ $54.18\%$ under unified Quota+Merge selection, improving at every budget).

\begin{table}[!htbp]
\centering\scriptsize
\caption{\textbf{Ablation on training supervision signals and target construction} on LLaVA-OneVision-7B (8-benchmark average, \%). All models share the exact same \tokgate cross-encoder architecture ($L=4, M=8$) and Adaptive inference rule.}
\label{tab:suppl_abl_supervision}
\setlength{\tabcolsep}{5pt}
\begin{tabular}{@{}lc|ccccc|c@{}}
\toprule
Supervision / Target Variant & Q-Aw. & $0.5\%$ & $1\%$ & $2\%$ & $5\%$ & $10\%$ & Avg $\uparrow$ \\
\midrule
\multicolumn{8}{@{}l}{\textit{(a) Training Supervision Signal (with $M{=}8$ Multi-Granular Matryoshka)}} \\
Visual Saliency                            & $\times$     & 39.61 & 40.26 & 45.87 & 48.67 & 51.27 & 45.14 \\
Query--Visual Similarity                   & $\checkmark$ & 47.62 & 49.43 & 51.57 & 54.28 & 56.11 & 51.80 \\
LLM Attention Distillation                 & $\checkmark$ & 48.95 & 51.26 & 53.56 & 55.57 & 56.19 & 53.11 \\
\rowcolor{blue!6}\textbf{Calibrated \qevidence (Ours)} & $\checkmark$ & \textbf{52.32} & \textbf{53.90} & \textbf{55.04} & \textbf{56.07} & \textbf{56.60} & \textbf{54.79} \\
\midrule
\multicolumn{8}{@{}l}{\textit{(b) Multi-Granular Target Construction from \qevidence}} \\
Feature-Similarity Expansion               & $\checkmark$ & 51.37 & 52.55 & 54.02 & 55.44 & 56.22 & 53.92 \\
Static Target across Prefixes              & $\checkmark$ & 51.95 & 53.75 & 54.94 & 56.06 & \textbf{56.64} & 54.67 \\
\rowcolor{blue!6}\textbf{Multi-Granular Targets (Ours)} & $\checkmark$ & \textbf{52.32} & \textbf{53.90} & \textbf{55.04} & \textbf{56.07} & \textbf{56.60} & \textbf{54.79} \\
\bottomrule
\end{tabular}
\end{table}

\paragraph{Cross-Encoder vs.\ Bi-Encoder, Meta-Token Capacity ($M$), and Depth Flexibility ($L$).}
\Cref{tab:suppl_abl_arch_f7} ablates three architectural choices of \tokgate across all $8$ benchmarks on LLaVA-OneVision-7B.
First, replacing \tokgate's joint cross-encoder with a late-interaction Bi-Encoder ($M=8$, trained with the same \qevidence recipe) drops the 8-benchmark mean by $-1.26\%\text{p}$ ($53.53\%$ vs.\ $54.79\%$), with the largest drops at extreme compression ($-1.61\%\text{p}$ at $0.5\%$ and $-1.88\%\text{p}$ at $1\%$; \Cref{tab:suppl_abl_arch_f7}a).
Second, sweeping the number of meta-tokens $M \in \{1, 4, 8, 16, 32\}$ (\Cref{tab:suppl_abl_arch_f7}b) improves accuracy from a single query vector ($M=1$: $54.26\%$) and $M=4$ ($54.34\%$) to a peak at our default $M=8$ ($54.79\%$), while larger $M=16$ ($54.42\%$) and $M=32$ ($54.61\%$) add no further gain.
Third, reducing the trunk from $4$ layers to $1$ layer ($L=1$, $\sim 28\%$ of the trunk FLOPs; \Cref{tab:suppl_abl_arch_f7}c) retains $54.65\%$ average accuracy, within $0.14\%\text{p}$ of $L=4$ and $+2.94\%\text{p}$ above the strongest baseline FlexSelect ($51.71\%$).

\begin{table}[!htbp]
\centering\scriptsize
\caption{\textbf{Ablation on \tokgate interaction design, meta-token count $M$, and trunk depth $L$} across all $8$ benchmarks on LLaVA-OneVision-7B (\%, identical \qevidence supervision and Adaptive inference rule). Joint cross-attention outperforms a matched Bi-Encoder by $+1.26\%\text{p}$, capacity peaks at $M=8$, and a $1$-layer trunk ($L=1$) retains $99.7\%$ of the $4$-layer model's accuracy.}
\label{tab:suppl_abl_arch_f7}
\setlength{\tabcolsep}{5pt}
\begin{tabular}{@{}l|ccccc|c@{}}
\toprule
\tokgate Architectural Variant & $0.5\%$ & $1\%$ & $2\%$ & $5\%$ & $10\%$ & Avg $\uparrow$ \\
\midrule
\multicolumn{7}{@{}l}{\textit{(a) Query--Visual Interaction Design ($M=8$)}} \\
Late-Interaction Bi-Encoder ($M=8$, matched recipe) & 50.71 & 52.02 & 53.50 & 55.06 & 56.36 & 53.53 \\
\rowcolor{blue!6}\textbf{Joint Cross-Encoder (\tokgate, $M=8, L=4$, Ours)} & \textbf{52.32} & \textbf{53.90} & \textbf{55.04} & \textbf{56.07} & \textbf{56.60} & \textbf{54.79} \\
\midrule
\multicolumn{7}{@{}l}{\textit{(b) Number of Matryoshka Meta-Tokens ($M$, Cross-Encoder $L=4$)}} \\
$M = 1$ (single global query vector) & 51.66 & 53.27 & 54.42 & 55.80 & 56.15 & 54.26 \\
$M = 4$ ($\mathcal{R} = \{1, 2, 4\}$) & 51.97 & 53.12 & 54.47 & 55.86 & 56.27 & 54.34 \\
\rowcolor{blue!6}\textbf{$M = 8$ ($\mathcal{R} = \{1, 2, 4, 8\}$, Ours)} & 52.32 & \textbf{53.90} & \textbf{55.04} & 56.07 & \textbf{56.60} & \textbf{54.79} \\
$M = 16$ ($\mathcal{R} = \{1, 2, 4, 8, 16\}$) & 51.93 & 53.31 & 54.71 & 55.83 & 56.31 & 54.42 \\
$M = 32$ ($\mathcal{R} = \{1, 2, 4, 8, 16, 32\}$) & \textbf{52.33} & 53.62 & 54.62 & \textbf{56.08} & 56.38 & 54.61 \\
\midrule
\multicolumn{7}{@{}l}{\textit{(c) Selector Trunk Depth Flexibility ($M=8$)}} \\
$1$-Layer Trunk ($L=1$, $\sim 28\%$ trunk FLOPs) & 52.03 & 53.61 & 54.91 & \textbf{56.12} & 56.57 & 54.65 \\
\rowcolor{blue!6}\textbf{$4$-Layer Trunk ($L=4$, Ours)} & \textbf{52.32} & \textbf{53.90} & \textbf{55.04} & 56.07 & \textbf{56.60} & \textbf{54.79} \\
\bottomrule
\end{tabular}
\end{table}

\paragraph{Supervision Dataset, Backbone Consensus, and Error-Recovery Weighting.}
\Cref{tab:suppl_abl_label_source} ablates the training datasets, number of teacher backbones, and error-recovery weighting used to build \qevidence labels while holding \tokgate ($L=4, M=8$) and the Adaptive rule fixed on LLaVA-OneVision-7B across all $8$ benchmarks.
Training on NExT-QA alone ($53.45\%$) or LLaVA-Video-178K alone ($53.93\%$) already outperforms every prior Pre-LLM baseline in \Cref{tab:main} (best baseline FlexSelect $= 51.71\%$), and combining both raises the average to $54.79\%$ ($+1.34\%\text{p}$ over NExT-QA only and $+0.86\%\text{p}$ over 178K only).
Using single-backbone LLaVA-OneVision masks alone ($4\times$ lower offline labeling cost) reaches $54.32\%$, retaining $99.1\%$ of our full accuracy; merging calibrated masks across all four backbones adds $+0.47\%\text{p}$ overall and $+1.03\%\text{p}$ at $\gamma = 0.5\%$ ($51.29\% \to 52.32\%$).
Finally, dropping full-token wrong masks and training only on full-token correct masks lowers the average by $-0.62\%\text{p}$ ($54.17\%$ vs.\ $54.79\%$), whereas giving them equal weight ($w_{\text{fix}} = 1.0$, $54.51\%$) slightly trails our downweighted $w_{\text{fix}} = 0.65$ setting ($54.79\%$), validating our treatment of both full-token correct and full-token wrong cases (\Cref{subsec:suppl_calibration}).

\begin{table}[!htbp]
\centering\scriptsize
\caption{\textbf{Ablation on offline \qevidence label sources, teacher backbone consensus, and error-recovery sample weighting} on LLaVA-OneVision-7B across all $8$ benchmarks (\%). Every variant uses the identical \tokgate cross-encoder ($L=4, M=8$) and Adaptive inference rule.}
\label{tab:suppl_abl_label_source}
\setlength{\tabcolsep}{4pt}
\resizebox{\textwidth}{!}{%
\begin{tabular}{@{}lccc|ccccc|c@{}}
\toprule
Offline Supervision Variant & Datasets & Backbones & Err.-Fix Wt. & $0.5\%$ & $1\%$ & $2\%$ & $5\%$ & $10\%$ & Avg $\uparrow$ \\
\midrule
\multicolumn{10}{@{}l}{\textit{(a) Training Dataset Source}} \\
NExT-QA Only                    & NQA        & $4$ (Consensus) & $0.65$ & 50.54 & 52.07 & 53.58 & 55.10 & 55.95 & 53.45 \\
LLaVA-Video-178K Only           & 178K       & $4$ (Consensus) & $0.65$ & 50.99 & 52.63 & 53.91 & 55.61 & 56.53 & 53.93 \\
\midrule
\multicolumn{10}{@{}l}{\textit{(b) Single-Backbone Masks vs.\ 4-Backbone Consensus}} \\
Single-Backbone Masks ($4\times$ cheaper) & NQA + 178K & $1$ (LLaVA-OV)  & $0.65$ & 51.29 & 53.32 & 54.72 & 55.75 & 56.55 & 54.32 \\
\midrule
\multicolumn{10}{@{}l}{\textit{(c) Inclusion and Weighting of Error-Recovery (Full-Token Wrong) Masks}} \\
Full-Token Correct Masks Only (drop error-recovery) & NQA + 178K & $4$ (Consensus) & $0.00$ & 51.75 & 53.17 & 54.26 & 55.67 & 56.02 & 54.17 \\
Unweighted Error-Recovery Masks                     & NQA + 178K & $4$ (Consensus) & $1.00$ & 52.18 & 53.52 & 54.60 & 55.86 & 56.38 & 54.51 \\
\rowcolor{blue!6}\textbf{4-Backbone Calibrated Consensus (Ours)} & \textbf{NQA + 178K} & \textbf{$4$ (Consensus)} & \textbf{$0.65$} & \textbf{52.32} & \textbf{53.90} & \textbf{55.04} & \textbf{56.07} & \textbf{56.60} & \textbf{54.79} \\
\bottomrule
\end{tabular}}
\end{table}

\subsection{Query Conditioning and Inference-Time Selection Rules}
\label{subsec:suppl_abl_sel_query}

\paragraph{Separating Learned Ranking from Inference Rules.}
\Cref{tab:suppl_abl_sel} ablates \tokgate's learned relevance score (\textit{Score}), uniform temporal segment allocation (\textit{Quota}), and similarity-based token folding (\textit{Merge}) across all $8$ benchmarks on LLaVA-OV-7B.
Without \tokgate's learned score, uniform sampling with merging reaches only $49.59\%$ on average ($44.78\%$ at $0.5\%$). Using \tokgate's score with plain Global Top-$K$ pruning (\textit{Score} Only, no Quota and no Merge) raises the 5-budget mean by $+4.88\%\text{p}$ to $54.47\%$ ($52.24\%$ at $0.5\%$), already outperforming every prior Pre-LLM baseline in \Cref{tab:main} (best baseline FlexSelect $= 51.71\%$).
Adding \textit{Quota} helps at extreme compression ($\le 1\%$: $52.24\% \to 52.32\%$ at $0.5\%$ and $53.58\% \to 53.90\%$ at $1\%$) by preventing single-peak crowding, whereas \textit{Merge} helps when enough anchors are retained ($\ge 2\%$: $54.71\% \to 55.04\%$ at $2\%$ and $55.49\% \to 56.07\%$ at $5\%$). Combining both regimes (\matryovid Adaptive) yields $54.79\%$ mean accuracy.

\begin{table}[!htbp]
\centering\scriptsize
\caption{\textbf{Ablation on query conditioning and inference-time selection refinements} on LLaVA-OneVision-7B (8-benchmark average, \%). \emph{Score}: learned \tokgate ranking $\bar{s}$; \emph{Quota}: $50\%$ uniform temporal segment allocation; \emph{Merge}: intra-segment similarity token folding.}
\label{tab:suppl_abl_sel}
\setlength{\tabcolsep}{5pt}
\begin{tabular}{@{}lccc|ccccc|c@{}}
\toprule
Selection Variant & \textit{Score} & \textit{Quota} & \textit{Merge} & $0.5\%$ & $1\%$ & $2\%$ & $5\%$ & $10\%$ & Avg $\uparrow$ \\
\midrule
Uniform Sampling             & --         & --         & $\checkmark$ & 44.78 & 47.23 & 49.47 & 52.28 & 54.20 & 49.59 \\
Fixed Generic Prompt         & Generic    & $\le 1\%$  & $\ge 2\%$    & 46.59 & 48.38 & 50.14 & 52.82 & 54.36 & 50.46 \\
\midrule
\textit{Score} Only (Global Top-$K$) & $\checkmark$ & --         & --           & 52.24 & 53.58 & 54.71 & 55.49 & 56.34 & 54.47 \\
\textit{Score} + \textit{Quota}      & $\checkmark$ & $\checkmark$ & --         & \underline{52.32} & \underline{53.90} & 54.64 & 55.49 & 56.26 & 54.52 \\
\textit{Score} + \textit{Merge}      & $\checkmark$ & --         & $\checkmark$ & 51.97 & 53.61 & \underline{55.04} & \underline{56.07} & \underline{56.60} & 54.66 \\
\textit{Score} + \textit{Quota} + \textit{Merge} & $\checkmark$ & $\checkmark$ & $\checkmark$ & 52.17 & 53.77 & 54.70 & 55.78 & \underline{56.60} & 54.60 \\
\midrule
\rowcolor{blue!6}\textbf{\matryovid (Adaptive)} & $\checkmark$ & $\le 1\%$ & $\ge 2\%$ & \textbf{52.32} & \textbf{53.90} & \textbf{55.04} & \textbf{56.07} & \textbf{56.60} & \textbf{54.79} \\
\bottomrule
\end{tabular}
\end{table}

\paragraph{Unified Prefix-Mean Ranking vs.\ Budget-Matched Single Prefix.}
At test time, \matryovid averages the normalized prefix scores $\{s_r\}_{r \in \{1,2,4,8\}}$ into one vector $\bar{s}$ so that all budgets share a single nested ranking. Using only the single budget-matched prefix $s_r$ ($r=1$ at $0.5\%$--$1\%$, $r=2$ at $2\%$, $r=4$ at $5\%$, $r=8$ at $10\%$) under pure top-$K$ selection gives $52.09\% /\allowbreak 53.73\% /\allowbreak 54.71\% /\allowbreak 55.75\% /\allowbreak 56.31\%$ ($54.51\%$ mean), compared to $52.24\% /\allowbreak 53.58\% /\allowbreak 54.71\% /\allowbreak 55.49\% /\allowbreak 56.34\%$ ($54.47\%$ mean) for $\bar{s}$. The difference is within $0.04\%\text{p}$ on average (and within $0.13\%\text{p}$ on LLaVA-Video and Qwen3-VL). We adopt $\bar{s}$ in practice because it supports any continuous budget $\gamma \in (0, 1]$ without choosing a budget-specific prefix or heuristic switching threshold, avoids rank discontinuities when sweeping budgets, and guarantees strictly nested token sets under pure top-$K$ selection ($S_{K_1} \subset S_{K_2}$ for $K_1 < K_2$), which directly enables budget-elastic and dynamic per-query inference from a single forward pass.

\paragraph{True User Question vs.\ Query-Agnostic Generic Prompts.}
To evaluate both how well \matryovid performs in a query-agnostic setting and how strongly it relies on the user question at test time, we keep the \tokgate checkpoint fixed and replace the user question with generic video prompts (\Cref{tab:suppl_abl_qagn_ov}). Even without the user question, \tokgate with a generic prompt (\texttt{p1} or \texttt{p7}) still matches or outperforms dedicated query-agnostic Pre-LLM baselines in \Cref{tab:main} (HoliTom, FlashVID, and KiToke) across all four backbones. Crucially, however, conditioning on the true user question unlocks a large additional gain of $+3.28\%\text{p}$--$+4.61\%\text{p}$ on average across all four Video-LLMs (and up to $+5.73\%\text{p}$ at $\gamma = 0.5\%$). This shows both that \tokgate learns a strong general visual prior and that conditioning on the actual question is essential for selecting the right evidence at extreme token budgets.

\begin{table}[!htbp]
\centering\scriptsize
\caption{\textbf{Query-conditioned selection vs.\ query-agnostic generic prompts} across all $8$ benchmarks and all $4$ backbones (\%, same frozen \tokgate checkpoint and Adaptive rule as \Cref{tab:main}). Conditioning on the true user question improves the 5-budget mean by $+3.28\%\text{p}$--$+4.61\%\text{p}$ across all four Video-LLMs over generic prompts.}
\label{tab:suppl_abl_qagn_ov}
\setlength{\tabcolsep}{5pt}
\begin{tabular}{@{}l|ccccc|c@{}}
\toprule
Query Input to \tokgate & $0.5\%$ & $1\%$ & $2\%$ & $5\%$ & $10\%$ & Avg $\uparrow$ \\
\midrule
\multicolumn{7}{@{}l}{\textit{(a) LLaVA-OneVision-7B (8 Generic Prompts vs.\ True Question)}} \\
\texttt{p1}: ``Describe the video including details.''              & 46.59 & 48.38 & 50.14 & 52.82 & 54.36 & 50.46 \\
\texttt{p7}: ``What are the main actions, movements, and objects?'' & 45.94 & 48.05 & 50.05 & 52.11 & 54.04 & 50.04 \\
\texttt{p3}: ``Describe details, movements, and object locations.'' & 45.18 & 47.49 & 49.96 & 52.50 & 54.07 & 49.84 \\
\texttt{p4}: ``What is happening in the video?''                    & 45.62 & 47.77 & 49.93 & 52.19 & 53.87 & 49.88 \\
\texttt{p2}: ``Focus on moving objects and actions.''               & 45.86 & 47.42 & 49.76 & 51.54 & 53.26 & 49.57 \\
\texttt{p6}: ``Summarize key events to answer a question.''         & 45.52 & 47.53 & 49.34 & 51.83 & 53.62 & 49.57 \\
\texttt{p8}: ``Identify fine-grained temporal cues and changes.''   & 45.00 & 47.03 & 49.19 & 51.50 & 53.36 & 49.22 \\
\texttt{p5}: ``Provide a comprehensive description of the video.''  & 45.41 & 46.76 & 49.02 & 51.53 & 53.13 & 49.17 \\
\rowcolor{blue!6}\textbf{True User Question (Ours, LLaVA-OV)} & \textbf{52.32} & \textbf{53.90} & \textbf{55.04} & \textbf{56.07} & \textbf{56.60} & \textbf{54.79} \\
\midrule
\multicolumn{7}{@{}l}{\textit{(b) LLaVA-Video-7B (Generic Prompts \texttt{p1}, \texttt{p7} vs.\ True Question)}} \\
\texttt{p1}: ``Describe the video including details.''              & 45.57 & 47.64 & 49.73 & 52.92 & 55.07 & 50.19 \\
\texttt{p7}: ``What are the main actions, movements, and objects?'' & 44.79 & 47.37 & 49.41 & 52.32 & 54.82 & 49.75 \\
\rowcolor{blue!6}\textbf{True User Question (Ours, LLaVA-Video)} & \textbf{50.51} & \textbf{52.87} & \textbf{54.60} & \textbf{56.41} & \textbf{57.41} & \textbf{54.36} \\
\midrule
\multicolumn{7}{@{}l}{\textit{(c) Qwen2.5-VL-7B (Generic Prompts \texttt{p1}, \texttt{p7} vs.\ True Question)}} \\
\texttt{p1}: ``Describe the video including details.''              & 44.55 & 47.21 & 49.05 & 52.26 & 54.66 & 49.55 \\
\texttt{p7}: ``What are the main actions, movements, and objects?'' & 45.39 & 47.83 & 50.08 & 52.63 & 54.81 & 50.15 \\
\rowcolor{blue!6}\textbf{True User Question (Ours, Qwen2.5-VL)} & \textbf{49.76} & \textbf{51.65} & \textbf{53.21} & \textbf{55.69} & \textbf{56.86} & \textbf{53.43} \\
\midrule
\multicolumn{7}{@{}l}{\textit{(d) Qwen3-VL-8B (Generic Prompts \texttt{p1}, \texttt{p7} vs.\ True Question)}} \\
\texttt{p1}: ``Describe the video including details.''              & 46.19 & 48.50 & 51.31 & 55.22 & 57.50 & 51.74 \\
\texttt{p7}: ``What are the main actions, movements, and objects?'' & 46.20 & 48.63 & 51.43 & 55.10 & 57.38 & 51.75 \\
\rowcolor{blue!6}\textbf{True User Question (Ours, Qwen3-VL)} & \textbf{50.88} & \textbf{53.72} & \textbf{55.57} & \textbf{58.24} & \textbf{59.98} & \textbf{55.68} \\
\bottomrule
\end{tabular}
\end{table}

\subsection{Dynamic Per-Query Budget Ablations}
\label{subsec:suppl_abl_dynamic}

\begin{figure}[!htbp]
\centering
\includegraphics[width=0.98\textwidth]{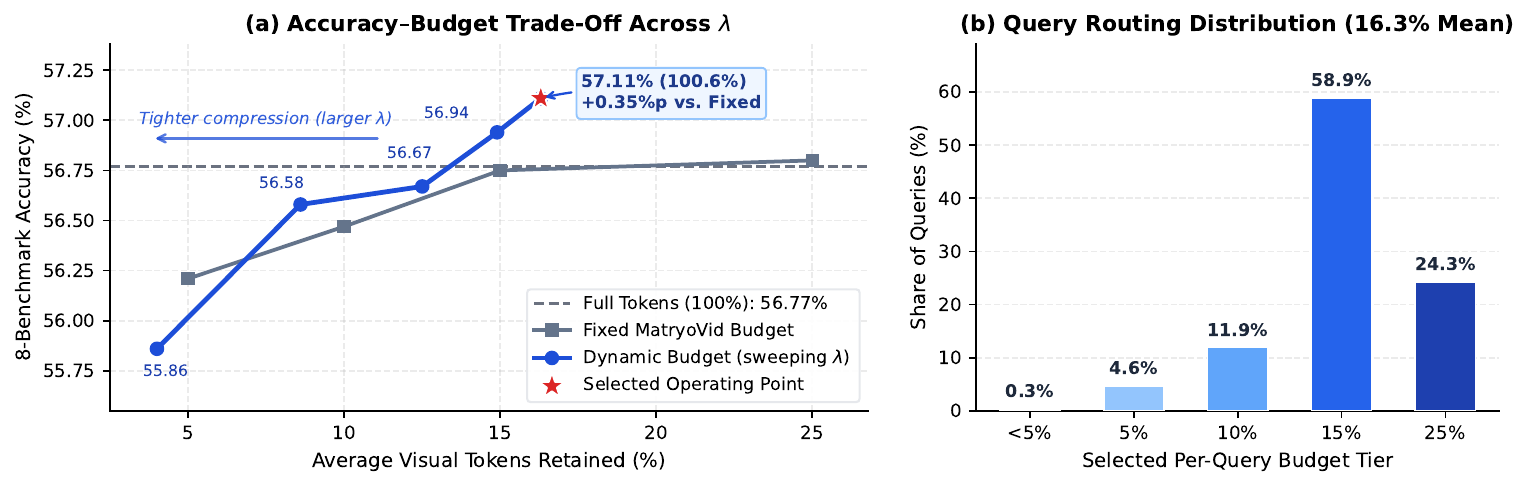}
\vspace{-4pt}
\caption{\textbf{Dynamic per-query budget trade-off and routing distribution across all $8$ benchmarks (Full $= 56.77\%$).} \textbf{(a)} Sweeping the token-cost penalty $\lambda$ in $b^* = \arg\max_b(\hat{u}_b - \lambda \gamma_b)$ outperforms fixed budgets across all average token counts (from $4.0\%$ up to $16.3\%$), reaching $57.11\%$ ($100.6\%$ recovery, $+0.35\%\text{p}$ over matched fixed) at $16.3\%$ average tokens. \textbf{(b)} Share of queries routed to each budget tier at the selected operating point.}
\label{fig:sup_e3_lambda_sweep}
\end{figure}

Following the test-time budget selection rule $b^* = \arg\max_b (\hat{u}_b - \lambda \gamma_b)$ in \Cref{subsec:suppl_inference} (\Cref{fig:sup_b3_dynamic}), where the penalty weight $\lambda$ directly controls how aggressively the head compresses the visual token budget against the predicted utility $\hat{u}_b$, \Cref{fig:sup_e3_lambda_sweep} and \Cref{tab:suppl_abl_dyn} evaluate our dynamic per-query budget head across all $8$ benchmarks (Full $= 56.77\%$). By sweeping $\lambda$ across a range of token-cost penalty values (from larger $\lambda$ favoring tighter compression down to smaller $\lambda$ prioritizing accuracy), we obtain the accuracy--budget trade-off curve in \Cref{fig:sup_e3_lambda_sweep}a: dynamic budgeting consistently outperforms fixed budgets across both aggressive compression ($4.0\%$ average tokens, $+0.18\%\text{p}$ over matched fixed) and moderate-budget regimes, and at the validation-selected Full-recovery operating point ($\lambda^* = 0.0063$) it reaches $57.11\%$ ($100.6\%$ recovery, $+0.35\%\text{p}$ over matched fixed) at $16.3\%$ average tokens—routing $4.6\%$, $11.9\%$, $58.9\%$, and $24.3\%$ of queries to the $5\%$, $10\%$, $15\%$, and $25\%$ budgets (\Cref{fig:sup_e3_lambda_sweep}b). While routing naturally concentrates in the $15\%$--$25\%$ tiers at this Full-accuracy recovery operating point, increasing $\lambda$ smoothly shifts queries into lower-budget tiers (down to $4.0\%$ average tokens) while maintaining consistent gains over matched fixed budgets (\Cref{fig:sup_e3_lambda_sweep}a). Notably, individual single-seed heads already surpass the unpruned Full baseline ($56.84\%$--$56.98\%$, $100.2\%$--$100.4\%$ recovery, $+0.10\%$--$+0.23\%\text{p}$ over matched fixed), and ensembling three lightweight heads primarily reduces routing variance to reach $57.11\%$. Paired significance testing across all $16{,}959$ questions confirms that this improvement is statistically significant rather than run-to-run noise: a $10{,}000$-resample stratified paired bootstrap against the budget-matched fixed baseline yields a $95\%$ CI of $[+0.11, +0.55]\%\text{p}$ (two-sided $p = 0.0024$; micro-averaged $[+0.14, +0.50]\%\text{p}$, $p = 0.0010$), and exact paired McNemar's tests across the seven multi-choice benchmarks ($14{,}961$ questions) confirm significant gains over both Fixed~$15\%$ ($145$ wins vs.\ $93$ losses, $p = 9.1 \times 10^{-4}$) and Fixed~$25\%$ ($399$ vs.\ $343$, $p = 0.043$) despite using $35\%$ fewer tokens than Fixed~$25\%$.
In \Cref{tab:suppl_abl_dyn}, ablating each component of the budget head at $\lambda^*$ consistently degrades accuracy: removing the backward distractor scan (\texttt{Forward-Only}, omitting distractor hazard $\hat{d}_b$ from $\hat{u}_b$) drops accuracy by $-0.73\%\text{p}$ ($-0.37\%\text{p}$ below matched fixed budgets), replacing meta-token cross-attention with an MLP trunk drops $-0.23\%\text{p}$, and removing late-evidence weighting ($w_b$) in the sufficiency loss drops $-0.39\%\text{p}$. This confirms that modeling both evidence onset and distractor hazard is critical for per-query budget selection.

\begin{table}[!htbp]
\centering\scriptsize
\caption{\textbf{Dynamic per-query budget head design ablations} across all $8$ benchmarks (Full $= 56.77\%$). All variants use the validation-selected $\lambda^*$ in $b^* = \arg\max_b(\hat{u}_b - \lambda \gamma_b)$.}
\label{tab:suppl_abl_dyn}
\setlength{\tabcolsep}{5pt}
\resizebox{\textwidth}{!}{%
\begin{tabular}{@{}l|cccc@{}}
\toprule
Budget Head Variant & Avg Tokens (\%) & 8-Bench Acc (\%) & Recovery vs.\ Full & $\Delta$ vs.\ Matched Fixed \\
\midrule
\rowcolor{blue!6}\textbf{Dynamic Budget Head (Ours, 3-Seed Ensemble)} & \textbf{16.3\%} & \textbf{57.11} & \textbf{100.6\%} & \textbf{$+$0.35} \\
\midrule
w/o Backward Distractor Scan (Forward-Only)         & 15.3\% & 56.38 & 99.3\%  & $-0.37$ \\
w/o Meta-Token Cross-Attention (MLP Trunk)          & 14.9\% & 56.88 & 100.2\% & $+0.13$ \\
w/o Late-Evidence Weighting                         & 14.6\% & 56.72 & 99.9\%  & $-0.01$ \\
Single-Seed Head (Seed 0 / Seed 1 / Seed 2)         & 15.9--16.2\% & 56.95 / 56.98 / 56.84 & 100.2--100.4\% & $+0.10$--$+0.23$ \\
\bottomrule
\end{tabular}}
\end{table}

\section{Stage-Wise Prefill Latency, End-to-End Timing, and Hardware Analysis}
\label{sec:suppl_efficiency}

\subsection{Stage-Wise Latency Decomposition and Concurrency Protocol}
\label{subsec:suppl_ttft_stages}

In \Cref{subsec:main_results} and \Cref{fig:teaser}b / \Cref{fig:ttft-accuracy} of the main paper, we report prefill latency and speedup on a single NVIDIA H100 GPU over Video-MME ($32$ frames). \Cref{tab:suppl_ttft_stages} gives the stage-wise median breakdown for \matryovid on LLaVA-OneVision-7B (Full prefill $= 191.1$\,ms) and LLaVA-Video-7B (Full prefill $= 208.6$\,ms), while \Cref{tab:suppl_ttft_baselines} compares selector overhead and prefill latency across methods.

\paragraph{Concurrent Query Embedding Extraction.}
Since the text-only query pass ($6.26$\,ms) is independent of the video frames, it naturally overlaps with vision encoding (${\sim}500$\,ms) on a side CUDA stream and completes well before visual tokens are ready.
Once $\mathbf{V}$ is ready, only \tokgate selection ($4.91$--$4.92$\,ms at $\gamma \le 1\%$; $5.76$--$6.16$\,ms with merging at $\gamma \ge 2\%$) and the $K$-token LLM prefill ($12.88$--$23.78$\,ms) sit on the critical path to the first generated token. This yields $17.81$--$29.87$\,ms prefill latency ($6.40\times$--$10.73\times$ speedup on LLaVA-OV-7B and $6.97\times$--$11.63\times$ on LLaVA-Video-7B). For reference, \Cref{tab:suppl_ttft_stages} also reports end-to-end time including vision encoding ($506$--$518$\,ms vs.\ $691.4$\,ms Full, $1.33\times$--$1.37\times$ speedup); reducing the remaining vision-encoding bottleneck via efficient video encoders~\cite{kim2026liteframe} is orthogonal and complementary to our Pre-LLM token selection.

\begin{table}[!htbp]
\centering\scriptsize
\caption{\textbf{Stage-wise median latency breakdown (ms) on a single NVIDIA H100 GPU} across $306$ Video-MME videos ($32$ frames). The text-only query pass ($6.26$\,ms) naturally overlaps with \emph{Vision Encoding} (${\sim}500$\,ms) on a side CUDA stream, so only \emph{\tokgate Select} and \emph{LLM Prefill} lie on the critical prefill path after visual tokens are ready. We also report end-to-end time including Vision Encoding.}
\label{tab:suppl_ttft_stages}
\setlength{\tabcolsep}{4pt}
\resizebox{\textwidth}{!}{%
\begin{tabular}{@{}lc|ccccc|c@{}}
\toprule
Backbone & Retention $\gamma$ ($K$ tokens) & Vision Encode (ms) & \tokgate Select (ms) & LLM Prefill (ms) & \textbf{Prefill Latency (ms)} & \textbf{Prefill Speedup} & End-to-End w/ Vision (ms / Speedup) \\
\midrule
\multirow{6}{*}{\textbf{LLaVA-OV-7B}}
 & Full ($100\%$, $6{,}272$) & 500.3 & 0.00 & 191.12 & 191.12 & $1.00\times$ & 691.4 ($1.00\times$) \\
 & $10\%$ ($627$, Merge)     & 488.3 & 6.15 & 23.72  & \textbf{29.87} & \textbf{6.40$\times$}  & 518.2 ($1.33\times$) \\
 & $5\%$ ($314$, Merge)      & 488.3 & 5.81 & 16.37  & \textbf{22.17} & \textbf{8.62$\times$}  & 510.5 ($1.35\times$) \\
 & $2\%$ ($125$, Merge)      & 488.3 & 5.76 & 13.12  & \textbf{18.88} & \textbf{10.12$\times$} & 507.2 ($1.36\times$) \\
 & $1\%$ ($63$, Quota)       & 488.3 & 4.92 & 12.88  & \textbf{17.81} & \textbf{10.73$\times$} & 506.1 ($1.37\times$) \\
 & $0.5\%$ ($32$, Quota)     & 488.3 & 4.91 & 12.95  & \textbf{17.86} & \textbf{10.70$\times$} & 506.2 ($1.37\times$) \\
\midrule
\multirow{6}{*}{\textbf{LLaVA-Video-7B}}
 & Full ($100\%$, $6{,}272$) & 506.4 & 0.00 & 208.60 & 208.60 & $1.00\times$ & 715.0 ($1.00\times$) \\
 & $10\%$ ($627$, Merge)     & 495.3 & 6.16 & 23.78  & \textbf{29.93} & \textbf{6.97$\times$}  & 525.2 ($1.36\times$) \\
 & $5\%$ ($314$, Merge)      & 495.3 & 5.81 & 16.42  & \textbf{22.25} & \textbf{9.38$\times$}  & 517.6 ($1.38\times$) \\
 & $2\%$ ($125$, Merge)      & 495.3 & 5.76 & 13.15  & \textbf{18.92} & \textbf{11.03$\times$} & 514.2 ($1.39\times$) \\
 & $1\%$ ($63$, Quota)       & 495.3 & 4.92 & 13.08  & \textbf{18.02} & \textbf{11.58$\times$} & 513.3 ($1.39\times$) \\
 & $0.5\%$ ($32$, Quota)     & 495.3 & 4.91 & 13.05  & \textbf{17.95} & \textbf{11.63$\times$} & 513.3 ($1.39\times$) \\
\bottomrule
\end{tabular}}
\end{table}

\begin{table}[!htbp]
\centering\scriptsize
\caption{\textbf{Selector overhead and prefill latency comparison across methods on LLaVA-OneVision-7B} (single H100 GPU, $32$ frames, median over Video-MME videos). Each cell reports \texttt{Selector/Compression ms} $|$ \texttt{LLM Prefill ms} $|$ \texttt{Total Prefill ms (Speedup)}.}
\label{tab:suppl_ttft_baselines}
\setlength{\tabcolsep}{5pt}
\resizebox{\textwidth}{!}{%
\begin{tabular}{@{}ll|ccc|c@{}}
\toprule
Stage & Method & $\gamma = 10\%$ ($627$ tok) & $\gamma = 1\%$ ($63$ tok) & $\gamma = 0.5\%$ ($32$ tok) & 8-Bench Avg Acc (\%) \\
\midrule
-- & Full Tokens ($100\%$) & \multicolumn{3}{c|}{0.0 $|$ 191.1 $|$ 191.1 ($1.00\times$)} & 56.77 \\
\midrule
\multirow{4}{*}{Pre-LLM}
 & KiToke~\cite{huang2026kitoke}       & 237.8 $|$ 23.7 $|$ 261.4 ($0.73\times$) & 226.0 $|$ 13.2 $|$ 239.2 ($0.80\times$) & 225.1 $|$ 13.1 $|$ 238.5 ($0.80\times$) & 50.42 \\
 & ReDiPrune~\cite{yu2026rediprune}    & 57.5 $|$ 23.6 $|$ 81.2 ($2.35\times$)   & 10.2 $|$ 12.9 $|$ 23.1 ($8.27\times$)   & 6.6 $|$ 13.0 $|$ 19.6 ($9.74\times$)    & 49.14 \\
 & CaCoVID~\cite{ma2026contribution}   & 9.0 $|$ 23.8 $|$ 32.8 ($5.82\times$)    & 8.8 $|$ 13.0 $|$ 21.8 ($8.76\times$)    & 9.1 $|$ 13.0 $|$ 22.0 ($8.70\times$)    & 50.29 \\
 & \cellcolor{blue!6}\textbf{\matryovid} & \cellcolor{blue!6}\textbf{6.2 $|$ 23.7 $|$ 29.9 (6.40$\times$)} & \cellcolor{blue!6}\textbf{4.9 $|$ 12.9 $|$ 17.8 (10.73$\times$)} & \cellcolor{blue!6}\textbf{4.9 $|$ 13.0 $|$ 17.9 (10.70$\times$)} & \cellcolor{blue!6}\textbf{54.79} \\
\midrule
\multirow{2}{*}{Pre + In-LLM}
 & FlashVID ($3.33\times\!\to\!L_{20}$)~\cite{fan2026flashvid} & 45.9 $|$ 50.8 $|$ 97.1 ($1.97\times$) & 30.0 $|$ 15.2 $|$ 45.3 ($4.21\times$) & 29.1 $|$ 14.2 $|$ 43.7 ($4.37\times$) & 52.32 \\
 & \cellcolor{blue!6}\textbf{\matryovid (+FlashVID)} & \cellcolor{blue!6}\textbf{5.2 $|$ 51.3 $|$ 56.5 (3.39$\times$)} & \cellcolor{blue!6}\textbf{4.9 $|$ 15.2 $|$ 20.1 (9.51$\times$)} & \cellcolor{blue!6}\textbf{4.9 $|$ 14.2 $|$ 19.1 (10.00$\times$)} & \cellcolor{blue!6}\textbf{55.59} \\
\bottomrule
\end{tabular}}
\end{table}

\paragraph{Cross-Host Hardware Variance.}
Across $6$ independent H100 nodes ($51$ videos per shard), Full prefill varies within $189.2$--$193.7$\,ms on LLaVA-OV-7B ($207.1$--$209.9$\,ms on LLaVA-Video-7B), and GPU-bound \tokgate latency is highly stable ($\pm 0.05$\,ms across shards). At $\gamma \le 1\%$, where the $K$-token LLM prefill takes only ${\sim}13$\,ms and is dominated by CPU kernel launch overhead, shard-level speedups range between $10.1\times$--$11.3\times$ on LLaVA-OV-7B and $10.5\times$--$12.3\times$ on LLaVA-Video-7B, while \matryovid remains faster than ReDiPrune, CaCoVID, HoliTom, EarlyToM, and KiToke within every individual shard.

\subsection{End-to-End Decoding Latency, Activation Memory, FLOPs, and Batched Throughput}
\label{subsec:suppl_e2e_flops}

\begin{figure}[!htbp]
\centering
\includegraphics[width=\textwidth]{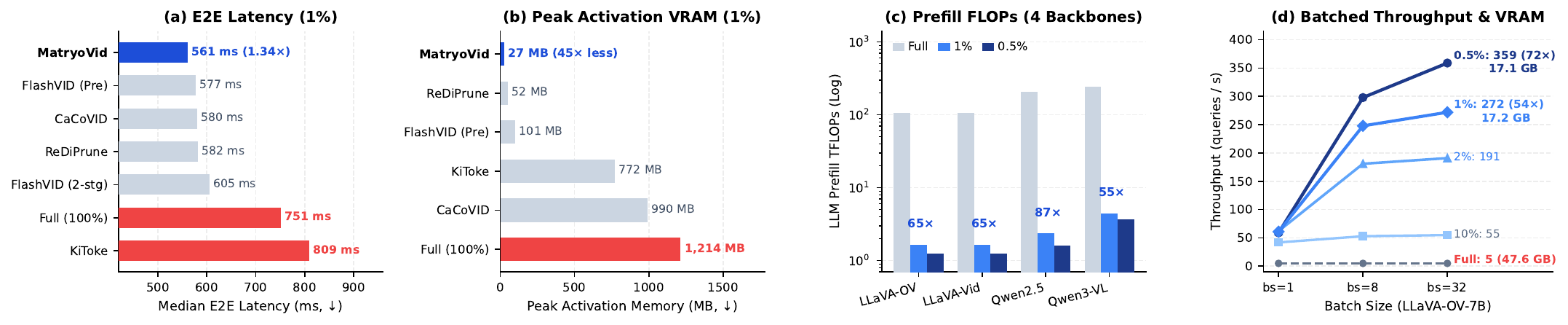}
\vspace{-4pt}
\caption{\textbf{End-to-end efficiency, memory, FLOPs, and batched throughput on a single NVIDIA H100 GPU (\Cref{tab:suppl_e2e_flops}).} \textbf{(a)} Full end-to-end latency on LLaVA-OneVision-7B at $1\%$ budget ($561$\,ms, $1.34\times$ faster than Full and faster than every baseline). \textbf{(b)} Peak activation memory ($\Delta$ VRAM over weights): \matryovid uses only $27$\,MB ($45\times$ less than Full). \textbf{(c)} Measured LLM prefill FLOPs across all four Video-LLMs ($55\times$--$87\times$ reduction at $1\%$). \textbf{(d)} Batched prefill throughput on LLaVA-OV-7B up to $\text{bs}=32$ ($5 \to 272$\,q/s at $1\%$, $359$\,q/s at $0.5\%$) with total peak VRAM at $\text{bs}=32$ ($47.6 \to 17.2$\,GB).}
\label{fig:sup_f2_efficiency}
\end{figure}

To complement single-query TTFT, \Cref{tab:suppl_e2e_flops} and \Cref{fig:sup_f2_efficiency} report end-to-end latency (including vision encoding and answer generation), peak activation memory ($\Delta$ VRAM above static model weights), measured LLM prefill FLOPs (\texttt{FlopCounterMode}), and batched prefill throughput on a single NVIDIA H100 GPU.

\begin{itemize}\setlength{\itemsep}{1pt}
    \item \textbf{End-to-end latency and memory:} On LLaVA-OneVision-7B ($n=195$ videos), \matryovid at $\gamma = 1\%$ cuts full end-to-end MCQ latency from $751.3$\,ms to $561.1$\,ms ($1.34\times$ speedup; $1.18\times$ even with $32$-token free-form generation, $1{,}189 \to 1{,}004$\,ms) and shrinks peak activation memory by $45\times$ ($1{,}214 \to 27$\,MB). On LLaVA-Video-7B ($n=204$ videos), end-to-end latency drops from $788.1$\,ms to $570.5$\,ms at $1\%$ ($1.38\times$; $1.39\times$ at $0.5\%$) and activation memory falls by $62\times$ ($1{,}300 \to 21$\,MB at $0.5\%$). Across every budget, \matryovid achieves lower end-to-end latency than ReDiPrune, CaCoVID, FlashVID, and KiToke.
    \item \textbf{FLOPs reduction across all four backbones:} On LLaVA-OV-7B, \matryovid reduces LLM prefill FLOPs from $106.97$\,TFLOPs (Full) to $1.65$\,TFLOPs at $1\%$ ($64.8\times$ reduction; $37.1\times$ even including \tokgate's $0.88$\,TFLOPs and the $0.35$\,TFLOPs query pass) and $1.24$\,TFLOPs at $0.5\%$ ($86.3\times$). On Qwen2.5-VL-7B and Qwen3-VL-8B ($11{,}520$ median dynamic-resolution tubes at $32$ frames on Video-MME), LLM prefill FLOPs drop by $87.2\times$ ($205.02 \to 2.35$\,TFLOPs, $20.3\times$ prefill latency speedup, $1{,}512 \to 27$\,MB $\Delta$ memory) and $54.8\times$ ($243.83 \to 4.45$\,TFLOPs, $18.6\times$ prefill speedup, $1{,}200 \to 41$\,MB $\Delta$ memory) at $\gamma = 1\%$.
    \item \textbf{Batched prefill throughput:} Because KV-cache and attention activations shrink by up to $60\times$, \matryovid unlocks large batch sizes on a single H100. On LLaVA-OV-7B at batch size $32$, Full prefill saturates at $5$\,queries/s and consumes $47.6$\,GB VRAM, whereas \matryovid reaches $272$\,queries/s at $1\%$ ($54\times$ higher throughput, $17.2$\,GB peak VRAM, saving $30.4$\,GB) and $359$\,queries/s at $0.5\%$ ($72\times$, $17.1$\,GB VRAM).
\end{itemize}

\begin{table}[!htbp]
\centering\scriptsize
\caption{\textbf{Measured FLOPs, peak activation memory ($\Delta$ VRAM over weights), end-to-end latency, and batched prefill throughput on a single NVIDIA H100 GPU.} \textbf{(a)} LLM-only prefill FLOPs (\texttt{FlopCounterMode}), peak $\Delta$ memory, LLM-only prefill latency, and full end-to-end latency (including vision encoding, \tokgate selection, and answer decoding) across all four backbones (\tokgate adds only $0.88$\,TFLOPs and the query pass adds $0.35$\,TFLOPs; by contrast, \Cref{tab:suppl_ttft_stages,tab:suppl_ttft_baselines} report compression-inclusive prefill latency). \textbf{(b)} Batched LLM prefill throughput (queries/s) and total peak VRAM (GB) on LLaVA-OneVision-7B across batch sizes $1, 8, 32$.}
\label{tab:suppl_e2e_flops}
\setlength{\tabcolsep}{4pt}
\begin{subtable}[t]{0.57\textwidth}
\centering
\caption{Per-backbone LLM prefill FLOPs, $\Delta$ VRAM, and E2E latency ($32$ frames).}
\resizebox{\linewidth}{!}{%
\begin{tabular}{@{}lc|cccc@{}}
\toprule
Backbone & Budget & LLM Prefill TFLOPs & Peak $\Delta$ Mem & LLM Prefill ms & E2E ms (Speedup) \\
\midrule
\multirow{4}{*}{LLaVA-OV-7B}
 & Full ($100\%$) & 106.97 & 1,214\,MB & 188.7 & 751.3 ($1.00\times$) \\
 & $10\%$         & 9.20   & 245\,MB   & 24.3  & 570.6 ($1.32\times$) \\
 & $1\%$          & 1.65   & 27\,MB    & 15.3  & \textbf{561.1 (1.34$\times$)} \\
 & $0.5\%$        & \textbf{1.24} & \textbf{21\,MB} & 15.6 & 562.4 ($1.34\times$) \\
\midrule
\multirow{3}{*}{LLaVA-Video-7B}
 & Full ($100\%$) & 106.97 & 1,300\,MB & 204.2 & 788.1 ($1.00\times$) \\
 & $1\%$          & 1.65   & 27\,MB    & 16.1  & 570.5 ($1.38\times$) \\
 & $0.5\%$        & \textbf{1.24} & \textbf{21\,MB} & 15.8 & \textbf{568.3 (1.39$\times$)} \\
\midrule
\multirow{3}{*}{Qwen2.5-VL-7B}
 & Full ($100\%$) & 205.02 & 1,512\,MB & 382.1 & -- \\
 & $1\%$          & 2.35   & 27\,MB    & \textbf{18.8} ($20.3\times$) & -- \\
 & $0.5\%$        & \textbf{1.60} & \textbf{19\,MB} & 18.8 ($20.3\times$) & -- \\
\midrule
\multirow{3}{*}{Qwen3-VL-8B}
 & Full ($100\%$) & 243.83 & 1,200\,MB & 506.8 & -- \\
 & $1\%$          & 4.45   & 41\,MB    & \textbf{27.2} ($18.6\times$) & -- \\
 & $0.5\%$        & \textbf{3.64} & \textbf{34\,MB} & 27.2 ($18.6\times$) & -- \\
\bottomrule
\end{tabular}}
\end{subtable}\hfill
\begin{subtable}[t]{0.41\textwidth}
\centering
\caption{Batched prefill throughput on LLaVA-OV-7B (q/s $|$ peak GB).}
\resizebox{\linewidth}{!}{%
\begin{tabular}{@{}l|ccc@{}}
\toprule
Budget & $\text{bs}=1$ & $\text{bs}=8$ & $\text{bs}=32$ \\
\midrule
Full ($100\%$) & 5 $|$ 17.5\,GB  & 5 $|$ 24.3\,GB   & 5 $|$ 47.6\,GB   \\
$10\%$         & 42 $|$ 16.7\,GB & 53 $|$ 17.4\,GB  & 55 $|$ 19.8\,GB  \\
$5\%$          & 59 $|$ 16.6\,GB & 94 $|$ 17.0\,GB  & 98 $|$ 18.4\,GB  \\
$2\%$          & 62 $|$ 16.6\,GB & 181 $|$ 16.8\,GB & 191 $|$ 17.5\,GB \\
$1\%$          & 61 $|$ 16.6\,GB & 248 $|$ 16.7\,GB & 272 $|$ 17.2\,GB \\
$0.5\%$        & 59 $|$ 16.6\,GB & \textbf{298 $|$ 16.7\,GB} & \textbf{359 $|$ 17.1\,GB} \\
\bottomrule
\end{tabular}}
\end{subtable}
\end{table}

\section{Qualitative Visualizations}
\label{sec:suppl_qualitative}

\begin{figure}[!htbp]
\centering
\includegraphics[width=0.98\textwidth,height=0.84\textheight,keepaspectratio]{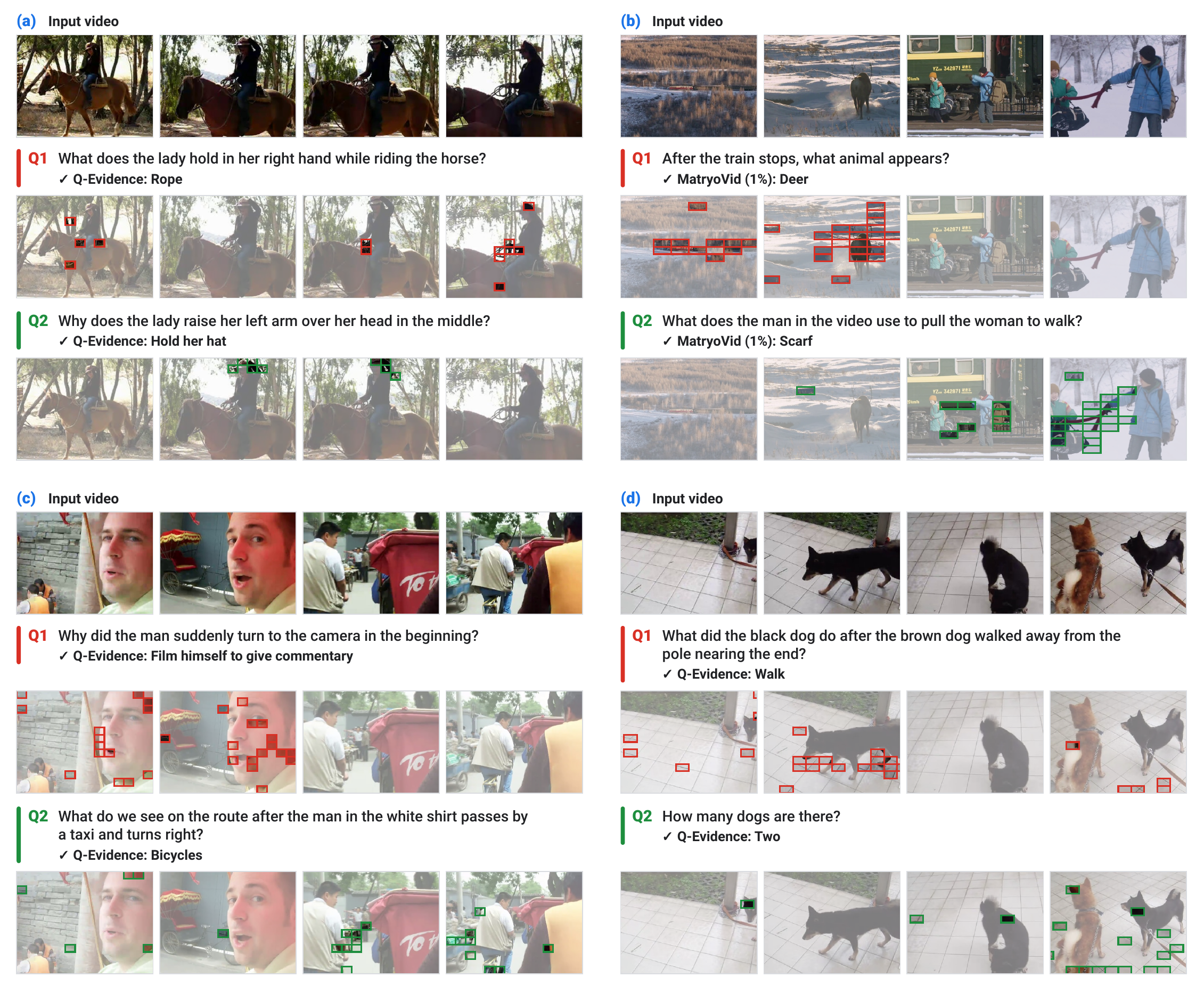}
\caption{\textbf{Multi-question specificity on the same video (LLaVA-OneVision-7B).} For each 32-frame video, two different questions ($Q_1$, $Q_2$) isolate distinct spatiotemporal patches tailored to each query: \textbf{(a, c, d)} offline \qevidence masks on NExT-QA Val---(a) the reins in the rider's hand vs.\ the arm raised to her hat, (c) the speaker's face vs.\ the bicycles along the route, and (d) the black dog walking away vs.\ both dogs side by side---and \textbf{(b)} online \matryovid ($1\%$) token selection on MLVU---the train and deer in the snow vs.\ the red scarf used to pull the woman. Four of the 32 frames are shown per video.}
\label{fig:sup_fig1}
\end{figure}

\begin{figure}[!htbp]
\centering
\includegraphics[width=0.98\textwidth,height=0.84\textheight,keepaspectratio]{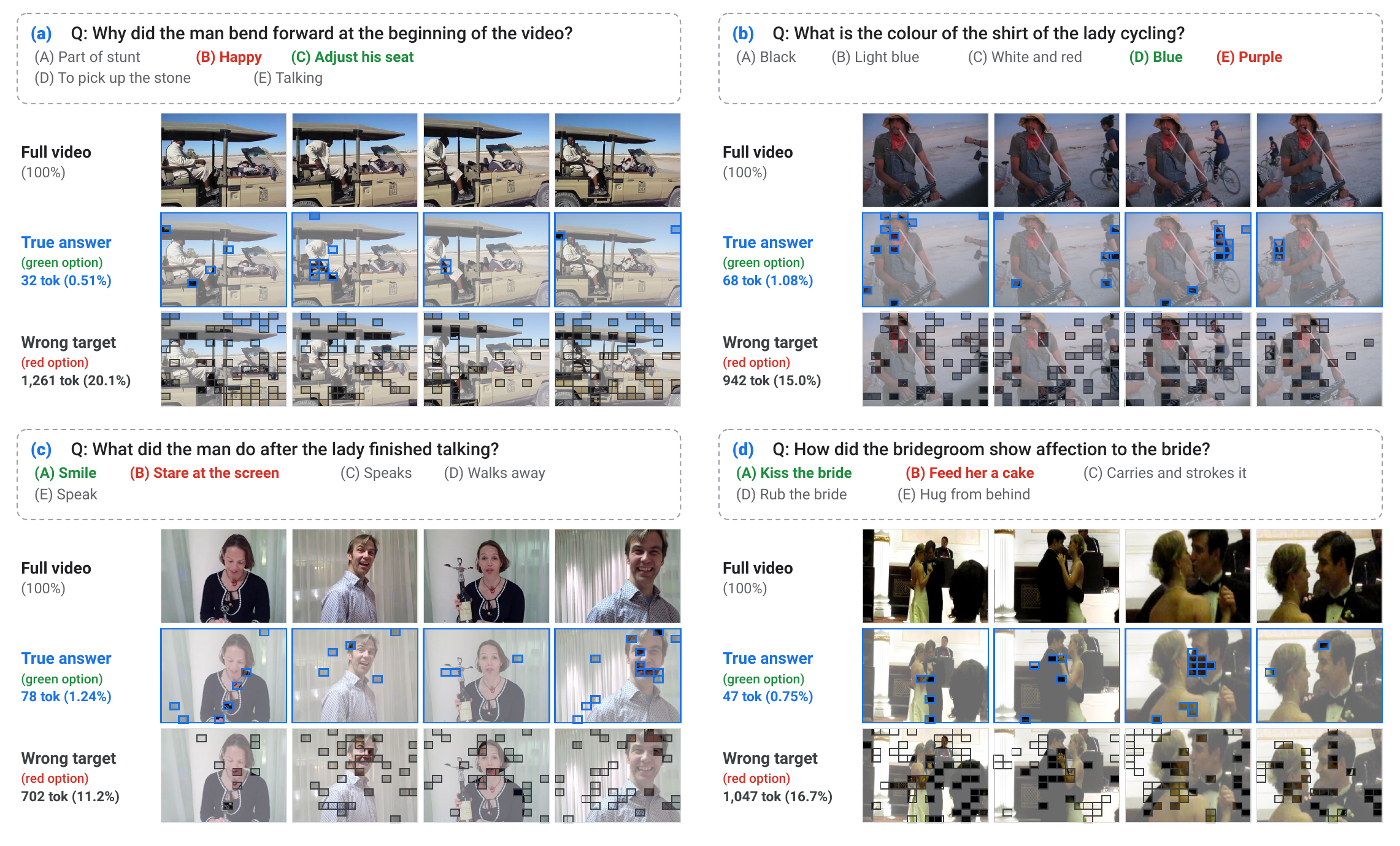}
\caption{\textbf{\qevidence true answer $Y^*$ vs.\ random wrong target $y_{\text{rw}}$ under identical optimization ($150$ steps; NExT-QA Val, LLaVA-OneVision-7B).} Optimizing for $Y^*$ (green option) converges to a compact subset on the query-relevant region---(a) the driver's seat, (b) the cyclist's shirt, (c) the man's face, and (d) the bridegroom kissing the bride---and preserves $Y^*$ at threshold $m_j \ge 0.5$. By contrast, optimizing for a random wrong option $y_{\text{rw}}$ (red option) fails to flip the model at $1\%$ and requires $9\times$--$39\times$ more scattered tokens at threshold $\ge 0.5$. Four of the 32 frames are shown per video.}
\label{fig:sup_fig2}
\end{figure}

\begin{figure}[!htbp]
\centering
\includegraphics[width=0.98\textwidth,height=0.84\textheight,keepaspectratio]{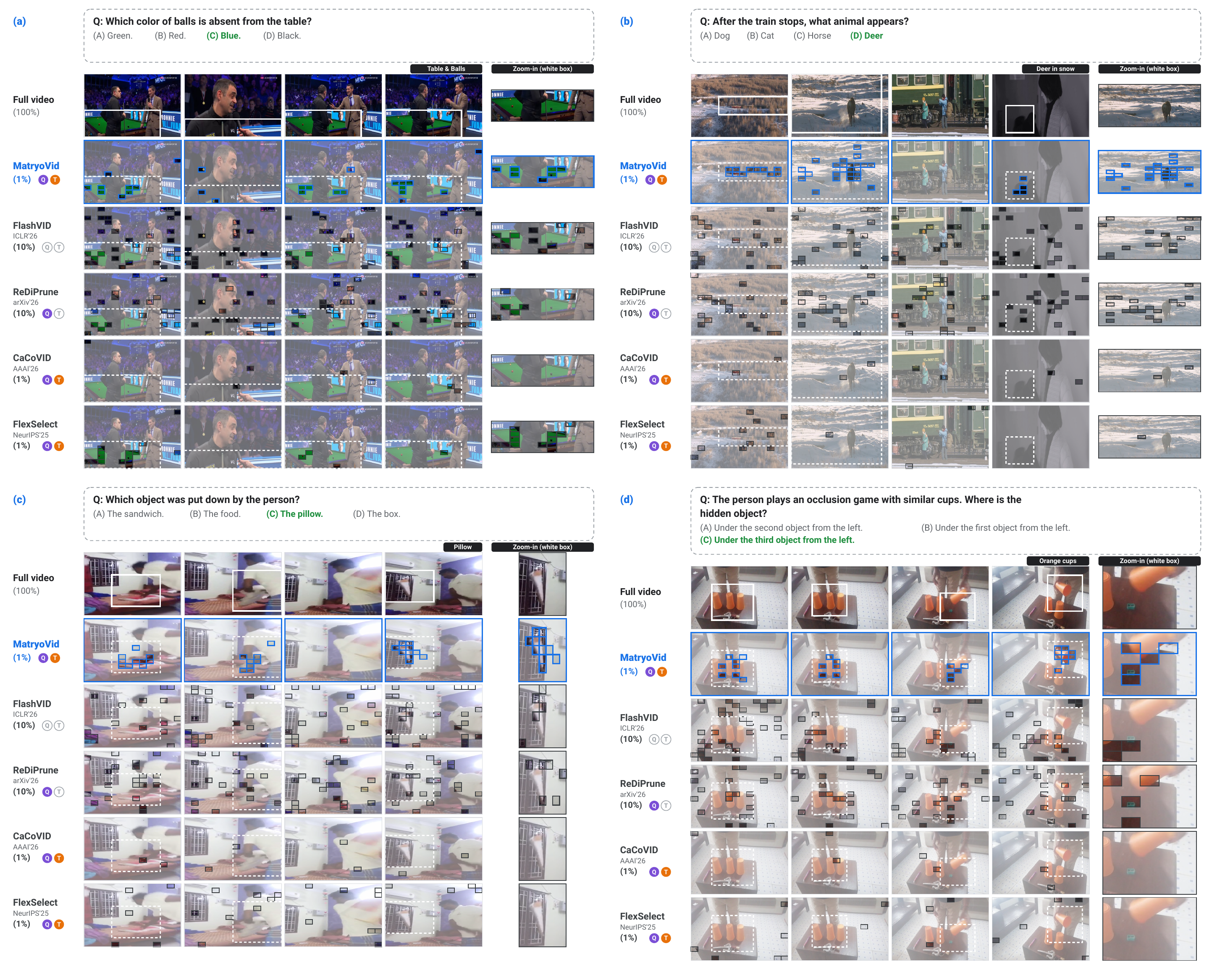}
\caption{\textbf{Online \tokgate at $1\%$ budget vs.\ Pre-LLM baselines on Video-MME, MLVU, and MVBench (Part 1).} Even when FlashVID and ReDiPrune use $10\times$ more visual tokens ($10\%$) and CaCoVID / FlexSelect operate at the matched $1\%$ budget, baselines miss the target region (white box, zoomed on the right) and predict the wrong option, whereas \matryovid at $1\%$ locks onto the decisive evidence and answers correctly.}
\label{fig:sup_fig3}
\end{figure}

\begin{figure}[!htbp]
\centering
\includegraphics[width=0.98\textwidth,height=0.84\textheight,keepaspectratio]{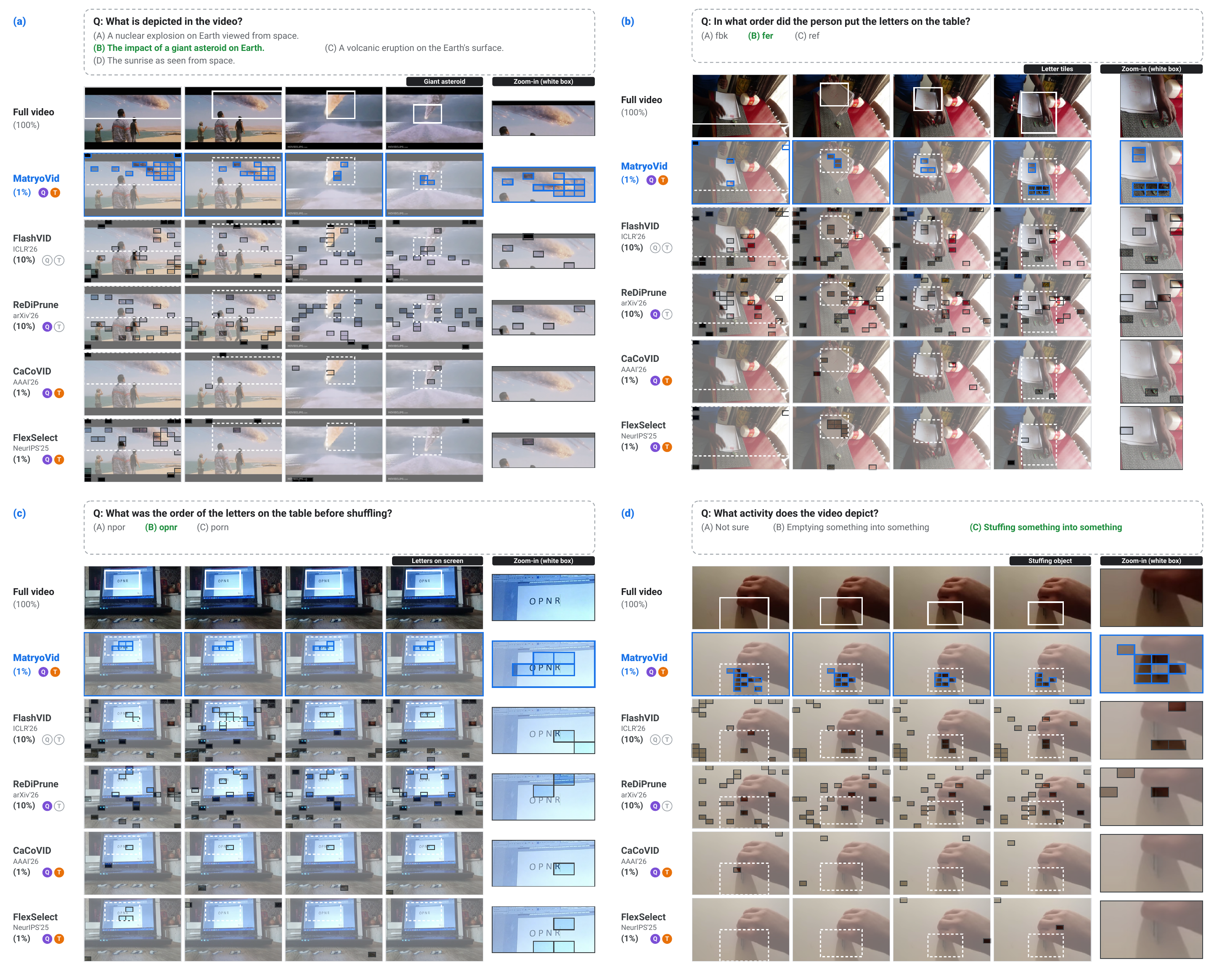}
\caption{\textbf{Online \tokgate at $1\%$ budget vs.\ Pre-LLM baselines on Video-MME and MVBench (Part 2).} All token masks and predictions come from the exact same LLaVA-OneVision-7B evaluation pipeline, highlighting fine-grained object, text, and action localization under $1\%$ retention.}
\label{fig:sup_fig4}
\end{figure}

\begin{figure}[!htbp]
\centering
\includegraphics[width=0.98\textwidth,height=0.84\textheight,keepaspectratio]{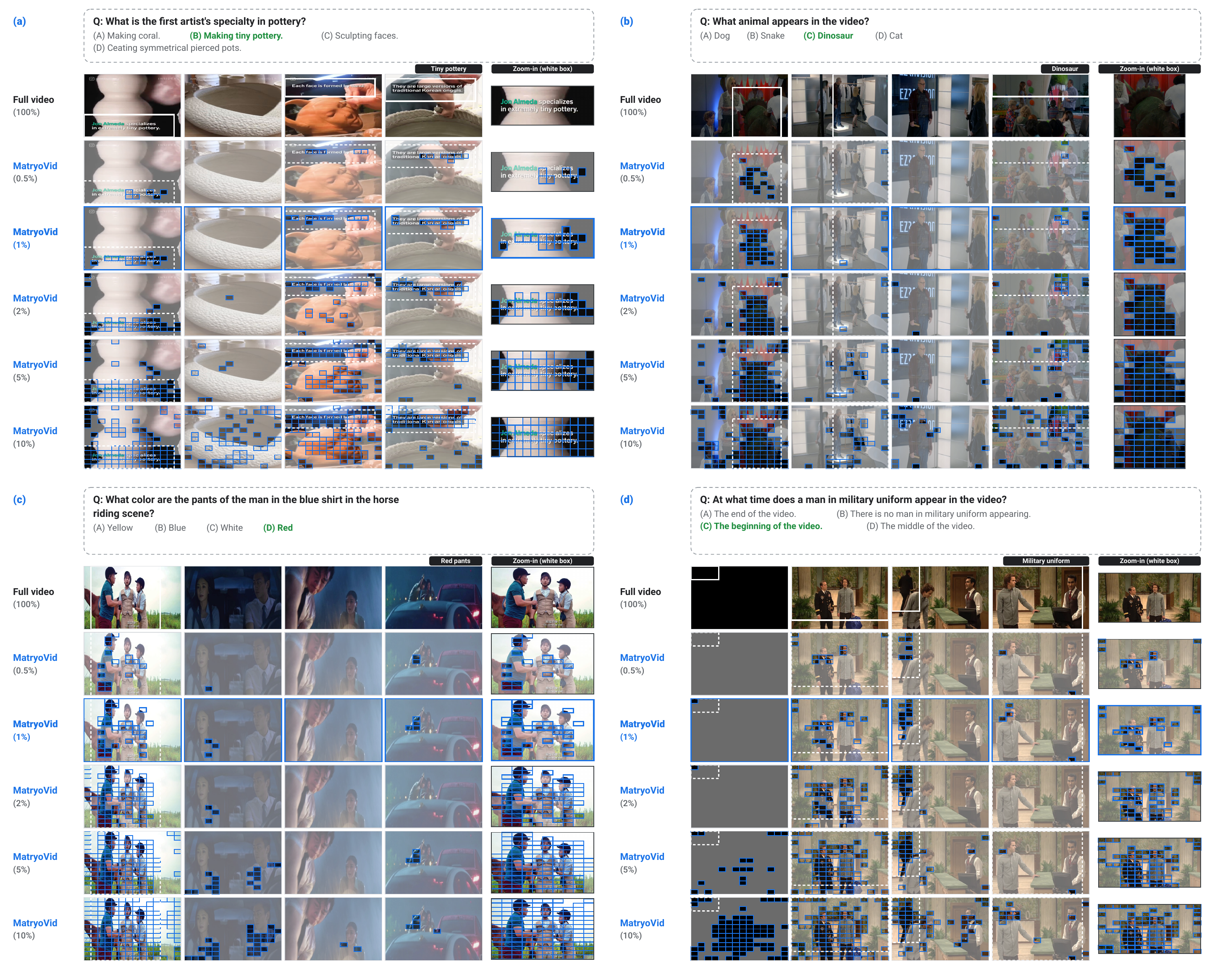}
\caption{\textbf{Coarse-to-fine Matryoshka token progression ($\gamma \in \{0.5\%,\allowbreak 1\%,\allowbreak 2\%,\allowbreak 5\%,\allowbreak 10\%\}$) from a single \tokgate forward pass.} Lower prefixes ($0.5\%$--$1\%$) focus tightly on the primary discriminative patches, while wider prefixes ($2\%$--$10\%$) progressively add surrounding spatial and temporal context.}
\label{fig:sup_fig6}
\end{figure}

\begin{figure}[!htbp]
\centering
\includegraphics[width=0.98\textwidth,height=0.84\textheight,keepaspectratio]{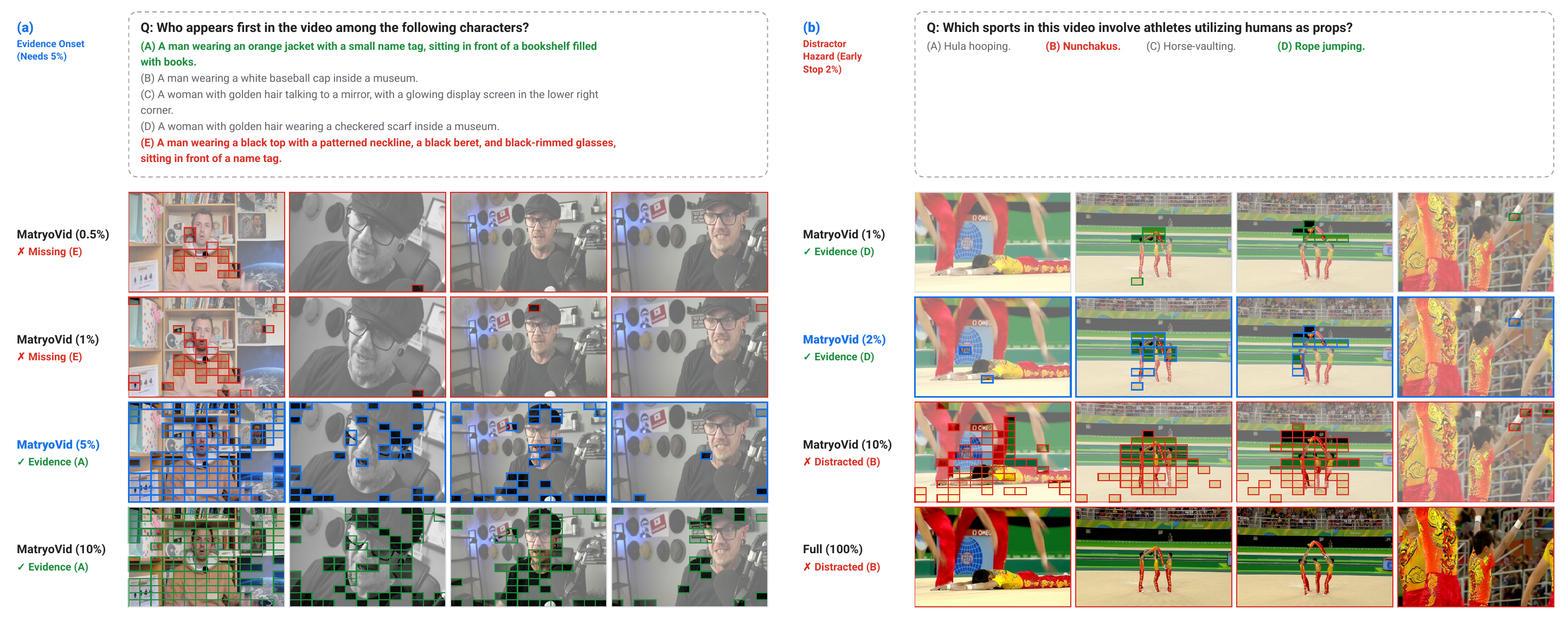}
\caption{\textbf{Dynamic per-query budget regimes: evidence onset vs.\ distractor hazard.} \textbf{(a) Evidence Onset:} At $0.5\%$--$1\%$, too few tokens miss the target speaker in the orange jacket (wrong); expanding to $5\%$--$10\%$ captures the decisive evidence and recovers the correct answer. \textbf{(b) Distractor Hazard:} At $1\%$--$2\%$, \matryovid cleanly isolates the human rope-jumping frames and answers correctly, whereas expanding to $10\%$ or unpruned Full ($100\%$) floods the competing nunchakus distractor scene (leftmost frame) and flips the prediction from right to wrong.}
\label{fig:sup_fig7}
\end{figure}

\begin{figure}[!htbp]
\centering
\includegraphics[width=0.98\textwidth,height=0.84\textheight,keepaspectratio]{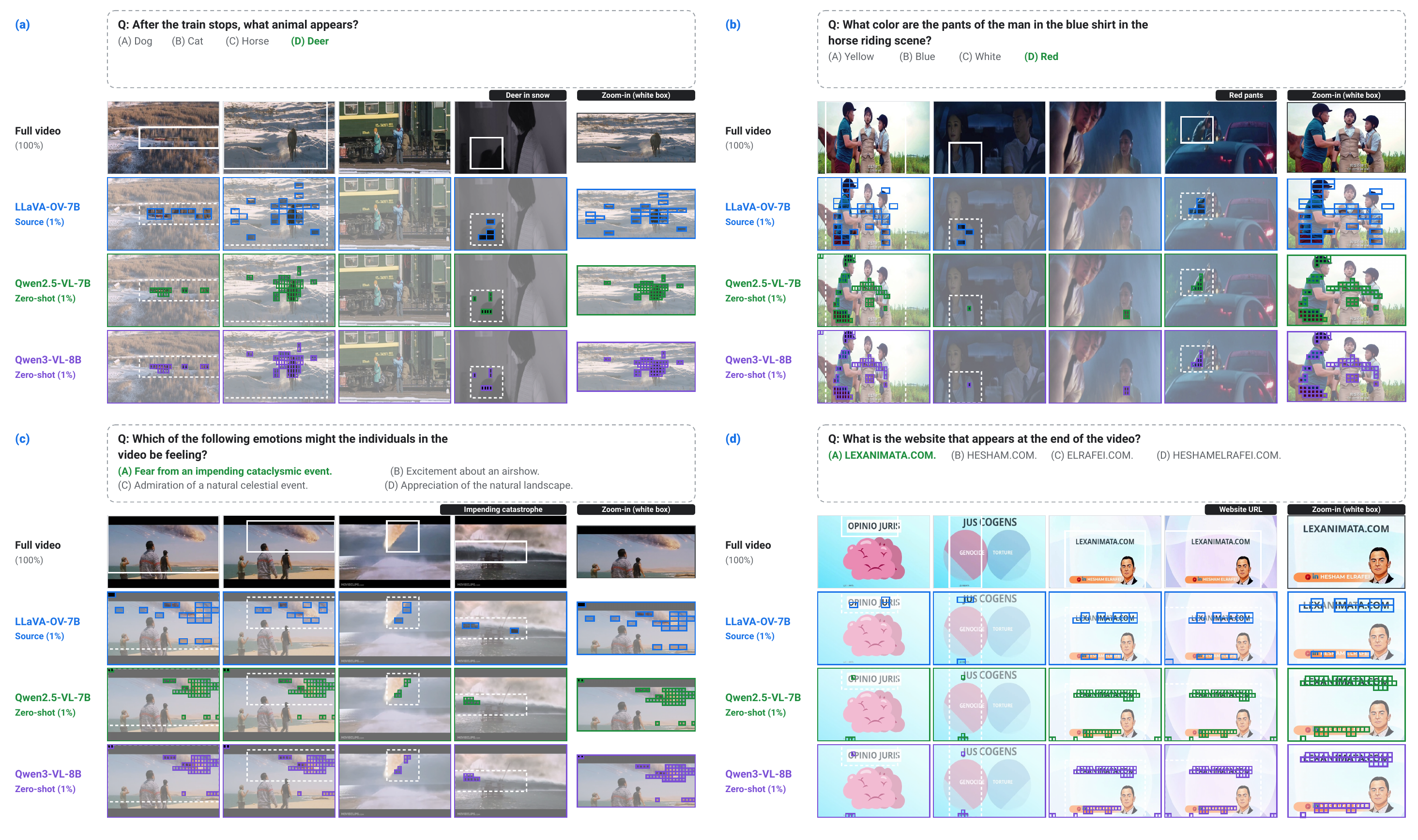}
\caption{\textbf{Zero-shot cross-backbone transfer from LLaVA-OneVision-7B to Qwen2.5-VL-7B and Qwen3-VL-8B at $1\%$ budget.} Without any retraining on Qwen features, the single LLaVA-OV-trained \tokgate checkpoint maps onto Qwen's native $2$-frame spatiotemporal tubes and consistently locks onto the same query-relevant regions (zoomed on the right).}
\label{fig:sup_fig8}
\end{figure}

\begin{figure}[!htbp]
\centering
\includegraphics[width=0.98\textwidth,height=0.84\textheight,keepaspectratio]{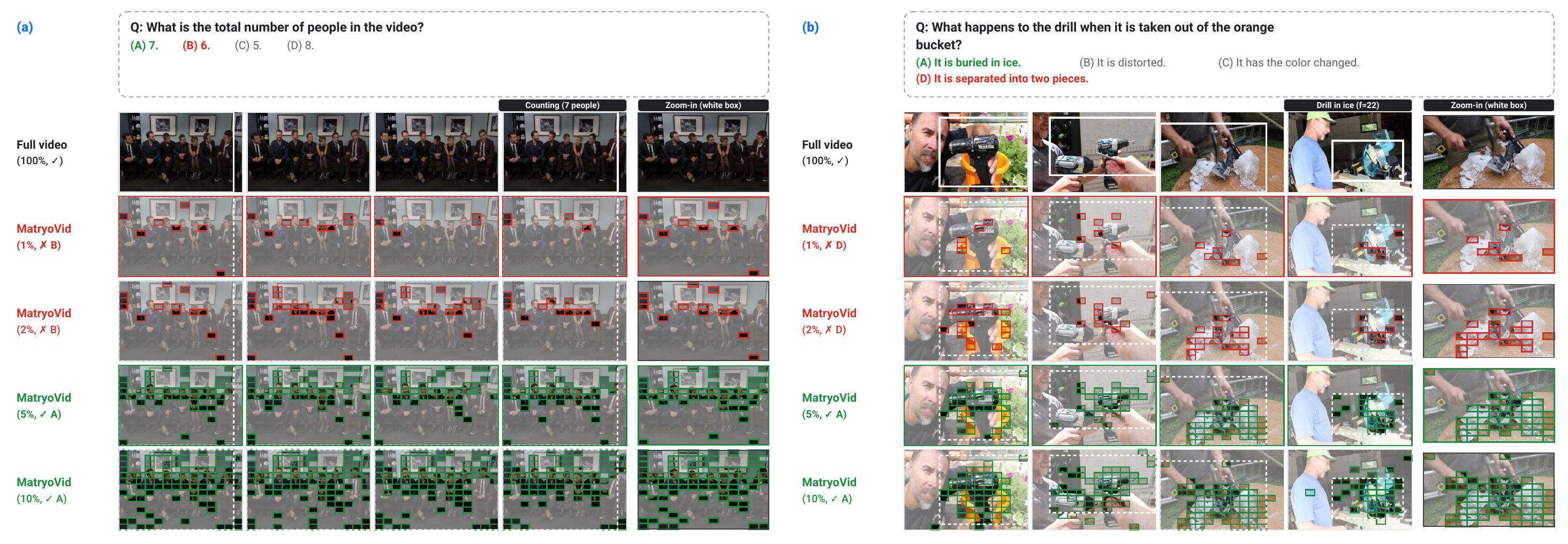}
\caption{\textbf{Failure mode analysis at $1\%$ budget and recovery at higher Matryoshka prefixes.} \textbf{(a) Counting (Video-MME \textnormal{\texttt{206-1}}):} Counting the total number of people across a video fails at $1\%$--$2\%$ because brief appearances are spread across many frames, but succeeds once the prefix expands to $5\%$--$10\%$. \textbf{(b) Brief Single-Frame State Change (Video-MME \textnormal{\texttt{378-2}}):} The drill encased in ice appears in only a single sampled frame ($f=22$); at $1\%$--$2\%$, only a few patches land on the drill handle while missing the surrounding ice block, whereas expanding to $5\%$--$10\%$ covers the entire ice-encased drill (and the orange bucket) and recovers the correct answer.}
\label{fig:sup_fig10}
\end{figure}

We include eight qualitative figures illustrating both offline \qevidence masks and online \tokgate token selection.
\Cref{fig:sup_fig1,fig:sup_fig2} illustrate multi-question specificity (offline \qevidence on NExT-QA Val together with online \matryovid at $1\%$ on MLVU) and answer-conditioned selectivity: distinct questions on the same video isolate different patches, and true-answer optimization converges to compact subsets ($\le 1.3\%$ tokens) whereas wrong-answer steering fails at $1\%$ and requires $9\times$--$39\times$ more tokens at threshold $0.5$.
\Cref{fig:sup_fig3,fig:sup_fig4,fig:sup_fig6,fig:sup_fig7} compare online \tokgate at $1\%$ against Pre-LLM baselines, trace the coarse-to-fine prefix progression ($0.5\% \to 10\%$), and illustrate the two dynamic per-query budget regimes (evidence onset vs.\ distractor hazard).
Finally, \Cref{fig:sup_fig8,fig:sup_fig10} present zero-shot transfer to Qwen2.5-VL-7B and Qwen3-VL-8B and representative failure cases at $1\%$ (multi-instance counting and brief single-frame state changes) that recover once the budget expands.

\clearpage

\section{Limitations, Discussions, and Future Directions}
\label{sec:suppl_limitations}

\subsection{Limitations}
\label{subsec:suppl_limits}

\paragraph{Offline Supervision Cost.}
While \qevidence provides direct, answer-preserving supervision that unlocks substantial accuracy gains under extreme compression, generating per-example masks on a frozen Video-LLM introduces an upfront offline compute cost before selector training (mitigated in practice by early stopping once the sparse mask stabilizes). However, this optimization is strictly a \emph{one-time offline step}: once the masks are constructed, training \tokgate takes only $\sim 3$ hours on a single H100 GPU, and the resulting checkpoint transfers zero-shot across all four Video-LLMs without regenerating masks or retraining. Moreover, \Cref{tab:suppl_abl_label_source} demonstrates that \matryovid remains highly effective even under much smaller offline budgets: using masks from a single backbone (LLaVA-OneVision alone, $4\times$ lower offline cost) already reaches $54.32\%$ 8-benchmark accuracy ($99.1\%$ of the $54.79\%$ 4-backbone consensus), and training on NExT-QA alone reaches $53.45\%$, still well above all prior Pre-LLM baselines ($51.71\%$ best).

\paragraph{Absence of Audio Modality.}
\matryovid currently operates solely on visual tokens (and optional text subtitles when available) and does not process the audio stream. Consequently, questions whose answers depend primarily on spoken dialogue, music, or off-screen sound cues cannot be resolved from visual tokens alone.

\paragraph{Backbone Capacity Ceiling and Complex Multi-Event Queries.}
Because \tokgate acts as a plug-and-play Pre-LLM selector for a frozen Video-LLM without modifying the backbone weights, it remains bounded by the reasoning capacity of the underlying model: on highly complex videos where even the unpruned full-token backbone fails to interpret subtle interactions or multi-hop cues, token selection alone cannot recover the answer. Moreover, under extreme fixed compression ($\gamma = 1\%$), remaining failure cases primarily arise in two regimes (\Cref{fig:sup_fig10}): (i) \emph{multi-instance or repetitive counting} across long videos where $63$ tokens cannot cover every person or repetition, and (ii) \emph{brief single-frame state changes or multi-scene context} where $1\%$ retention leaves too few patches on the decisive frame. Our dynamic per-query budget head (\Cref{subsec:suppl_abl_dynamic}) directly mitigates these cases by routing counting and multi-event queries to higher budgets ($15\%$--$25\%$).

\subsection{Further Discussions and Future Directions}
\label{subsec:suppl_future}

\paragraph{Why Pruning Visual Tokens Can Outperform the Unpruned Full Video.}
Both in offline \qevidence analysis (\Cref{tab:suppl_qe_stats}) and in test-time dynamic budgeting ($100.6\%$ of Full accuracy at $16.3\%$ tokens; \Cref{fig:dynamic_budget}), removing visual tokens can flip wrong full-video predictions into correct answers. In self-attention over thousands of visual tokens, irrelevant scenes, background clutter, and salient objects from other parts of a long video dilute attention to the brief frames that answer the question. Dropping these competing tokens before the LLM while preserving native RoPE positions concentrates attention on the query-relevant frames.

\paragraph{Broader Significance and Future Impact.}
As Video-LLMs scale toward hour-long videos, higher frame rates, and interactive video agents, the rapid growth of visual tokens forces a difficult trade-off between temporal coverage and computational cost, even though the vast majority of tokens are redundant or distracting for a given query.
By uniting answer-preserving \qevidence supervision with single-pass budget-elastic Matryoshka ranking, zero-shot cross-backbone transfer, and dynamic per-query budget adaptation, \matryovid shows that extreme ($1\%$) Pre-LLM compression—and full-token-matching dynamic inference—can be achieved without modifying frozen Video-LLM weights, substantially easing the token-budget bottleneck for future Video-LLM deployment.
More broadly, rather than serving as a backbone-specific heuristic, \matryovid establishes a general, plug-and-play evidence-selection paradigm that future research can directly build upon—for instance, scaling to longer multi-modal (audio-visual) streams, powering low-latency multi-turn video agents over cached visual features, or guiding data curation and pre-training of next-generation Video-LLMs with far less visual redundancy.

\end{document}